\documentclass[11pt,a4paper,reqno]{amsart} 
\usepackage[foot]{amsaddr}
\usepackage[T1]{fontenc}
\usepackage[utf8]{inputenc}
\usepackage{lmodern}
\usepackage[a4paper,hmargin=32mm,vmargin=30mm]{geometry}
\usepackage{amssymb,mathtools,bm} 
\usepackage{booktabs,array,graphicx}
\usepackage[font=small,labelfont=bf]{caption}
\usepackage{microtype}
\usepackage[round,authoryear]{natbib}
\usepackage{xcolor}
\definecolor{linkblue}{RGB}{20,60,140}
\usepackage[colorlinks=true,linkcolor=linkblue,citecolor=linkblue,urlcolor=linkblue]{hyperref}
\usepackage[capitalize,noabbrev]{cleveref}
\usepackage{enumitem}
\usepackage{subcaption}
\usepackage{multirow}

\theoremstyle{plain}
\newtheorem{theorem}{Theorem}[section]
\newtheorem{proposition}[theorem]{Proposition}
\newtheorem{lemma}[theorem]{Lemma}
\newtheorem{corollary}[theorem]{Corollary}

\theoremstyle{definition}
\newtheorem{assumption}[theorem]{Assumption}

\newtheorem{example}{Example}[section]

\theoremstyle{remark}

\crefname{theorem}{theorem}{theorems}
\crefname{proposition}{proposition}{propositions}
\crefname{lemma}{lemma}{lemmas}
\crefname{corollary}{corollary}{corollaries}
\crefname{assumption}{assumption}{assumptions}
\crefname{definition}{definition}{definitions}
\crefname{remark}{remark}{remarks}
\crefname{example}{example}{examples}

\Crefname{theorem}{Theorem}{Theorems}
\Crefname{proposition}{Proposition}{Propositions}
\Crefname{lemma}{Lemma}{Lemmas}
\Crefname{corollary}{Corollary}{Corollaries}
\Crefname{assumption}{Assumption}{Assumptions}
\Crefname{definition}{Definition}{Definitions}
\Crefname{remark}{Remark}{Remarks}
\Crefname{example}{Example}{Examples}

\AddToHook{env/proposition/begin}{\crefalias{theorem}{proposition}}
\AddToHook{env/lemma/begin}{\crefalias{theorem}{lemma}}
\AddToHook{env/corollary/begin}{\crefalias{theorem}{corollary}}
\AddToHook{env/assumption/begin}{\crefalias{theorem}{assumption}}
\AddToHook{env/definition/begin}{\crefalias{theorem}{definition}}
\AddToHook{env/remark/begin}{\crefalias{theorem}{remark}}

\newcommand{\dd}{\mathrm{d}}
\newcommand{\E}{\mathbb E}
\newcommand{\R}{\mathbb R}
\newcommand{\KL}{d_{\mathrm{KL}}}
\newcommand{\TV}{d_{\mathrm{TV}}}
\newcommand{\Cov}{\operatorname{Cov}}

\newcommand{\Var}{\operatorname{Var}}
\newcommand{\tr}{\operatorname{tr}}
\newcommand{\diag}{\operatorname{diag}}

\newcommand{\Id}{I}
\newcommand{\calF}{\mathcal F_n}
\newcommand{\PsiN}{\Psi_n}
\newcommand{\calR}{\mathcal R}
\newcommand{\calG}{\mathcal G}

\newcommand{\calH}{\mathcal H}
\newcommand{\calP}{\mathcal P}
\newcommand{\Qn}{Q_n}
\newcommand{\Qnm}{Q_{n,m}}
\newcommand{\Qbar}{\bar Q_{n,m}}
\newcommand{\Qc}{Q_{n,m}^{\mathrm{c}}}
\newcommand{\Qbarc}{\bar Q_{n,m}^{\mathrm{c}}}

\newcommand{\Qhat}{\widehat Q_m}
\newcommand{\norm}[1]{\left\lVert #1\right\rVert}
\newcommand{\ip}[2]{\left\langle #1,#2\right\rangle}
\newcommand{\oo}{\mathcal O}
\newcommand{\bB}{\mathsf B}
\newcommand{\bV}{\mathsf V}

\DeclareMathOperator*{\argmin}{arg\,min}

\definecolor{reviewblue}{HTML}{205EA0}
\definecolor{reviewgreen}{HTML}{176B50}

\numberwithin{equation}{section}

\title[Finite-particle bias correction for mean-field optimisation]{Finite-particle bias correction for entropy-regularised mean-field optimisation}

\author{Louis Sharrock$^{1}$}
\author{Yann McLatchie$^{1}$}
\author{David T. Frazier$^{2}$}
\author{Jeremias Knoblauch$^{1}$}

\makeatletter
\g@addto@macro\@setauthors{%
  \par\vspace{0.35em}
  \begin{center}
  \normalfont\footnotesize
  $^{1}$Department of Statistical Science, University College London \\
  $^{2}$Department of Econometrics and Business Statistics, Monash University
  \end{center}
}
\makeatother

\date{}

\newcommand{\mainendmarker}{\label{page:main-end}}

\begin{document}

\begin{abstract}
Entropy-regularised mean-field optimisation problems arise across computational statistics and machine learning, including in predictively oriented uncertainty quantification and the training of mean-field neural networks.
Unfortunately, solving such problems is challenging: the minimiser is generally only characterised implicitly via a fixed-point equation, rather than through an unnormalised density that can be evaluated pointwise.
To overcome this challenge, one approach is to construct a suitable finite-particle approximation to the minimiser.
Whilst computationally convenient, this approach introduces a systematic bias for any finite number of particles.
In this paper, we explicitly characterise the leading term in this bias, and use the resulting expansion to construct two implementable bias corrections.
Both provably eliminate the leading-order bias, thus yielding more accurate approximations to the mean-field minimiser.
\end{abstract}

\maketitle

\section{Introduction}
\label{sec:intro}

Many problems in statistics and machine learning can be cast as entropy-regularised optimisation problems over the space of probability distributions.
Prominent examples include training neural networks in the mean-field regime \citep{mei2018mean,rotskoff2022trainability,hu2021mean,nitanda2022convex,chizat2022mean} and predictively oriented (PrO) uncertainty quantification \citep{shen2025prediction,mclatchie2025predictively}. 
Despite their prevalence, optimising such objectives can be challenging.
In particular, whenever the loss function is nonlinear in the measure, the minimiser does not admit an unnormalised density that can be evaluated pointwise.
Instead, its density is characterised only implicitly through a fixed-point equation.
Existing approaches have therefore typically targeted the minimiser indirectly through gradient flows and their particle discretisations \citep{hu2021mean,chizat2022mean,suzuki2023convergence,shen2025prediction,mclatchie2025predictively}.

A complementary approach is to directly target a finite-particle approximation to the variational objective and its minimiser \citep[e.g.,][]{kook2024sampling,mclatchie2026markov}. 
In particular, by evaluating the nonlinear loss function at the empirical measure of \(m\) interacting particles, one obtains a linear variational objective on an extended product space.
In turn, this yields an explicit Gibbs distribution whose unnormalised density can be evaluated pointwise, and thereby sampled using standard Markov chain Monte Carlo (MCMC) methods.
This law is exchangeable, and, under suitable conditions, its common one-particle marginal converges to the mean-field minimiser as the number of particles $m$ increases.

While this construction resolves the difficulty of defining a tractable sampling target, it does so at the cost of introducing a new approximation error through the finite-particle representation.
Consequently, for any fixed \(m\), it retains an irreducible approximation error due to the finite number of particles.
Na\"ively, reducing this finite-particle bias would require increasing \(m\), which enlarges the sampling problem, degrades mixing, and increases the computational cost of inference.
Alternatively, multilevel and unbiased methods reduce or remove such bias by combining simulations at several particle counts \citep{szpruch2021antithetic,awadelkarim2026unbiased}.
Adapting these methods to the present setting would require suitable couplings across particle counts, whose construction and simulation may be computationally demanding.

Here, we present an alternative approach which operates at a single particle count, and directly eliminates the leading-order bias associated with the finite-particle approximation.
We work with a broad class of objectives in which the nonlinear dependence on the measure enters through the mean of a set of features.
This class contains PrO posteriors based on logarithmic and kernel scores, and mean-field two-layer networks with bounded units trained with smooth convex losses.
Our starting point is a novel asymptotic expansion of the marginal of the finite-particle Gibbs measure, which we use to characterise its first-order bias.
This complements a substantial existing literature on propagation of chaos for mean-field Gibbs measures \citep[e.g.,][]{kusuoka1984gibbs,benarous1999increasing}, including quantitative bounds on the relative entropy between the one-particle marginal and its mean-field limit \citep[e.g.,][]{lacker2022quantitative,ren2025size}, and particle-approximation bounds for mean-field Langevin dynamics \citep{chen2022uniform,suzuki2023convergence,nitanda2024improved}.
Higher-order refinements, which describe the residual dependence between particles beyond the product approximation, have also recently been developed \citep{jalowy2025propagation,bernou2025mean,bernou2026uniform,hesschilds2025higher}.

Our focus differs in that we use this expansion constructively: its leading term can be estimated from the particles, and thus removed.
To be specific, we introduce two complementary bias corrections (\Cref{sec:main}).
The first modifies the finite-particle Gibbs law directly through an empirical determinant factor, while the second reweights the particles within each configuration sampled from the original law.
Without correction, the one-particle marginal has uniform relative-density error of order $m^{-1}$ and relative entropy of order $m^{-2}$.
Under boundedness and smoothness conditions, our corrections cancel this leading bias, reducing these errors to order $m^{-2}$ and $m^{-4}$, respectively (\Cref{cor:determinant} and \Cref{thm:postprocessing}).
We verify our theoretical rates numerically, and illustrate the utility of our methodology in several numerical experiments, including PrO posterior computation and mean-field neural network training (\Cref{sec:experiments}).

\section{Entropy-regularised mean-field optimisation and its particle approximation}
\label{sec:setting}
Let $\Pi\in\calP(\Theta)$ be a reference probability measure on a measurable parameter space $\Theta$, referred to as the prior.
For $Q\in\calP(\Theta)$, write $\E_Q[f]=\int f\,\dd Q$, and let $\KL(Q;\,\Pi)=\int\log(\dd Q/\dd\Pi)\,\dd Q$ when $Q\ll\Pi$, and $+\infty$ otherwise.
We consider entropy-regularised objectives in which $Q$ enters nonlinearly only through a feature mean.
That is, we assume that there exist a feature map $\varphi:\Theta\to\R^r$ and a convex function $\PsiN:\R^r\to\R\cup\{+\infty\}$ such that
\begin{equation}
\calF(Q)=\PsiN(\mu_Q)+\KL(Q;\,\Pi), \qquad \mu_Q=\E_Q[\varphi],
\label{eq:feature-representation}
\end{equation}
where the subscript $n$ emphasises that, in the applications below, $\PsiN$ depends on $n$ observations.
We are then interested in the mean-field minimiser
\begin{equation}
\Qn=\argmin_{Q\in\calP(\Theta)}\calF(Q).
\label{eq:F}
\end{equation}
In the special case that $\PsiN$ is linear, $\Qn$ admits an explicit Gibbs form.
Otherwise, the first variation of $\calF$ depends on $Q$ itself, and $\Qn$ can only be characterised implicitly via a fixed-point equation \citep[e.g.,][Section 1]{hu2021mean}.

\subsection{Examples}
\label{sec:examples}
Below we describe two motivating classes of problem which fall within this general setting.

\subsubsection{Predictively oriented posteriors}
\label{sec:example-pro}
Let $x_{1:n}\in\mathcal X^n$ be fixed observations, let $\{P_\theta:\theta\in\Theta\}$ be a statistical model on $\mathcal X$, and let $\Pi\in\calP(\Theta)$ be a prior on the parameter space $\Theta$.
For $Q\in\calP(\Theta)$, write $P_Q=\int P_\theta\,\dd Q(\theta)$ for its predictive mixture.
Let $S:\calP(\mathcal X)\times\mathcal X\to\R\cup\{\infty\}$ be a scoring rule \citep{gneiting2007strictly}, 
with smaller values indicating better predictive performance, and define the empirical score
$
\smash{
S_n(P)=n^{-1}\sum_{i=1}^n S(P,x_i).
}
$
For a learning rate $\lambda_n>0$, the PrO posterior is defined as the minimiser of
\begin{equation*}
    \mathcal{F}_n(Q) = \lambda_n S_n(P_Q)+\KL(Q;\,\Pi)
\end{equation*} 
over $Q\in\mathcal{P}(\Theta)$ \citep{shen2025prediction,mclatchie2025predictively}.
For many scoring rules, the dependence of $\lambda_nS_n(P_Q)$ on $Q$ arises through a feature mean, so that the PrO objective is of the form \eqref{eq:feature-representation}.
For the logarithmic score, the features are the likelihood values $\varphi(\theta)=(p_\theta(x_i))_{i=1}^n$, and $\PsiN(u)=-(\lambda_n/n)\sum_{i=1}^n\log u_i$.
For quadratic kernel scores, $\varphi(\theta)$ is the kernel mean embedding of $P_\theta$, and $\PsiN$ is a quadratic function.
We provide further details in \Cref{sec:extensions}.

\subsubsection{Mean-field neural networks}
\label{sec:example-nn}
Let $(x_i,y_i)_{i=1}^n$ be training data, and let $h(\theta;x)$ denote the output of a hidden unit with parameter $\theta\in\Theta\subseteq\R^p$ at input $x$; for example, $h(\theta;x)=a\,\sigma(w^\top x+b)$ with $\theta=(a,w,b)$ and activation $\sigma$.
A two-layer network of width $m$ with parameters $\theta_{1:m}$ outputs $m^{-1}\sum_{j=1}^m h(\theta_j;x)$, and its  mean-field limit is $f_Q(x)=\E_{\theta\sim Q}[h(\theta;x)]$
\citep{mei2018mean,chizat2018global,rotskoff2022trainability}.
Given a loss $\ell$ which is convex in its first argument, an inverse temperature $\lambda_n>0$, and a prior $\Pi$, such as a Gaussian, we consider the entropy-regularised training objective 
\begin{equation}
\calF(Q)=\frac{\lambda_n}{n}\sum_{i=1}^n\ell\{f_Q(x_i),y_i\}+\KL(Q;\,\Pi).
\label{eq:nn-objective}
\end{equation}
This is of the form \eqref{eq:feature-representation}, with features $\varphi(\theta)=(h(\theta;x_i))_{i=1}^n$ given by the hidden-unit outputs at the training inputs, and $\PsiN(u)=(\lambda_n/n)\sum_{i=1}^n\ell(u_i,y_i)$.

\subsection{The mean-field minimiser}
Throughout the remainder, we assume the feature representation \eqref{eq:feature-representation}.
We also impose the following assumption, which ensures convexity and smoothness of $\Psi_n$ and significantly simplifies the subsequent analysis.
\begin{assumption}
\label{ass:bounded}
    The measurable feature map $\varphi:\Theta\to\R^r$ is $\Pi$-essentially bounded, and the function $\PsiN$ is convex and $C^\infty$ on an open convex neighbourhood of the closed convex hull of the $\Pi$-essential range of $\varphi$.
\end{assumption}
This assumption holds for the logarithmic score, when the likelihoods are bounded above and away from zero, for quadratic kernel scores with bounded finite-dimensional features, and for mean-field networks with bounded hidden units trained with a smooth convex loss.
We will later discuss how to relax this assumption for logarithmic scores with vanishing or unbounded likelihoods (see \Cref{thm:local-log,thm:unbounded-log}) and for Hilbert-space-valued kernel scores (see \Cref{thm:hilbert}).

Using the feature representation, we can now obtain the following expression for the mean-field minimiser.
\begin{proposition}
\label{prop:ideal-posterior}
Suppose that \Cref{ass:bounded} holds.
Then the minimiser $\Qn$ in \eqref{eq:F} exists, is unique, and satisfies
\begin{equation}
\frac{\dd \Qn}{\dd\Pi}(\theta)
=
\frac{e^{-\nabla\PsiN(\mu_{\Qn})^\top\varphi(\theta)}}{\E_\Pi\left[e^{-\nabla\PsiN(\mu_{\Qn})^\top\varphi}\right]}.
\label{eq:fixedpoint}
\end{equation}
Moreover, this density is bounded above and away from zero.
\end{proposition}
Thus, the mean-field minimiser is an exponential tilt of the prior, determined entirely by the finite-dimensional moment $\mu_{\Qn}$.
This feature representation also allows us to decompose the optimality gap for the objective in \eqref{eq:feature-representation} into two nonnegative terms.
The first measures the relative entropy between $Q$ and $Q_n$, while the second depends on these laws only through their feature means.

\begin{corollary}
\label{prop:ideal-posterior-decomp}
Suppose that \Cref{ass:bounded} holds. Then, for every $Q\in\calP(\Theta)$ with $\KL(Q;\,\Pi)<\infty$, we have that
\begin{equation}
\calF(Q)-\calF(\Qn)
=
\KL(Q;\,\Qn)
+
D_{\PsiN}(\mu_Q,\mu_{\Qn}),
\label{eq:free-energy-identity}
\end{equation}
where $D_{\PsiN}(u,\mu) = \PsiN(u)-\PsiN(\mu)-\nabla\PsiN(\mu)^\top(u-\mu)$ denotes the Bregman remainder of $\Psi_n$.
\end{corollary}

While elegant, the expression for the mean-field minimiser in \Cref{prop:ideal-posterior} remains implicit. 
This makes it impossible to sample directly. 
Following \citet{kook2024sampling} and \citet{mclatchie2026markov}, we thus consider an explicit Gibbs approximation obtained by evaluating the loss at the empirical measure of $m$ particles.

\subsection{Approximate Gibbs representation}
For a configuration $\theta_{1:m}=(\theta_1,\ldots,\theta_m)$, define the empirical-measure map $\Qhat:\Theta^m\to\calP(\Theta)$ and the empirical loss by
\begin{equation*}
\Qhat(\theta_{1:m})=\frac1m\sum_{j=1}^m\delta_{\{\theta_j\}},\qquad \mathsf L_{n,m}(\theta_{1:m})=\PsiN\{\mu_{\Qhat(\theta_{1:m})}\}.
\end{equation*}
Below, we often suppress the argument $\theta_{1:m}$ and simply write $\smash{\Qhat}$ when the particle configuration is clear from context.
The finite-particle Gibbs measure associated with this empirical loss is given by
\begin{equation}
\Qnm(\dd\theta_{1:m})\propto e^{-m\mathsf L_{n,m}(\theta_{1:m})}\,\Pi^{\otimes m}(\dd\theta_{1:m}),
\label{eq:base-target}
\end{equation}
where $\Pi^{\otimes m}$ is the product law of $m$ independent copies of $\Pi$, and proportionality is up to a normalising constant.
Equivalently, by the Donsker--Varadhan variational formula, $\Qnm$ can be written as
\begin{equation*}
\Qnm
=
\argmin_{\nu\in\calP(\Theta^m)}
\left\{
\E_\nu[\mathsf L_{n,m}]
+
\frac{\KL(\nu;\,\Pi^{\otimes m})}{m}
\right\}.
\end{equation*}
Notably, $\Qnm$ is exchangeable, so that all coordinate marginals coincide.
We refer to the common marginal as the \textit{finite-particle marginal}; in the PrO posterior setting, \citet{mclatchie2026markov} call it the \textit{particle PrO posterior}.
It is given by
\begin{equation*}
\Qbar=\E_{\Qnm}[\Qhat]=\frac1m\sum_{j=1}^m Q_{n,m}^{(j)},
\end{equation*}
where $\smash{Q_{n,m}^{(j)}}$ is the marginal of coordinate $j$.
Thus, $\smash{\Qnm}$ is a law on $\smash{\Theta^m}$, $\smash{\Qbar}$ is a law on $\Theta$, and $\smash{\Qhat}$ is an empirical-measure map.
Under suitable conditions, \citet{mclatchie2026markov} show that $\smash{\Qbar}$ approximates the PrO posterior $\smash{\Qn}$ with a relative entropy error of order $\smash{m^{-1}}$.
Sharper rates for general mean-field Gibbs measures are given by \citet{lacker2022quantitative}, \citet{kook2024sampling} and \citet{ren2025size}.
Herein our aim is to obtain a more accurate approximation of $\smash{\Qn}$, either by modifying the original particle Gibbs measure $\smash{\Qnm}$ or by reweighting particles sampled from it.

\subsection{Tilting the finite-particle Gibbs measure}
Rather than increasing the number of particles $m$ to improve approximation quality, we consider a modification of the finite-particle Gibbs measure itself.
To this end, let $a:\mathcal{P}(\Theta)\to \mathbb{R}$ be a measurable function, and define a family of distributions $\Qnm^a$, indexed by $a$, by
\begin{equation}
\frac{\mathrm{d}\Qnm^a}{\mathrm{d}\Qnm}(\theta_{1:m})
=
\frac{\exp\{a(\Qhat(\theta_{1:m}))\}}{\mathbb{E}_{\Qnm}[\exp\{a(\Qhat(\theta_{1:m}))\}]}.
\label{eq:amplitude-target}
\end{equation}
The function $a$ can thus be viewed as an order-one correction to the log density, referred to henceforth as an \textit{amplitude}.
We will write $\smash{\Qbar^a}$ for the common one-particle marginal of $\smash{\Qnm^a}$, so that $\smash{\Qbar^0=\Qbar}$ coincides with the finite-particle marginal.

We will initially consider amplitudes that depend smoothly on finitely many bounded empirical moments.
In particular, we say that $a$ is a \textit{smooth moment functional} if $a(Q)=\mathfrak a(\E_Q[v])$ for a bounded finite-dimensional feature $v$ containing $\varphi$ among its coordinates, and $\mathfrak a$ is $C^\infty$ on a neighbourhood of the closed convex hull of the $\Pi$-essential range of $v$.
For such amplitudes, we can relate the interacting particle law $\smash{Q_{n,m}^{a}}$ to the product law $\smash{\Qn^{\otimes m}}$, which represents $m$ independent draws from the mean-field minimiser $Q_n$.
\begin{proposition}
\label{prop:bregman}
Suppose that \Cref{ass:bounded} holds, and let $a$ be a smooth moment functional. 
In addition, define
$
W_m^a(\theta_{1:m})
=
\exp\{-mD_{\PsiN}(\mu_{\Qhat},\mu_{\Qn})+a(\Qhat)\}.
$
Then the particle law $\Qnm^a$ satisfies
\begin{equation}
\frac{\dd\Qnm^a}{\dd \Qn^{\otimes m}}(\theta_{1:m})
=
\frac{W_m^a(\theta_{1:m})}{\E_{\Qn^{\otimes m}}\left[W_m^a(\theta_{1:m})\right]}.
\label{eq:tilt}
\end{equation}
\end{proposition}

Thus, relative to $Q_n^{\otimes m}$, each configuration is penalised according to the Bregman remainder between its empirical feature mean $\smash{\mu_{\Qhat}}$ and $\smash{\mu_{\Qn}}$, and reweighted by the amplitude via $\smash{\exp\{a(\Qhat)\}}$.

\subsection{Expanding the one-particle marginal}
\label{sec:marginal-expansion}
The previous result gives an exact representation of the joint particle law $\Qnm^a$, relative to $\Qn^{\otimes m}$.
Ideally, however, we would like to characterise how the common one-particle marginal $\smash{\Qbar^a}$ differs from the mean-field minimiser $\smash{\Qn}$.
This is the subject of the following result.

\begin{proposition}
\label{prop:marginal-log-ratio}
Suppose that \Cref{ass:bounded} holds, let $a$ be a smooth moment functional, and let $W_m^a$ be as defined above. 
Then
\begin{equation}
\frac{\dd\Qbar^a}{\dd\Qn}(\theta)
=
\frac{
\E_{\theta_{2:m}\sim\Qn^{\otimes(m-1)}}\!\left[
W_m^a(\theta,\theta_{2:m})
\right]
}{
\E_{\theta_{1:m}\sim\Qn^{\otimes m}}\!\left[
W_m^a(\theta_{1:m})
\right]
}.
\label{eq:exact-marginal-ratio}
\end{equation}
\end{proposition}
The density ratio at $\theta$ thus compares two averages of the weight $W_m^a$: the numerator averages over configurations $\smash{(\theta,\theta_{2:m})}$ with $\smash{\theta_{2:m}\sim\Qn^{\otimes(m-1)}}$, in which the first particle is fixed at $\theta$, while the denominator averages over configurations $\smash{\theta_{1:m}\sim\Qn^{\otimes m}}$.
Consequently, values of $\theta$ whose configurations carry above-average weight are more prevalent under $\Qbar^a$ than under $\Qn$.
The resulting discrepancy between $\Qbar^a$ and $\Qn$ is precisely the finite-particle marginal bias.

\section{Finite-particle bias corrections}
\label{sec:main}
Our aim is now to identify the \emph{leading} finite-particle marginal bias of $\Qnm^a$, and determine how it depends on the amplitude $a$.
To do so, we will rely upon an asymptotic expansion of \eqref{eq:exact-marginal-ratio} as $m\to\infty$.
The denominator of this density ratio is a Laplace-type expectation of an exponential functional of an empirical mean, whose asymptotic expansion is classical \citep{bolthausen1986laplace,kusuoka2000laplace,albeverio2005asymptotic}.
The main difficulty lies in the numerator, which must be expanded with one particle held fixed, uniformly over its location.

To make progress, we will require some additional notation. 
First, for any law $Q\in\mathcal{P}(\Theta)$, define
\begin{equation}
y_Q(\theta)=\varphi(\theta)-\mu_Q,
\qquad
\Sigma_Q=\E_Q[y_Qy_Q^\top],
\qquad
H_Q=\nabla^2\PsiN(\mu_Q).
\label{eq:geometry-basic}
\end{equation}
The vector $y_Q(\theta)$ measures the deviation of the feature vector at $\theta$ from its mean under $Q$, while the matrices $\Sigma_Q$ and $H_Q$ describe the covariance of the features and the local curvature of $\PsiN$, respectively.
In addition, define the determinant functional
\begin{equation}
A_Q=\tfrac12\log\det(\Id+\Sigma_QH_Q),
\label{eq:A}
\end{equation}
which arises from the Gaussian approximation to fluctuations of the empirical feature mean.
For any bounded function $f$, we also define the operator 
\begin{equation}
\calR_Q f
=
f-\E_Q[f]-y_Q^\top\bB_Q\E_Q[y_Qf],
\label{eq:response}
\end{equation}
with $\bB_Q=H_Q(\Id+\Sigma_QH_Q)^{-1}$. 
Intuitively, $\calR_Q$ accounts for the response of the feature mean to perturbations of the underlying law.
Finally, for a smooth moment functional $a$, define its centred first variation by 
\begin{equation*}
a'_Q(\theta)
=
\left.
\frac{\dd}{\dd\varepsilon}
a\big((1-\varepsilon)Q+\varepsilon\delta_{\{\theta\}}\big)
\right|_{\varepsilon=0^+}.
\end{equation*}
We provide an explicit expression for the first variation of $A_Q$, denoted $A_Q'$, in \Cref{lem:alpha}.
With the relevant notation defined, we now characterise the leading marginal bias for an arbitrary smooth amplitude.

\begin{theorem}
\label{thm:main}
Suppose that \Cref{ass:bounded} holds, and let $a$ be a smooth moment functional.
Then, as $m\to\infty$,
\begin{equation}
\frac{\dd\Qbar^a}{\dd\Qn}(\theta)
=
1+\frac{b_a(\theta)}{m}+\oo(m^{-2}),
\qquad
b_a
=
\calR_{\Qn}(a'_{\Qn}-A'_{\Qn}),
\label{eq:general-marginal-expansion}
\end{equation}
where the remainder is uniform in $\theta$ outside a $\Qn$-null set.
\end{theorem}

The expansion above shows that the leading marginal bias depends on the amplitude $a$ only through the difference between its first variation and that of $A$.
For the original finite-particle marginal $\Qbar$, the amplitude is $a=0$.
In this case, the leading marginal bias coefficient is $-u_{\Qn}$, where
$
u_Q=\calR_Q A'_Q.
$
The following corollary gives the resulting total-variation and relative-entropy errors; a uniform relative-density expansion and its consequence for bounded test functions are given in \Cref{cor:ordinary-marginal-full}.
\begin{corollary}
\label{cor:ordinary-marginal}
Suppose that \Cref{ass:bounded} holds.
Then, as $m\to\infty$,
\begin{align}
\TV(\Qbar,\Qn)
&=
\frac{\E_{\Qn}[|u_{\Qn}|]}{2m}
+\oo(m^{-2}),
\nonumber\\
\KL(\Qbar;\,\Qn)
&=
\frac{\E_{\Qn}[u_{\Qn}^2]}{2m^2}
+\oo(m^{-3}).
\label{eq:base-TV-KL}
\end{align}
\end{corollary}
Thus, the finite-particle marginal has relative-density error of order $m^{-1}$ and relative entropy of order $m^{-2}$.
The latter agrees with sharp relative-entropy bounds for mean-field Gibbs measures under suitable functional inequalities \citep[e.g.,][]{lacker2022quantitative,ren2025size}.
\subsection{Determinant correction}
The expansion in \Cref{thm:main} immediately identifies a choice of the amplitude that eliminates the leading marginal bias.
In particular, choosing $a$ such that $a(Q)=A_Q$ yields
$
b_a
=
\calR_{\Qn}(A'_{\Qn}-A'_{\Qn})
=
0.
$
Thus, for this choice, the entire order-$m^{-1}$ term in \Cref{thm:main} vanishes.
Substituting this amplitude into \eqref{eq:amplitude-target}, and using \eqref{eq:base-target}, yields the determinant-corrected particle law
\begin{equation}
\Qc(\dd\theta_{1:m})
\propto
e^{-m\mathsf L_{n,m}(\theta_{1:m})}
\det(\Id+\Sigma_{\Qhat}H_{\Qhat})^{\frac{1}{2}}
\Pi^{\otimes m}(\dd\theta_{1:m}).
\label{eq:corrected-target}
\end{equation}
This correction is reminiscent of the bias reduction of \citet{firth1993bias}, which, in canonical exponential families, adds half the log determinant of the Fisher information to the log-likelihood to remove the leading bias of the maximum likelihood estimator; here, the bias removed is instead due to the finite particle count.

The determinant appearing in $\Qc$ is positive, even when $\smash{H_{\Qhat}}$ or $\smash{\Sigma_{\Qhat}}$ is singular, since both matrices are positive semidefinite.
Moreover, the correction can be computed directly from the empirical feature mean and covariance, together with the Hessian.
Thus, crucially, the corrected law can be evaluated without knowledge of the mean-field minimiser $\Qn$.
The following result, which follows as an immediate consequence of \Cref{thm:main}, quantifies the resulting improvement in the accuracy of the common determinant-corrected one-particle marginal $\Qbarc$.
\begin{corollary}
\label{cor:determinant}
Suppose that \Cref{ass:bounded} holds.
Then, as $m\to\infty$,
\begin{align}
\TV(\Qbarc,\Qn)
&=
\oo(m^{-2}),
\nonumber\\
\KL(\Qbarc;\,\Qn)+\KL(\Qn;\,\Qbarc)
&=
\oo(m^{-4}).
\label{eq:corr-KL}
\end{align}
\end{corollary}
An additional uniform bound on the relative-density error is given in \Cref{cor:determinant-full}.
In summary, the determinant correction improves the total-variation error from order $m^{-1}$ to $m^{-2}$, and the relative entropy from order $m^{-2}$ to $m^{-4}$.
In practice, the correction can be implemented either by sampling directly from $\Qc$, or by reweighting configurations sampled from the original Gibbs law by $\smash{\exp\{A_{\Qhat}\}}$.
These two approaches are detailed in \Cref{sec:sampling-corrected,sec:configuration-weights} below.
First, however, we provide the explicit form of the determinant-corrected particle law $\Qc$ in several cases of interest.

\begin{example}[Log score PrO posterior]
\label{ex:determinant-scores-log}
Suppose that $P_\theta$ has density $p_\theta$, and write $p_i(\theta_{1:m})=p_{\Qhat}(x_i)=m^{-1}\sum_{j=1}^m p_{\theta_j}(x_i)$.
For configurations $\theta_{1:m}$ with $p_i(\theta_{1:m})>0$ for all $i$, define
\begin{equation*}
    t_j(\theta_{1:m})=\left(\frac{p_{\theta_j}(x_i)}{p_i(\theta_{1:m})}-1\right)_{i=1}^n, \qquad C(\theta_{1:m})=m^{-1}\sum_{j=1}^m t_j(\theta_{1:m}) t_j^\top(\theta_{1:m}).
\end{equation*}
Then the determinant-corrected particle law of the log-score PrO posterior is given by
\begin{equation*}
\Qc(\dd\theta_{1:m})
\propto
\prod_{i=1}^n p_i(\theta_{1:m})^{m\lambda_n/n}
\det\left(\Id_n+\frac{\lambda_n}{n}C(\theta_{1:m})\right)^{1/2}
\Pi^{\otimes m}(\dd\theta_{1:m}).
\end{equation*}
\end{example}

\begin{example}[Kernel score PrO posterior]
\label{ex:determinant-scores-kernel}
Let $\phi:\mathcal X\to\calH$ be a feature map for a bounded positive-definite kernel.
Write $e_j=\E_{P_{\theta_j}}[\phi]$, $\smash{\bar e(\theta_{1:m})=m^{-1}\sum_{j=1}^m e_j}$, $\smash{z=n^{-1}\sum_{i=1}^n\phi(x_i)}$, and 
$\smash{
    G_{j\ell}(\theta_{1:m})=\ip{e_j-\bar e(\theta_{1:m})}{e_\ell-\bar e(\theta_{1:m})}_{\calH}
}$
for the entry of the matrix $G$ at position $(j,\ell)$.
Then the determinant-corrected particle law of the maximum mean discrepancy (MMD) score PrO posterior is given by
\begin{equation*}
\Qc(\dd\theta_{1:m})
\propto
\exp\{-m\lambda_n\norm{\bar e-z}_{\calH}^2\}
\det\!\left(\Id_m+\frac{2\lambda_n}{m}G\right)^{1/2}
\Pi^{\otimes m}(\dd\theta_{1:m}).
\end{equation*}
\end{example}

\begin{example}[Mean-field neural network]
\label{ex:determinant-nn}
Consider the mean-field network objective \eqref{eq:nn-objective} with squared loss $\ell(u,y)=(u-y)^2/2$, and write $f_m(x)=m^{-1}\sum_{j=1}^mh(\theta_j;x)$ for the output of the network of width $m$.
Define the centred Gram matrix of hidden-unit outputs $G\in\R^{m\times m}$ by $G_{jk}=n^{-1}\sum_{i=1}^n\{h(\theta_j;x_i)-f_m(x_i)\}\{h(\theta_k;x_i)-f_m(x_i)\}$.
The determinant-corrected particle law is then given by
\begin{equation*}
\Qc(\dd\theta_{1:m})
\propto
\exp\Big[-\frac{m\lambda_n}{2n}\sum_{i=1}^n\{f_m(x_i)-y_i\}^2\Big]
\det\!\left(\Id_m+\frac{\lambda_n}{m}G\right)^{1/2}
\Pi^{\otimes m}(\dd\theta_{1:m}).
\end{equation*}
\end{example}

\subsubsection{Sampling from the corrected law}
\label{sec:sampling-corrected}
In general, a Markov kernel targeting the finite-particle Gibbs law $\Qnm$ does not preserve the determinant-corrected law $\Qc$.
If the original kernel is $\Qnm$-reversible, however, it can be converted into a $\Qc$-reversible kernel by an additional accept--reject step involving only the determinant correction.
This is formalised in the following result, which also provides quantitative guarantees on the acceptance probability and spectral gap of such a kernel.

\begin{proposition}
\label{prop:metropolis}
Let $K_m$ be a $\Qnm$-reversible Markov kernel and write
$
\Delta_A=\sup_Q A_Q-\inf_Q A_Q.
$
Given the current configuration $\theta_{1:m}$, propose $\theta_{1:m}'\sim K_m(\theta_{1:m},\cdot)$ and accept with probability
\begin{equation*}
\smash{
\alpha(\theta_{1:m},\theta_{1:m}')
=
1\wedge
\exp\{A_{\widehat Q_m'}-A_{\widehat Q_m}\}
\geq e^{-\Delta_A}.
}
\end{equation*}
The resulting kernel $K_m^{\mathrm c}$ is $\Qc$-reversible, and its Poincar\'e spectral gap satisfies
$
\operatorname{gap}(K_m^{\mathrm c})
\geq
e^{-\Delta_A}\operatorname{gap}(K_m).
$
\end{proposition}
The Metropolis--Hastings correction above can be applied to an existing $\Qnm$-reversible sampler and avoids differentiating the determinant.
Its main additional computational cost arises from the need to evaluate $\smash{A_{\Qhat'}-A_{\Qhat}}$ at each proposal.
This cost can be reduced using Sylvester's determinant identity, which allows the determinant to be computed in whichever of the feature space and the particle space has the smaller dimension; see \Cref{sec:extensions} for further details.

\subsubsection{Reweighting samples from the original law}
\label{sec:configuration-weights}

Alternatively, we can approximate the determinant-corrected target using samples from the original particle law, without modifying the sampler.
For any integrable function $g$ of the configuration, note that
\vspace{-1mm}
\begin{equation*}
\E_{\Qc}[g]
=
\frac{\E_{\Qnm}[e^{A_{\Qhat}}g]}
{\E_{\Qnm}[e^{A_{\Qhat}}]}.
\vspace{-1mm}
\end{equation*}
Setting $g(\theta_{1:m})=m^{-1}\sum_{j=1}^m f(\theta_j)$, and replacing $\Qnm$-expectations by averages over $B$ configurations $\smash{\theta_{1:m}^{(1)},\ldots,\theta_{1:m}^{(B)}}$ sampled from $\Qnm$, gives the self-normalised importance estimator
\vspace{-1mm}
\begin{equation*}
\E_{\Qbarc}[f]\approx \sum_{b=1}^B\rho_b\,\E_{\Qhat^{(b)}}[f],
\qquad
\rho_b=\frac{\exp\{A_{\Qhat^{(b)}}\}}{\sum_{b'=1}^B\exp\{A_{\Qhat^{(b')}}\}},
\vspace{-1mm}
\end{equation*}
where $\Qhat^{(b)}$ is the empirical measure of the $b$th configuration.
The population target of this estimator is the determinant-corrected marginal \(\bar Q_{n,m}^{\mathrm c}\), which satisfies the guarantees of \Cref{cor:determinant}. 
Naturally, for a finite number of configurations, the estimator also has Monte Carlo error and self-normalisation bias.

\subsection{Postprocessing correction}
\label{sec:postprocessing}

The expansion in \Cref{thm:main} also suggests a second route to bias correction.
In particular, if $u_{\Qn}$ were known, then reweighting the marginal by $\exp\{u_{\Qn}/m\}$ would cancel its leading-order $m^{-1}$ error.
Since $\Qn$ is unknown, we can instead evaluate the same correction at the empirical measure of each sampled configuration.
In particular, for a particle configuration $\theta_{1:m}$, define
\begin{equation}
\Qhat^{\mathrm{post}}
=
\sum_{j=1}^m\omega_{m,j}\delta_{\{\theta_j\}}, \qquad \omega_{m,j}
=
\frac{\exp\{u_{\Qhat}(\theta_j)/m\}}
{\sum_{\ell=1}^m\exp\{u_{\Qhat}(\theta_\ell)/m\}}.
\label{eq:postprocess}
\end{equation}
The expected postprocessed measure is then defined by
$
\smash{
\Qbar^{\mathrm{post}}
=
\E_{\Qnm}[\Qhat^{\mathrm{post}}].
}
$
Thus, $\Qbar^{\mathrm{post}}$ is the law obtained by drawing a stationary particle configuration and selecting one of its particles with probabilities $\omega_{m,1:m}$.
This measure has the following guarantees.

\begin{theorem}
\label{thm:postprocessing}
Suppose that \Cref{ass:bounded} holds.
Then, as $m\to\infty$, 
\begin{align}
\Big\|\frac{\dd\Qbar^{\mathrm{post}}}{\dd \Qn}-1\Big\|_\infty
&=
\oo(m^{-2}),
\label{eq:postprocess-rate-infty-norm} \\
\KL(\Qbar^{\mathrm{post}};\,\Qn)
+
\KL(\Qn;\,\Qbar^{\mathrm{post}})
&=
\oo(m^{-4}).
\nonumber
\end{align}
\end{theorem}
Thus, postprocessing achieves the same improvement as the determinant correction: the relative-density error falls from order $m^{-1}$ to $m^{-2}$, and the relative entropy from order $m^{-2}$ to $m^{-4}$.
Returning now to our earlier examples, the required coefficients have closed forms in terms of the quantities already used for the determinant correction.
\begin{example}[Log score PrO posterior]
\label{ex:postprocessing-scores-log}
With $t_j$ and $C$ as in \Cref{ex:determinant-scores-log}, let $c=\lambda_n/n$ and $J=(\Id_n+cC)^{-1}$.
Define
\begin{equation}
\begin{aligned}
\alpha_j
=
\frac{c}{2}\left\{
t_j^\top Jt_j
-\tr(JC)
-2\sum_{i=1}^n(CJ)_{ii}t_{j,i}
\right\},\quad
u_j=
\alpha_j
-c\,t_j^\top J
\left(\frac1m\sum_{\ell=1}^m t_\ell\alpha_\ell\right).
\end{aligned}
\label{eq:log-postprocessing-example}
\end{equation}
Then the postprocessing weights are given by
$\omega_{m,j}\propto\exp\{u_j/m\}$.
\end{example}

\begin{example}[Kernel score PrO posterior]
\label{ex:postprocessing-scores-kernel}
With the centred Gram matrix $G$ as in \Cref{ex:determinant-scores-kernel}, define
$
W=2\lambda_n G(\Id_m+2\lambda_n G/m)^{-1}.
$
Then
\begin{equation}
\begin{aligned}
\alpha_j
=
\frac12\left\{
W_{jj}-\frac1m\tr(W)
\right\},
\quad
u_j
=
\alpha_j-\frac1m\sum_{\ell=1}^m W_{j\ell}\alpha_\ell.
\end{aligned}
\label{eq:kernel-postprocessing-example}
\end{equation}
The postprocessing weights are again given by
$\omega_{m,j}\propto\exp\{u_j/m\}$.
\end{example}

\begin{example}[Mean-field neural network]
\label{ex:postprocessing-nn}
For the squared-loss network in \Cref{ex:determinant-nn}, the postprocessing weights are given by $\omega_{m,j}\propto\exp\{u_j/m\}$, where $u_j$ is defined as in \eqref{eq:kernel-postprocessing-example}, but now with $W=\lambda_n G(\Id_m+\lambda_n G/m)^{-1}$.
\end{example}

Importantly, computing the correction using the same particles that are subsequently reweighted does not affect the cancellation of the leading bias.
In practice, the postprocessing weights in \eqref{eq:postprocess} can be computed directly from each sampled particle configuration.
One first computes the empirical moments and matrices in \eqref{eq:geometry-basic} and \eqref{eq:response}.
Then, using the fact that $\E_{\Qhat}[\alpha_{\Qhat}]=0$, it follows from \eqref{eq:response} and \eqref{eq:alpha} that
\begin{equation}
u_{\Qhat}(\theta_j)
=
\alpha_{\Qhat}(\theta_j)
-
y_{\Qhat}(\theta_j)^\top
\bB_{\Qhat}
\left(
\frac1m\sum_{\ell=1}^m y_{\Qhat}(\theta_\ell)\alpha_{\Qhat}(\theta_\ell)
\right).
\label{eq:postprocess-implementation}
\end{equation}
Given configurations $\smash{\theta_{1:m}^{(1)},\ldots,\theta_{1:m}^{(B)}}$ sampled from the uncorrected measure $Q_{n,m}$, let $\smash{\Qhat^{\mathrm{post},(b)}}$ denote the postprocessed empirical measure constructed from the $b$th configuration according to \eqref{eq:postprocess}.
The resulting estimator of $\smash{\E_{\Qbar^{\mathrm{post}}}[f]}$ is then given by
$
\smash{
B^{-1}
\sum_{b=1}^B
\E_{\Qhat^{\mathrm{post},(b)}}[f].
}
$

The configuration reweighting in \Cref{sec:configuration-weights} and the postprocessing in \Cref{sec:postprocessing} modify the original output in different ways.
In particular, configuration reweighting changes the relative contribution of entire saved configurations, while postprocessing changes the relative contribution of particles within each configuration.

\subsection{Consequences for downstream quantities}
\label{sec:statistics}
In applications, the mean-field minimiser is rarely the final object of interest.
For PrO posteriors, interest lies in the posterior predictive $P_{\Qn}$, while for mean-field networks it lies in the network output $f_{\Qn}$.
Since both depend linearly on $\Qn$, the guarantees derived above transfer directly to these quantities.
\begin{corollary}
\label{cor:predictive-pro}
Suppose that \Cref{ass:bounded} holds, and let $\nu_m\in\{\Qbarc,\Qbar^{\mathrm{post}}\}$.
Then, for the PrO posterior in \Cref{sec:example-pro}, the corrected predictive $P_{\nu_m}$ satisfies
\begin{align*}
\Big\|\frac{\dd P_{\nu_m}}{\dd P_{\Qn}}-1\Big\|_\infty
&=
\oo(m^{-2}),
\\
\KL(P_{\nu_m};\,P_{\Qn})+\KL(P_{\Qn};\,P_{\nu_m})
&=
\oo(m^{-4}).
\end{align*}
\end{corollary}
Thus, both bias corrections achieve order $m^{-2}$ predictive relative-density error, and order $m^{-4}$ predictive relative-entropy error.
\begin{corollary}
\label{cor:predictive-nn}
Suppose that \Cref{ass:bounded} holds, and let $\nu_m\in\{\Qbarc,\Qbar^{\mathrm{post}}\}$.
Then, for the mean-field network in \Cref{sec:example-nn} with $\sup_{\theta,x}|h(\theta;x)|\leq\kappa$, the corrected network output satisfies
\[
\sup_x\big|f_{\nu_m}(x)-f_{\Qn}(x)\big|=\oo(m^{-2}).
\]
\end{corollary}
As in the previous corollary, both corrections therefore reduce the bias of the network output to order $m^{-2}$, uniformly over inputs.
This contrasts with the bias of the uncorrected width-$m$ network, which is of order $m^{-1}$; see \eqref{eq:weak-bias}.
\section{Numerical experiments}
\label{sec:experiments}

We now present empirical evidence to validate our theoretical results and illustrate the practical utility of the proposed bias corrections.
We first verify the predicted marginal rates using exact calculations, which isolate finite-particle bias from Monte Carlo error.
We then examine predictive computation in three examples drawn from the PrO posterior literature \citep{mclatchie2025predictively,shen2025prediction,mclatchie2026markov}, as well as a mean-field neural network example.
In each case, we compare the ordinary estimator based on $\Qnm$ with three corrected estimators: postprocessing (\Cref{sec:postprocessing}), and the two implementations of the determinant correction, namely direct sampling from $\Qc$ (\Cref{sec:sampling-corrected}) and configuration weighting (\Cref{sec:configuration-weights}).

For each example, we estimate a fixed collection of $J$ predictive summaries across $R$ independent runs of the sampler.
We then average the squared errors over the $J$ quantities and the $R$ independent runs and report the root mean squared error (RMSE).
Thus, writing $\widehat p_{r,j}$ for the estimate of quantity $j$ from run $r$, and $p_j^\star$ for an independently computed reference for that quantity under the mean-field minimiser $\Qn$, we report \(\operatorname{RMSE}^2=(RJ)^{-1}\sum_{r=1}^R\sum_{j=1}^J(\widehat p_{r,j}-p_j^\star)^2.\)
It is worth emphasising that, in practical settings, the reduction in finite-particle bias must be balanced against Monte Carlo variability and computational cost.
In particular, finite MCMC runs introduce additional sampling error, which depends on the mixing properties of the sampler; see \Cref{prop:mcmc} for a precise characterisation.
Thus, improved stationary accuracy need not always translate into lower finite-run error.
To this end, in \Cref{sec:predictive-error-decomposition}, we decompose the squared RMSE for each of the experiments below into estimated squared bias and between-run variance.

\subsection{Exact verification of the marginal expansion}
\label{sec:checks}
We first consider a parameter space consisting of two values, $\Theta=\{\theta_1,\theta_2\}$, with prior probabilities $(0.7,0.3)$.
For a single observed datum $x$, the two models assign likelihoods $p_{\theta_1}(x)=0.2$ and $p_{\theta_2}(x)=0.8$, and we take $\lambda_n=3$.
In this case, the finite-particle marginal and expected postprocessed measure can be computed exactly by summing over the possible numbers of particles at each parameter value.
These calculations therefore contain no MCMC error, allowing us to isolate the finite-particle bias and verify its predicted convergence rates.

\begin{figure}[t!]
\vspace{-1mm}
\centering
\includegraphics[width=.48\linewidth]{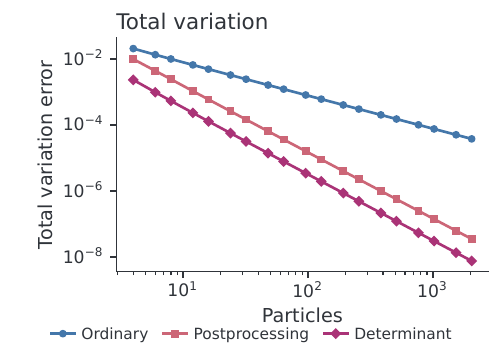}\hfill
\includegraphics[width=.48\linewidth]{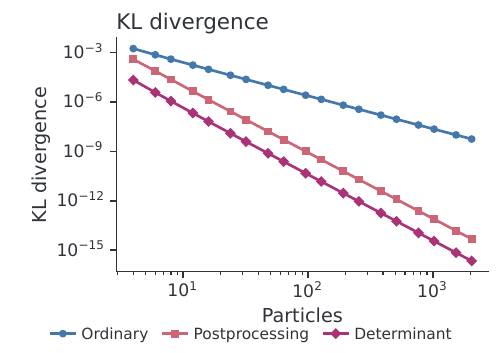}
\caption{Exact binary logarithmic-score calculation.
Left: total-variation error of the original marginal, determinant-corrected marginal, and expected postprocessed measure.
Right: corresponding relative entropy to the exact PrO posterior.
}
\label{fig:exact-rates}
\vspace{-4mm}
\end{figure}

The resulting marginal errors are shown in \Cref{fig:exact-rates}.
Estimating each convergence order as the negative slope of a least-squares fit of the log error against $\log m$ over $m\in\{64,128,256,512\}$, we obtain total-variation orders of $1.002$ for the original marginal, $2.004$ for the determinant correction, and $2.004$ for postprocessing.
The corresponding relative-entropy orders are $2.004$, $4.008$, and $4.007$.
These results agree closely with the rates predicted by \Cref{thm:main,thm:postprocessing}.
These conclusions are not specific to this example.
In a three-state example, reported in \Cref{sec:exact-finite-state}, the fitted total-variation orders are $1.01$, $2.03$, and $1.93$ for the original, determinant-corrected, and postprocessed measures.
In the same appendix, we also consider a two-state example with binary observations in which the two models have disjoint supports, so that individual likelihoods vanish.
Exact calculations up to $m=8192$ give total-variation orders of approximately $1.00$, $1.99$, and $1.98$, corroborating \Cref{thm:local-log} in \Cref{sec:extensions}.

\subsection{Intervention prediction in a cell-signalling model}
\label{sec:erk-scientific}

\begin{figure}[t!]
\centering
\includegraphics[width=.49\linewidth]{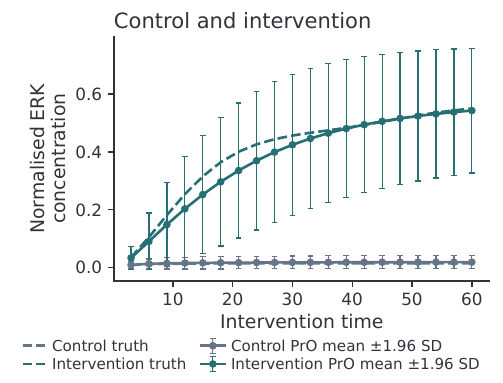}\hfill
\includegraphics[width=.49\linewidth]{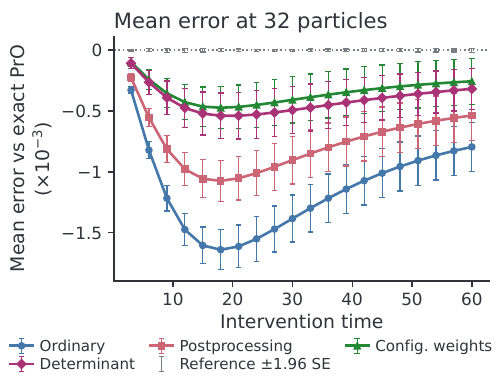}
\caption{Cell-signalling intervention at $\lambda_n=10$.
Left: simulated physical and exact PrO posterior mean trajectories.
Right: error of the replicate-mean finite-particle approximation at $m=32$; bars show $\pm1.96$ standard errors across sixteen independent runs.
}
\label{fig:erk-profile}
\end{figure}

We next consider extracellular signal-regulated kinase (ERK) signalling using the model and intervention task studied by \citet{shen2025prediction}.
This model describes a network of biochemical reactions involving ERK and related proteins, with coupled differential equations governing the concentrations of eleven proteins and protein complexes.
We simulate data from a system whose reaction rates vary over time, while our model assumes constant rates, providing a controlled form of model misspecification.
We then observe noisy measurements of all eleven species concentrations at sixteen times in $[0,45]$.
The PrO posterior is defined using a quadratic kernel score with $\lambda_n\in\{10,40\}$; results for $\lambda_n=10$ are reported in the main text (\Cref{tab:erk-scientific}, \Cref{fig:erk-profile}), with  further results for $\lambda_n=40$ in \Cref{sec:predictive-error-decomposition}.

Following \citet{shen2025prediction}, we consider an intervention representing treatment with a MEK inhibitor, which suppresses the interaction between phosphorylated MEK and ERK.
This is modelled by reducing the corresponding reaction rate by a factor of $100$.
The intervention is applied from time zero in both the fitted model and the data-generating system.
To predict its effect, we first fit the PrO posterior using the untreated observations, then simulate the modified dynamics for each parameter value without refitting the posterior.
The primary predictive summaries of interest are the mean normalised ERK concentrations at twenty post-intervention times, $t=3,6,\ldots,60$.
Full details are given in \Cref{sec:erk-specification}.

For $\lambda_n=10$, squared bias is the dominant contribution to the ordinary estimator's mean squared error for moderate particle counts.
In particular, for $m=32$, postprocessing, configuration weighting, and direct determinant sampling reduce RMSE by $30.8\%$, $60.6\%$, and $56.6\%$; see \Cref{tab:erk-scientific}.
For two of the corrections, the improvement persists when accounting for computational cost.
For example, the ordinary sampler with $m=64$ achieves RMSE $6.15\times10^{-4}$ in $116.59$ CPU seconds, whereas configuration weighting with $m=32$ achieves $4.96\times10^{-4}$ in $62.94$ seconds.
Determinant-corrected sampling with $m=32$ achieves RMSE $5.46\times10^{-4}$ in $64.19$ seconds.
Thus, both corrections give lower estimated RMSE at lower cost, despite using half as many particles.

For $\lambda_n=40$ and $m=16$, however, all three corrections increase RMSE, by $21.8\%$, $45.6\%$, and $38.0\%$ for postprocessing, configuration weighting, and determinant sampling, respectively.
This deterioration is mainly due to increased estimated squared bias (see \Cref{tab:erk-predictive-error-decomposition} in \Cref{sec:erk-bias}).
Interestingly, this effect disappears at larger particle counts, with all three corrections once more reducing the estimated squared bias at $m=128$.
These findings illustrate that removing the leading asymptotic bias need not improve accuracy at small particle counts, where higher-order errors may remain substantial.

\begin{table}[t!]
\small
\centering
\begin{tabular}{lrrr}
\toprule
Method & RMSE $\times10^3$ & Ratio [95\% interval] & CPU seconds \\
\midrule
Ordinary & 1.258 & 1.000 & 59.51 \\
Postprocessing & 0.871 & 0.692 [0.648, 0.723] & 68.92 \\
Configuration weighting & 0.496 & 0.394 [0.314, 0.450] & 62.94 \\
Determinant target & 0.546 & 0.434 [0.311, 0.567] & 64.19 \\
\bottomrule
\end{tabular}
\caption{Cell-signalling intervention means at $\lambda_n=10$ and $m=32$, based on sixteen independent runs per target.
The reported CPU time is the median across runs and includes burn-in and the relevant correction.}
\label{tab:erk-scientific}
\end{table}

\subsection{Forecasting a recorded influenza outbreak}
\label{sec:sir-scientific}

Our next example considers fourteen daily counts of pupils confined to bed during the 1978 English boarding-school influenza outbreak \citep{grinsztajn2021bayesian}.
We fit a susceptible--infectious--removed (SIR) model to the first nine days and forecast the remaining five, treating the transmission rate, removal rate, and initial infectious count as unknown.
The model is deliberately simplified, since recorded bed occupancy does not correspond exactly to the infectious compartment \citep{avilov2024the}.
We use the logarithmic PrO objective with $\lambda_n\in\{10,40\}$; full model and data specifications are given in \Cref{sec:sir-specification}, and further results at $\lambda_n=40$ in \Cref{sec:predictive-error-decomposition}.
The main quantity of interest now comprises predictive CDF values on the five forecast days at thresholds $0,25,\ldots,500$, giving $105$ summaries.

\begin{figure}[t!]
\centering
\includegraphics[width=.495\linewidth]{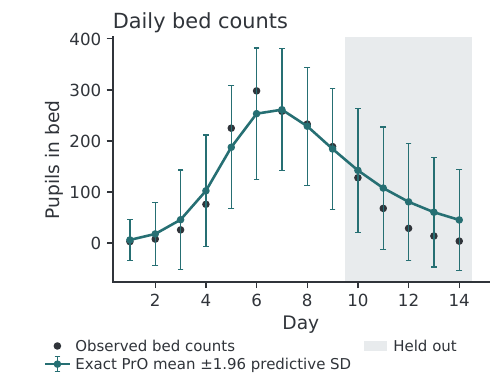}\hfill
\includegraphics[width=.495\linewidth]{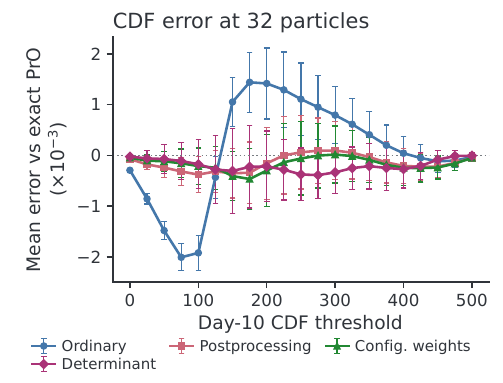}
\caption{School-outbreak forecasting at $\lambda_n=10$.
Left: observed bed-occupancy counts and the exact-PrO predictive mean, with the fit--forecast boundary after day nine.
Right: computational errors in the predictive CDF at the first forecast day for $m=32$; 
bars show $\pm1.96$ standard errors across sixteen independent runs.
}
\label{fig:sir-profile}
\end{figure}

\Cref{fig:sir-profile} compares the exact-PrO forecast with its finite-particle approximation on the first forecast day.
At $\lambda_n=10$ and $m=16$, postprocessing, configuration weighting, and determinant sampling reduce RMSE by $32.4\%$, $36.4\%$, and $42.0\%$, respectively; see \Cref{tab:sir-scientific}.
These improvements come at relatively modest computational cost, with corresponding CPU-time increases of $40\%$, $21\%$, and $9\%$.
At $\lambda_n=40$ and $m=8$, meanwhile, postprocessing increases estimated RMSE by $11.1\%$, although the $95\%$ interval $[0.809,1.364]$ for the RMSE ratio includes one.
%
%

\begin{table}[t!]
\small
\centering
\begin{tabular}{lrrr}
\toprule
Method & RMSE $\times10^3$ & Ratio [95\% interval] & CPU seconds \\
\midrule
Ordinary & 3.065 & 1.000 & 6.40 \\
Postprocessing & 2.073 & 0.676 [0.571, 0.750] & 8.95 \\
Configuration weighting & 1.950 & 0.636 [0.515, 0.728] & 7.75 \\
Determinant target & 1.779 & 0.580 [0.367, 0.873] & 7.00 \\
\bottomrule
\end{tabular}
\caption{School-outbreak forecast CDFs at $\lambda_n=10$ and $m=16$, based on eight independent runs.
The reported CPU time is the median across runs and includes burn-in and the relevant correction.}
\label{tab:sir-scientific}
\end{table}

\subsection{Golf-putting prediction}
\label{sec:golf-scientific}

We next revisit the aggregated professional golf-putting example of \citet{mclatchie2025predictively}, comprising 5,988 putts from distances of 2--20 feet.
We model the number of successful putts at each distance using a binomial logistic regression, with the log-odds of success depending linearly on distance from the hole.
The PrO posterior is defined using the logarithmic score with $\lambda_n=\sqrt n$; full details are given in \Cref{sec:golf-specification}.
Our computational target is the success probability at each integer distance.

\begin{figure}[t!]
\centering
\includegraphics[width=\linewidth]{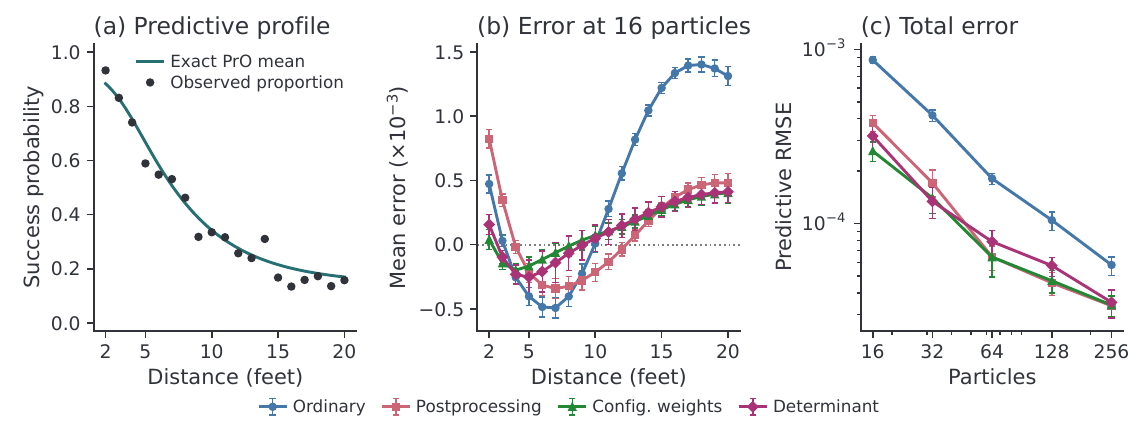}
\caption{Golf-putting prediction with $\lambda_n=\sqrt n$.
(a) Observed success proportions and the exact-PrO predictive mean.
(b) Mean errors in predicted success probabilities relative to exact PrO at $m=16$; bars show $\pm1.96$ standard errors across sixteen independent runs.
(c) Predictive RMSE relative to exact PrO versus particle count; bars show 95\% bootstrap intervals across the sixteen runs.}
\label{fig:golf-profile}
\end{figure}

\Cref{fig:golf-profile} shows the exact-PrO predictive profile, the distance-wise finite-particle error at $m=16$, and the total predictive RMSE across particle counts.
At $m=16$, postprocessing, configuration weighting, and determinant sampling reduce RMSE by $56.5\%$, $70.0\%$, and $63.4\%$, respectively.
At this particle count, estimated squared bias accounts for $98\%$ of ordinary predictive mean squared error.
All three corrections remain more accurate than ordinary PrO at every particle count through $m=256$, although their relative gains narrow as Monte Carlo variability becomes dominant for the corrected estimators.

\subsection{Mean-field neural network training}
\label{sec:nn-scientific}

Our final example moves beyond PrO posteriors, and concerns the mean-field network objective \eqref{eq:nn-objective} with squared loss, in a one-dimensional regression setting similar to the mean-field network example of \citet{chazal2025computable}.
We consider $n=32$ training inputs drawn uniformly on $[-3,3]$, with responses given by $y_i=0.8\tanh(2x_i)+0.2x_i+\varepsilon_i$ and $\varepsilon_i\sim\mathcal N(0,0.15^2)$.
Each hidden unit has parameter $\theta=(a,w,b)\in\R^3$ and output $h(\theta;x)=\kappa\tanh(a/\kappa)\tanh(wx+b)$, where $\kappa=3$ bounds the output weight.
This smooth truncation ensures that $|h|\leq\kappa$, so that \Cref{ass:bounded} holds.
We set the prior $\Pi=\mathcal N\{0,\diag(1,2^2,1.5^2)\}$, and use inverse temperature $\lambda_n=100$.
Our computational target is the expected output of the infinite-width network, $f_{\Qn}(x)$, at $61$ equispaced inputs in $[-3,3]$.
We compute an independent reference for $f_{\Qn}$ by quadrature, and sample $\Qnm$ and $\Qc$.
Full details are given in \Cref{sec:nn-specification}.

\begin{figure}[b!]
\centering
\includegraphics[width=\linewidth]{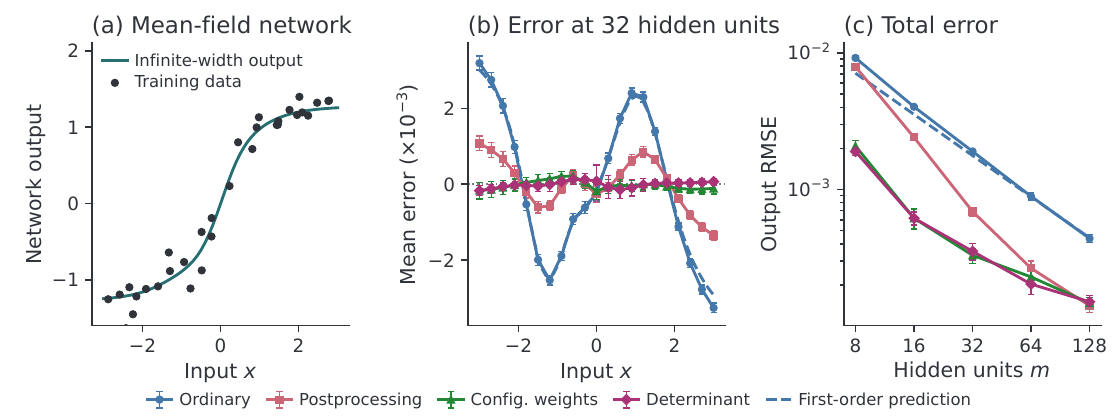}
\caption{Noisy training of a two-layer network with $\lambda_n=100$.
(a) Training data and the output of the infinite-width network $f_{\Qn}$.
(b) Mean errors in the network output relative to $f_{\Qn}$ at $m=32$, with the first-order bias prediction for the ordinary estimator (dashed); bars show $\pm1.96$ standard errors across sixteen independent runs.
(c) Output RMSE relative to $f_{\Qn}$ versus the number of hidden units, with the root mean square of the first-order bias prediction (dashed); bars show 95\% bootstrap intervals across the sixteen runs.}
\label{fig:nn-profile}
\end{figure}

\Cref{fig:nn-profile} shows the fitted infinite-width network, the error profile of each estimator at $m=32$, and the total error across widths.
At this particle count, postprocessing, configuration weighting, and determinant sampling all reduce the RMSE, by $63.7\%$, $82.6\%$, and $81.4\%$, respectively; see \Cref{tab:nn-scientific}.
In fact, as in several previous examples, bias correction still yields an improvement when computational cost is accounted for.
For example, the ordinary estimator with $m=128$ achieves an RMSE of $4.39\times10^{-4}$ in $6.33$ CPU seconds, whereas configuration weighting with $m=32$ achieves $3.31\times10^{-4}$ in $2.50$ seconds, despite using four times fewer hidden units.
In contrast to the cell-signalling example, the corrections also remain beneficial at the smallest width  considered: at $m=8$, configuration weighting and determinant sampling reduce RMSE by $77.3\%$ and $79.3\%$, although postprocessing reduces it by only $13.8\%$.

\begin{table}[t!]
\small
\centering
\begin{tabular}{lrrr}
\toprule
Method & RMSE $\times10^3$ & Ratio [95\% interval] & CPU seconds \\
\midrule
Ordinary & 1.901 & 1.000 & 1.86 \\
Postprocessing & 0.691 & 0.363 [0.346, 0.379] & 3.79 \\
Configuration weighting & 0.331 & 0.174 [0.150, 0.197] & 2.50 \\
Determinant target & 0.353 & 0.186 [0.160, 0.213] & 2.55 \\
\bottomrule
\end{tabular}
\caption{Expected network outputs at $\lambda_n=100$ and $m=32$, based on sixteen independent runs.
CPU times are medians across sixteen runs per method and include burn-in and the relevant correction.}
\label{tab:nn-scientific}
\end{table}

\section{Discussion}
\label{sec:discussion}

We have obtained a novel asymptotic expansion for the finite-particle approximation of entropy-regularised mean-field optimisation problems whose nonlinearity enters through a feature mean, and used it to construct two bias corrections.
Our determinant correction modifies the joint particle law, and can be implemented either by sampling the corrected law directly or by reweighting configurations from the original sampler.
Our postprocessing correction removes the same leading marginal error by reweighting particles within each configuration.
Both can be implemented without access to the mean-field minimiser, and improve the relative-density error from order $m^{-1}$ to order $m^{-2}$.

Beyond these theoretical guarantees, our experiments offer some practical guidance as to when these bias corrections are most useful.
When the leading bias dominated, the determinant correction removed the most bias, at some cost to the run time and between-run variance.
Of the two implementations, configuration weighting is the simplest, since it requires no change to the sampler and can be applied to existing output.
In the golf and network examples at $m=16$ and $m=32$, respectively, postprocessing removed less bias than either determinant correction, but kept the between-run variance close to that of ordinary averaging.
Unlike configuration weighting, it can also be applied to a single configuration, such as the single network obtained at the end of training.
Finally, at small particle counts relative to the strength of the interaction (e.g., the cell-signalling example at $\lambda_n=40$), all three corrections can increase the total error, since higher-order bias terms may then dominate.

There are several further limitations.
First, our results leave the leading order of sampling variability unchanged; see \Cref{thm:clt} and \Cref{prop:postprocessing-fluctuations}.
The potential benefit of correction therefore depends on the
magnitude of the leading bias relative to the Monte Carlo error.
The former depends on the observable of interest, while the latter depends on the variability and mixing properties of the sampler.
The numerical results illustrate the importance of this: correction is useful when systematic particle error is substantial, but does not substitute for mixing, a sufficient run length, or comparison with a larger uncorrected system.
Second, the constants in our theoretical results need not be uniform in data size or $\lambda_n$.
As such, it is not immediately clear that these results allow us to obtain better \textit{statistical} rates for the PrO posterior as the data size increases.

Finally, our analysis only concerns the \emph{stationary} finite-particle
Gibbs distribution.
In particular, we do not attempt here a comparative mixing analysis for the corrected and uncorrected targets, which would provide a more explicit handle on when bias correction is worthwhile in practice.
Relatedly, for mean-field Langevin dynamics, it would be natural to seek analogous corrections for the time-dependent particle law, building on existing uniform-in-time propagation of chaos results \citep{chen2022uniform,suzuki2023convergence,nitanda2024improved}.
This would allow bias correction at any finite time along the dynamics, rather than only at stationarity.

\begingroup
\small
\setlength{\bibsep}{4pt}
\bibliographystyle{plainnat}
\bibliography{references}

@article{albeverio2005asymptotic,
  author    = {Albeverio, S. and Liang, S.},
  title     = {Asymptotic expansions for the {Laplace} approximations of sums of {Banach} space-valued random variables},
  journal   = {The Annals of Probability},
  volume    = {33},
  number    = {1},
  pages     = {300--336},
  year      = {2005},
}

@article{gneiting2007strictly,
  author  = {Gneiting, T. and Raftery, A. E.},
  title   = {Strictly Proper Scoring Rules, Prediction, and Estimation},
  journal = {Journal of the American Statistical Association},
  volume  = {102},
  number  = {477},
  pages   = {359--378},
  year    = {2007},
}

@article{avilov2024the,
  author    = {Avilov, K. K. and Li, Q. and Lin, L. and Demirhan, H. and Stone, L. and He, D.},
  title     = {The 1978 {English} boarding school influenza outbreak: where the classic {SEIR} model fails},
  journal   = {Journal of the Royal Society Interface},
  volume    = {21},
  number    = {220},
  pages     = {20240394},
  year      = {2024},
}

@article{awadelkarim2026unbiased,
  author    = {Awadelkarim, E. and Chada, N. K. and Jasra, A.},
  title     = {Unbiased approximations for stationary distributions of {McKean--Vlasov} {SDEs}},
  journal   = {SIAM/ASA Journal on Uncertainty Quantification},
  volume    = {14},
  number    = {3},
  pages     = {892--919},
  year      = {2026},
}

@article{bernou2025mean,
  author    = {Bernou, A. and Duerinckx, M.},
  title     = {Mean-field approximation, {Gibbs} relaxation, and cross estimates},
  journal   = {arXiv preprint arXiv:2507.23123},
  year      = {2025},
}

@article{bernou2026uniform,
  author    = {Bernou, A. and Duerinckx, M.},
  title     = {Uniform-in-time estimates on corrections to mean field for interacting {Brownian} particles},
  journal   = {Probability Theory and Related Fields},
  volume    = {194},
  number    = {3--4},
  pages     = {1601--1710},
  year      = {2026},
}

@article{bolthausen1986laplace,
  author    = {Bolthausen, E.},
  title     = {{Laplace} approximations for sums of independent random vectors},
  journal   = {Probability Theory and Related Fields},
  volume    = {72},
  number    = {2},
  pages     = {305--318},
  year      = {1986},
}

@article{cotter2013mcmc,
  author    = {Cotter, S. L. and Roberts, G. O. and Stuart, A. M. and White, D.},
  title     = {{MCMC} methods for functions: modifying old algorithms to make them faster},
  journal   = {Statistical Science},
  volume    = {28},
  number    = {3},
  pages     = {424--446},
  year      = {2013},
}

@article{firth1993bias,
  author    = {Firth, D.},
  title     = {Bias reduction of maximum likelihood estimates},
  journal   = {Biometrika},
  volume    = {80},
  number    = {1},
  pages     = {27--38},
  year      = {1993},
}

@article{grinsztajn2021bayesian,
  author    = {Grinsztajn, L. and Semenova, E. and Margossian, C. C. and Riou, J.},
  title     = {{Bayesian} workflow for disease transmission modeling in {Stan}},
  journal   = {Statistics in Medicine},
  volume    = {40},
  number    = {27},
  pages     = {6209--6234},
  year      = {2021},
}

@article{hesschilds2025higher,
  author    = {Hess-Childs, E. and Rowan, K.},
  title     = {Higher-order propagation of chaos in {$L^2$} for interacting diffusions},
  journal   = {Probability and Mathematical Physics},
  volume    = {6},
  number    = {2},
  pages     = {581--646},
  year      = {2025},
}

@inproceedings{kook2024sampling,
  author    = {Kook, Y. and Zhang, M. S. and Chewi, S. and Erdogdu, M. A. and Li, M.},
  title     = {Sampling from the mean-field stationary distribution},
  booktitle = {Proceedings of the Thirty Seventh Conference on Learning Theory},
  series    = {Proceedings of Machine Learning Research},
  volume    = {247},
  pages     = {3099--3136},
  year      = {2024},
}

@article{lacker2022quantitative,
  author    = {Lacker, D.},
  title     = {Quantitative approximate independence for continuous mean field {Gibbs} measures},
  journal   = {Electronic Journal of Probability},
  volume    = {27},
  number    = {15},
  pages     = {1--21},
  year      = {2022},
}

@article{mclatchie2025predictively,
  author    = {McLatchie, Y. and Ch{\'e}rief-Abdellatif, B.-E. and Frazier, D. T. and Knoblauch, J.},
  title     = {Predictively oriented posteriors},
  journal   = {arXiv preprint arXiv:2510.01915},
  year      = {2025},
}

@article{mclatchie2026markov,
  author    = {McLatchie, Y. and Sharrock, L. and Frazier, D. T. and Knoblauch, J.},
  title     = {{Gibbs} representations of predictively oriented posteriors},
  journal   = {arXiv preprint arXiv:2610.01818},
  year      = {2026},
}

@book{polyanskiy2025information,
  author    = {Polyanskiy, Y. and Wu, Y.},
  title     = {Information Theory: From Coding to Learning},
  publisher = {Cambridge University Press},
  year      = {2025},
}

@article{ren2025size,
  author    = {Ren, Z. and Wang, S.},
  title     = {Size of chaos for {Gibbs} measures of mean field interacting diffusions},
  journal   = {Probability Theory and Related Fields},
  volume    = {196},
  number    = {1--2},
  pages     = {349--390},
  year      = {2026},
}

@article{rudolf2012explicit,
  author    = {Rudolf, D.},
  title     = {Explicit error bounds for {Markov} chain {Monte Carlo}},
  journal   = {Dissertationes Mathematicae},
  volume    = {485},
  pages     = {1--93},
  year      = {2012},
}

@inproceedings{shen2025prediction,
  author    = {Shen, Z. and Knoblauch, J. and Power, S. and Oates, C. J.},
  title     = {Prediction-centric uncertainty quantification via {MMD}},
  booktitle = {Proceedings of the 28th International Conference on Artificial Intelligence and Statistics},
  series    = {Proceedings of Machine Learning Research},
  volume    = {258},
  pages     = {649--657},
  year      = {2025},
}

@article{szpruch2021antithetic,
  author    = {Szpruch, {\L}. and Tse, A.},
  title     = {Antithetic multilevel sampling method for nonlinear functionals of measure},
  journal   = {The Annals of Applied Probability},
  volume    = {31},
  number    = {3},
  pages     = {1100--1139},
  year      = {2021},
}

@article{terbraak2006a,
  author    = {ter Braak, C. J. F.},
  title     = {A {Markov} chain {Monte Carlo} version of the genetic algorithm {Differential Evolution}: easy {Bayesian} computing for real parameter spaces},
  journal   = {Statistics and Computing},
  volume    = {16},
  number    = {3},
  pages     = {239--249},
  year      = {2006},
}

@book{simon2005trace,
  author    = {Simon, B.},
  title     = {Trace Ideals and Their Applications},
  edition   = {Second},
  series    = {Mathematical Surveys and Monographs},
  volume    = {120},
  publisher = {American Mathematical Society},
  address   = {Providence, RI},
  year      = {2005}
}

@incollection{mcdiarmid1989method,
  author    = {McDiarmid, C.},
  title     = {On the Method of Bounded Differences},
  booktitle = {Surveys in Combinatorics, 1989},
  editor    = {Siemons, J.},
  series    = {London Mathematical Society Lecture Note Series},
  volume    = {141},
  pages     = {148--188},
  publisher = {Cambridge University Press},
  address   = {Cambridge},
  year      = {1989},
}

@article{hoeffding1963probability,
  author  = {Hoeffding, W.},
  title   = {Probability Inequalities for Sums of Bounded Random Variables},
  journal = {Journal of the American Statistical Association},
  volume  = {58},
  number  = {301},
  pages   = {13--30},
  year    = {1963},
}

@article{gotze1978asymptotic,
  author  = {G{\"o}tze, F. and Hipp, C.},
  title   = {Asymptotic Expansions in the Central Limit Theorem under Moment Conditions},
  journal = {Zeitschrift f{\"u}r Wahrscheinlichkeitstheorie und Verwandte Gebiete},
  volume  = {42},
  number  = {1},
  pages   = {67--87},
  year    = {1978},
}

@article{sherlock2018reversible,
  author  = {Sherlock, C.},
  title   = {Reversible {Markov} Chains: Variational Representations and Ordering},
  journal = {arXiv preprint arXiv:1809.01903},
  year    = {2018}
}

@article{tierney1998note,
  author  = {Tierney, L.},
  title   = {A Note on {Metropolis--Hastings} Kernels for General State Spaces},
  journal = {The Annals of Applied Probability},
  volume  = {8},
  number  = {1},
  pages   = {1--9},
  year    = {1998},
}

@article{hu2021mean,
  author = {Hu, K. and Ren, Z. and {\v{S}}i{\v{s}}ka, D. and Szpruch, {\L}.},
  title = {Mean-Field {Langevin} Dynamics and Energy Landscape of Neural Networks},
  journal = {Annales de l'Institut Henri Poincar{\'e}, Probabilit{\'e}s et Statistiques},
  volume = {57},
  number = {4},
  pages = {2043--2065},
  year = {2021},
}

@article{benarous1999increasing,
  author = {Ben Arous, G. and Zeitouni, O.},
  title = {Increasing Propagation of Chaos for Mean Field Models},
  journal = {Annales de l'Institut Henri Poincar{\'e}, Probabilit{\'e}s et Statistiques},
  volume = {35},
  number = {1},
  pages = {85--102},
  year = {1999},
}

@article{kusuoka1984gibbs,
  author = {Kusuoka, S. and Tamura, Y.},
  title = {Gibbs Measures for Mean Field Potentials},
  journal = {Journal of the Faculty of Science, University of Tokyo, Section IA, Mathematics},
  volume = {31},
  number = {1},
  pages = {223--245},
  year = {1984}
}

@article{kusuoka2000laplace,
  author = {Kusuoka, S. and Liang, S.},
  title = {Laplace Approximations for Sums of Independent Random Vectors},
  journal = {Probability Theory and Related Fields},
  volume = {116},
  number = {2},
  pages = {221--238},
  year = {2000},
}

@article{jalowy2025propagation,
  author = {Jalowy, J. and Kabluchko, Z. and L{\"o}we, M.},
  title = {Propagation of Chaos and Residual Dependence in {Gibbs} Measures on Finite Sets},
  journal = {Mathematical Physics, Analysis and Geometry},
  volume = {28},
  number = {1},
  pages = {6},
  year = {2025},
}

@article{chizat2022mean,
  author = {Chizat, L.},
  title = {Mean-Field {Langevin} Dynamics: Exponential Convergence and Annealing},
  journal = {Transactions on Machine Learning Research},
  year = {2022}
}

@inproceedings{suzuki2023convergence,
  author = {Suzuki, T. and Wu, D. and Nitanda, A.},
  title = {Convergence of Mean-Field {Langevin} Dynamics: Time-Space Discretization, Stochastic Gradient, and Variance Reduction},
  booktitle = {Advances in Neural Information Processing Systems},
  volume = {36},
  pages = {15545--15577},
  year = {2023}
}

@article{mei2018mean,
  author  = {Mei, S. and Montanari, A. and Nguyen, P.-M.},
  title   = {A mean field view of the landscape of two-layer neural networks},
  journal = {Proceedings of the National Academy of Sciences},
  volume  = {115},
  number  = {33},
  pages   = {E7665--E7671},
  year    = {2018},
}

@inproceedings{chizat2018global,
  author    = {Chizat, L. and Bach, F.},
  title     = {On the global convergence of gradient descent for over-parameterized models using optimal transport},
  booktitle = {Advances in Neural Information Processing Systems},
  volume    = {31},
  year      = {2018}
}

@article{rotskoff2022trainability,
  author  = {Rotskoff, G. and Vanden-Eijnden, E.},
  title   = {Trainability and accuracy of artificial neural networks: an interacting particle system approach},
  journal = {Communications on Pure and Applied Mathematics},
  volume  = {75},
  number  = {9},
  pages   = {1889--1935},
  year    = {2022},
}

@inproceedings{nitanda2022convex,
  author    = {Nitanda, A. and Wu, D. and Suzuki, T.},
  title     = {Convex analysis of the mean field {Langevin} dynamics},
  booktitle = {Proceedings of the 25th International Conference on Artificial Intelligence and Statistics},
  series    = {Proceedings of Machine Learning Research},
  volume    = {151},
  pages     = {9741--9757},
  year      = {2022}
}

@article{chen2022uniform,
  author  = {Chen, F. and Ren, Z. and Wang, S.},
  title   = {Uniform-in-time propagation of chaos for mean field {Langevin} dynamics},
  journal = {Annales de l'Institut Henri Poincar{\'e}, Probabilit{\'e}s et Statistiques},
  volume  = {61},
  number  = {4},
  pages   = {2357--2404},
  year    = {2025},
}

@inproceedings{nitanda2024improved,
  author    = {Nitanda, A.},
  title     = {Improved particle approximation error for mean field neural networks},
  booktitle = {Advances in Neural Information Processing Systems},
  volume    = {37},
  pages     = {113823--113845},
  year      = {2024}
}

@article{chazal2025computable,
  author  = {Chazal, C. and Kanagawa, H. and Shen, Z. and Korba, A. and Oates, C. J.},
  title   = {A computable measure of suboptimality for entropy-regularised variational objectives},
  journal = {arXiv preprint arXiv:2509.10393},
  year    = {2025}
}
\endgroup

\mainendmarker

\crefalias{section}{appendix}
\crefalias{subsection}{appendix}
\crefalias{subsubsection}{appendix}
\appendix

\section{Proofs for the mean-field objective and the particle representation}
\label{sec:background-proofs}
We prove the results in \Cref{sec:setting}, beginning with the characterisation of the mean-field minimiser and then deriving the joint and marginal representations of its particle approximation.

\subsection{The exact posterior and the objective decomposition}

\begin{proof}[Proof of \Cref{prop:ideal-posterior} and \Cref{prop:ideal-posterior-decomp}]
 Let $K$ be the closed convex hull of the $\Pi$-essential range of $\varphi$.
 For $u\in K$, let $Q_u$ be the probability measure satisfying
\begin{equation*}
Q_u(\dd\theta)
=
\frac{\exp\{-\nabla\PsiN(u)^\top\varphi(\theta)\}}
{\E_\Pi[\exp\{-\nabla\PsiN(u)^\top\varphi\}]}
\Pi(\dd\theta).
\end{equation*}
In addition, let $T(u)=\E_{Q_u}[\varphi]$.
Since $Q_u\ll\Pi$, its feature mean belongs to the closed convex hull of the $\Pi$-essential range of $\varphi$, and hence $T(u)\in K$.
Moreover, boundedness of $\varphi$ and continuity of $\nabla\PsiN$ imply by dominated convergence that $T:K\to K$ is continuous.
Since $K$ is compact and convex in its affine span, Brouwer's fixed-point theorem gives $u_\star\in K$ such that $u_\star=T(u_\star)$.
Writing $Q_\star=Q_{u_\star}$, we therefore have $u_\star=\mu_{Q_\star}$ and
\begin{equation*}
\frac{\dd Q_\star}{\dd\Pi}(\theta)
=
\frac{\exp\{-\nabla\PsiN(\mu_{Q_\star})^\top\varphi(\theta)\}}
{\E_\Pi[\exp\{-\nabla\PsiN(\mu_{Q_\star})^\top\varphi\}]}.
\end{equation*}
The density is bounded above and away from zero because $\varphi$ and $\nabla\PsiN$ are bounded on the relevant compact sets.
Substituting this identity into the relative entropy, and using the definition of the Bregman remainder, gives, for every $Q$ with finite objective,
\begin{equation*}
\calF(Q)-\calF(Q_\star)
=
\KL(Q;\,Q_\star)
+
D_{\PsiN}(\mu_Q,\mu_{Q_\star}).
\end{equation*}
Both terms on the right are nonnegative, so $Q_\star$ minimises $\calF$.
Moreover, equality forces $\KL(Q;\,Q_\star)=0$, and hence $Q=Q_\star$.
Thus the minimiser is unique, $Q_\star=\Qn$, and \eqref{eq:fixedpoint}--\eqref{eq:free-energy-identity} follow.
\end{proof}

\subsection{Centred representation}

\begin{proof}[Proof of \Cref{prop:bregman}]
Rearranging the fixed-point representation of $Q_n$ in \eqref{eq:fixedpoint}, we have that
\begin{equation*}
\frac{\dd\Pi}{\dd\Qn}(\theta)
=
Z_n
\exp\{\nabla\PsiN(\mu_{\Qn})^\top\varphi(\theta)\},
\qquad
Z_n
=
\E_\Pi\left[
\exp\{-\nabla\PsiN(\mu_{\Qn})^\top\varphi\}
\right].
\end{equation*}
It follows that, up to a factor independent of the particle configuration,
\begin{align*}
\frac{\dd\Qnm^a}{\dd\Qn^{\otimes m}}
&\propto
\exp\left\{
-m\PsiN(\mu_{\Qhat})
+
m\nabla\PsiN(\mu_{\Qn})^\top\mu_{\Qhat}
+
a(\Qhat)
\right\}\\
&\propto
\exp\left\{
-mD_{\PsiN}(\mu_{\Qhat},\mu_{\Qn})
+
a(\Qhat)
\right\},
\end{align*}
where the second proportionality above uses the definition of the Bregman remainder, namely, 
\begin{equation*}
D_{\PsiN}(\mu_{\Qhat},\mu_{\Qn})
=
\PsiN(\mu_{\Qhat})
-
\PsiN(\mu_{\Qn})
-
\nabla\PsiN(\mu_{\Qn})^\top
(\mu_{\Qhat}-\mu_{\Qn}).
\end{equation*}
Finally, normalising with respect to $\Qn^{\otimes m}$ yields the expression given in \eqref{eq:tilt}.
\end{proof}

\subsection{The one-particle marginal}

\begin{proof}[Proof of \Cref{prop:marginal-log-ratio}]
Integrating the density in \eqref{eq:tilt} over the remaining $m-1$ coordinates gives
\begin{equation*}
\frac{\dd\Qbar^a}{\dd\Qn}(\theta)
=
\int
\frac{\dd\Qnm^a}{\dd\Qn^{\otimes m}}
(\theta,\theta_{2:m})
\,\Qn^{\otimes(m-1)}(\dd\theta_{2:m}).
\end{equation*}
Substituting \eqref{eq:tilt} into this expression immediately yields \eqref{eq:exact-marginal-ratio}.
\end{proof}

\section{Proofs of the main finite-dimensional results}
\label{sec:main-proofs}

We now establish the differential identities underlying the corrections, before proving the results in \Cref{sec:main}.
The uniform partition-function and conditional expansions used in these proofs are established in \Cref{sec:expansion-proof}.
Throughout this section, \Cref{ass:bounded} holds unless stated otherwise.

\subsection{Linear response}
\label{sec:response}
For a smooth moment functional $a$, consider the perturbation
$
Q_\varepsilon
=
(1-\varepsilon)Q+\varepsilon\delta_{\{\theta\}}.
$
We then define the \textit{centred first variation} of $a$ according to 
\begin{equation*}
a'_Q(\theta)
=
Da(Q)[\delta_{\{\theta\}}-Q]
=
\left.
\frac{\dd}{\dd\varepsilon}
a(Q_\varepsilon)
\right|_{\varepsilon=0}.
\end{equation*}
For a smooth moment functional, $a(Q)=\mathfrak a(\E_Q[v])$, this is given explicitly by
\begin{equation}
a'_Q(\theta)
=
\nabla\mathfrak a(\E_Q[v])^\top
\bigl(v(\theta)-\E_Q[v]\bigr).
\label{eq:generic-first-variation}
\end{equation}
In particular, $\E_Q[a'_Q]=0$.
Next, for two bounded functions $f$ and $g$, we define
\begin{equation*}
\calG_Q(f,g)
=
\E_Q[(f-\E_Q[f])(g-\E_Q[g])]
-
\E_Q[y_Qf]^\top\bB_Q\E_Q[y_Qg].
\end{equation*}
By \eqref{eq:response}, this function is related to the response operator $\calR_Q$ according to
\begin{equation}
\label{eq:g-response-relation}
\calG_Q(f,g)
=
\E_Q[f\calR_Qg]
=
\E_Q[g\calR_Qf].
\end{equation}
The following lemma identifies the response operator $\calR_{\Qn}$ with the first-order change induced by a perturbation of the objective in \eqref{eq:feature-representation}.

\begin{lemma}
\label{lem:response}
For bounded $f$ and $g$, let $Q_{n,t}$ denote the minimiser of the perturbed objective
$\smash{
\calF(Q)-t\E_Q[f].
}
$
Then, for $t$ in a neighbourhood of zero, the corresponding feature mean and density depend smoothly on $t$, and
\begin{equation}
\left.
\frac{\dd}{\dd t}
\log\frac{\dd Q_{n,t}}{\dd\Pi}(\theta)
\right|_{t=0}
=
\calR_{\Qn}f(\theta),
\qquad
\left.
\frac{\dd}{\dd t}
\E_{Q_{n,t}}[g]
\right|_{t=0}
=
\calG_{\Qn}(f,g).
\label{eq:source-response}
\end{equation}
Moreover, for any smooth moment functional $a$,
\begin{equation}
\left.
\frac{\dd}{\dd t}
a(Q_{n,t})
\right|_{t=0}
=
\E_{\Qn}[a'_{\Qn}\calR_{\Qn}f]
=
\E_{\Qn}[f\calR_{\Qn}a'_{\Qn}].
\label{eq:source-functional}
\end{equation}
\end{lemma}

\begin{proof}
The perturbed objective has the same form as \eqref{eq:F}, with the additional linear term $-t\E_Q[f]$.
Its minimiser therefore satisfies
\begin{equation}
\label{eq:perturbed-fixed-point}
\frac{\dd Q_{n,t}}{\dd\Pi}(\theta)
\propto
\exp\left\{
tf(\theta)
-
\nabla\PsiN(\mu_{Q_{n,t}})^\top\varphi(\theta)
\right\}.
\end{equation}
Suppose we now write $\mu_t=\E_{Q_{n,t}}[\varphi]$.
Then, according to the relation in \eqref{eq:perturbed-fixed-point}, we have that
\begin{equation*}
\mu_t
=
\frac{
\E_\Pi\left[
\varphi
\exp\{tf-\nabla\PsiN(\mu_t)^\top\varphi\}
\right]
}{
\E_\Pi\left[
\exp\{tf-\nabla\PsiN(\mu_t)^\top\varphi\}
\right]
}.
\end{equation*}
Differentiating the above identity at $t=0$, and introducing the shorthand  $\smash{
\dot\mu
=
\left.\frac{\dd\mu_t}{\dd t}\right|_{t=0}
}
$,
then gives
\begin{equation*}
(\Id+\Sigma_{\Qn}H_{\Qn})\dot\mu
=
\E_{\Qn}[y_{\Qn}f].
\end{equation*}
The matrix $\Id+\Sigma_{\Qn}H_{\Qn}$ is invertible since $\Sigma_{\Qn}$ and $H_{\Qn}$ are positive semidefinite.
The finite-dimensional implicit-function theorem therefore gives smooth dependence of $\mu_t$ on $t$ in a neighbourhood of zero.
By the definition of $\bB_{\Qn}$ in \eqref{eq:response},
\begin{equation*}
H_{\Qn}\dot\mu
=
H_{\Qn}(\Id+\Sigma_{\Qn}H_{\Qn})^{-1}
\E_{\Qn}[y_{\Qn}f]
=
\bB_{\Qn}\E_{\Qn}[y_{\Qn}f].
\end{equation*}
Consequently, differentiating the normalised log density in \eqref{eq:perturbed-fixed-point} at $t=0$ gives
\begin{align*}
\left.
\frac{\dd}{\dd t}
\log\frac{\dd Q_{n,t}}{\dd\Pi}(\theta)
\right|_{t=0}
&=
f(\theta)-\E_{\Qn}[f]
-y_{\Qn}(\theta)^\top H_{\Qn}\dot\mu\\
&=
f(\theta)-\E_{\Qn}[f]
-y_{\Qn}(\theta)^\top\bB_{\Qn}\E_{\Qn}[y_{\Qn}f]
=
\calR_{\Qn}f(\theta).
\end{align*}
Further, using the definition in \eqref{eq:g-response-relation}, we have that
\begin{equation*}
\left.
\frac{\dd}{\dd t}
\E_{Q_{n,t}}[g]
\right|_{t=0}
=
\E_{\Qn}[g\calR_{\Qn}f]
=
\calG_{\Qn}(f,g).
\end{equation*}
Together, the previous two identities establish \eqref{eq:source-response}.
Finally, using the definition in \eqref{eq:generic-first-variation}, we have that
\begin{equation*}
\left.
\frac{\dd}{\dd t}
a(Q_{n,t})
\right|_{t=0}
=
\E_{\Qn}[a'_{\Qn}\calR_{\Qn}f].
\end{equation*}
Thus, using the symmetry of $\calG_{\Qn}$, it follows that
\begin{equation*}
\E_{\Qn}[a'_{\Qn}\calR_{\Qn}f]
=
\E_{\Qn}[f\calR_{\Qn}a'_{\Qn}],
\end{equation*}
which proves \eqref{eq:source-functional}.
The bounded feature and derivative assumptions make these local estimates uniform over $\norm{f}_\infty\leq1$.
\end{proof}

\subsection{First variation of the determinant}
\label{sec:determinant-variation}
We now obtain an explicit expression for the centred first variation of the determinant functional.
\begin{lemma}
\label{lem:alpha}
The centred first variation of the determinant functional $A$ is given by
\begin{equation}
A'_Q
=
\alpha_Q
:=
\frac12
\left\{
y_Q(\cdot)^\top\bB_Qy_Q(\cdot)
-
\tr(\bB_Q\Sigma_Q)
+
\zeta_Q^\top y_Q(\cdot)
\right\},
\label{eq:alpha}
\end{equation}
where
\begin{equation}
\bV_Q
=
\Sigma_Q-\Sigma_Q\bB_Q\Sigma_Q,
\qquad
\zeta_{Q,j}
=
\tr\{\bV_Q\,\partial_jH_Q\},
\label{eq:det-variation-quantities}
\end{equation}
and $\partial_jH_Q$ denotes the derivative of $\nabla^2\PsiN(u)$ with respect to its $j$th coordinate, evaluated at $u=\mu_Q$.
\end{lemma}

\begin{proof}
By Jacobi's formula for the differential of the log determinant, we have
\begin{align}
\hspace{-2mm} \dd A
&=
\frac12
\tr\left[
(\Id+\Sigma_QH_Q)^{-1}
\{\dd\Sigma_Q\,H_Q+\Sigma_Q\,\dd H_Q\}
\right]
=
\frac12
\tr\left(
\bB_Q\,\dd\Sigma_Q
+
\bV_Q\,\dd H_Q
\right),
\label{eq:A-differential}
\end{align}
where the second equality follows from \eqref{eq:response} and \eqref{eq:det-variation-quantities}.
In particular, note that
\begin{equation*}
(\Id+\Sigma_QH_Q)^{-1}\Sigma_Q
=
\Sigma_Q-\Sigma_Q\bB_Q\Sigma_Q
=
\bV_Q.
\end{equation*}
In the direction $\delta_{\{\theta\}}-Q$, the corresponding first variations of the feature mean, covariance, and Hessian are
\begin{align}
D\mu_Q[\delta_{\{\theta\}}-Q]
&=
y_Q(\theta),\nonumber
\\
D\Sigma_Q[\delta_{\{\theta\}}-Q]
&=
y_Q(\theta)y_Q(\theta)^\top-\Sigma_Q,
\label{eq:geometry-first-variations} \\
DH_Q[\delta_{\{\theta\}}-Q]
&=
\sum_j y_{Q,j}(\theta)\partial_jH_Q.
\nonumber
\end{align}
Substituting \eqref{eq:geometry-first-variations} into \eqref{eq:A-differential} gives
\begin{align*}
A'_Q(\theta)
&=
\frac12
\Big\{
y_Q(\theta)^\top\bB_Qy_Q(\theta)
-
\tr(\bB_Q\Sigma_Q)
+
\sum_j
y_{Q,j}(\theta)
\tr(\bV_Q\partial_jH_Q)
\Big\}
=
\alpha_Q(\theta),
\end{align*}
which proves \eqref{eq:alpha}.
Finally, using $\E_Q[y_Q]=0$ and $\E_Q[y_Qy_Q^\top]=\Sigma_Q$ in \eqref{eq:alpha} gives $\E_Q[\alpha_Q]=0$, as required for a centred first variation.
\end{proof}

\subsection{Uniform marginal expansion}
\label{sec:uniform-marginal-proof}
\begin{proof}[Proof of \Cref{thm:main}]
We first identify the leading coefficient in bounded expectations, before using the fixed-coordinate expansion in \Cref{lem:cavity} to obtain uniform control of the marginal density.
For a bounded function $f$, define the perturbed normalising constant
\begin{equation}
Z_{n,m}^a(t)
=
\int
\exp\left\{
-m\PsiN(\mu_{\Qhat})
+
mt\E_{\Qhat}[f]
+
a(\Qhat)
\right\}
\,\dd\Pi^{\otimes m}.
\label{eq:perturbed-normalising-constant}
\end{equation}
Due to \Cref{lem:partition-expansion}, we can expand the logarithm of this as
\begin{equation}
\log Z_{n,m}^a(t)
=
-m\left\{
\calF(Q_{n,t})
-
t\E_{Q_{n,t}}[f]
\right\}
+
a(Q_{n,t})
-
A_{Q_{n,t}}
+
\oo(m^{-1}).
\label{eq:partition-leading}
\end{equation}
This expansion, including its remainder, remains valid after one derivative with respect to $t$.
Differentiating \eqref{eq:partition-leading} at $t=0$, dividing by $m$, and using \Cref{lem:partition-derivative} gives
\begin{align}
\frac1m
\left.
\frac{\dd}{\dd t}
\log Z_{n,m}^a(t)
\right|_{t=0}
={}&
-
\left.
\frac{\dd}{\dd t}
\left\{
\calF(Q_{n,t})
-
t\E_{Q_{n,t}}[f]
\right\}
\right|_{t=0}
\nonumber\\
&+
\frac1m
\left.
\frac{\dd}{\dd t}
\left\{
a(Q_{n,t})-A_{Q_{n,t}}
\right\}
\right|_{t=0}
+
\oo(m^{-2}).
\label{eq:partition-derivative}
\end{align}
We now identify the three non-remainder terms in \eqref{eq:partition-derivative}.
First, differentiating \eqref{eq:perturbed-normalising-constant} gives
\begin{equation}
\frac1m
\left.
\frac{\dd}{\dd t}
\log Z_{n,m}^a(t)
\right|_{t=0}
=
\E_{\Qbar^a}[f].
\label{eq:source-marginal-identity}
\end{equation}
Second, since $Q_{n,t}$ minimises $\calF(Q)-t\E_Q[f]$, the derivative of the minimised objective is
\begin{equation*}
\left.
\frac{\dd}{\dd t}
\left\{
\calF(Q_{n,t})
-
t\E_{Q_{n,t}}[f]
\right\}
\right|_{t=0}
=
-\E_{\Qn}[f].
\end{equation*}
Finally, applying \eqref{eq:source-functional} separately to $a$ and $A$ gives
\begin{equation}
\left.
\frac{\dd}{\dd t}
\left\{
a(Q_{n,t})-A_{Q_{n,t}}
\right\}
\right|_{t=0}
=
\E_{\Qn}
\left[
f\calR_{\Qn}(a'_{\Qn}-A'_{\Qn})
\right].
\label{eq:amplitude-response}
\end{equation}
Substituting \eqref{eq:source-marginal-identity}--\eqref{eq:amplitude-response} into \eqref{eq:partition-derivative} then yields
\begin{equation}
\E_{\Qbar^a}[f]-\E_{\Qn}[f]
=
\frac1m
\E_{\Qn}
\left[
f\calR_{\Qn}(a'_{\Qn}-A'_{\Qn})
\right]
+
\oo(m^{-2}),
\label{eq:weak-amplitude-expansion}
\end{equation}
where the remainder follows from \Cref{lem:partition-derivative}.
Independently, \Cref{lem:cavity} with $k=1$ gives
\begin{equation}
\frac{\dd\Qbar^a}{\dd\Qn}
=
1+\frac{r_1}{m}+\oo(m^{-2}),
\label{eq:unidentified-density-expansion}
\end{equation}
where $r_1$ is bounded and the remainder is uniform outside a fixed $\Qn$-null set.
Integrating \eqref{eq:unidentified-density-expansion} against a bounded function $f$ gives
\begin{align}
\E_{\Qbar^a}[f]
&=
\E_{\Qn}
\left[
f\frac{\dd\Qbar^a}{\dd\Qn}
\right]
=
\E_{\Qn}[f]
+
\frac1m\E_{\Qn}[fr_1]
+
\oo(m^{-2}),
\label{eq:weak-density-expansion}
\end{align}
where the final remainder follows from the uniformity in \eqref{eq:unidentified-density-expansion}.
Comparing \eqref{eq:weak-density-expansion} with \eqref{eq:weak-amplitude-expansion} yields
\begin{equation*}
\E_{\Qn}
\left[
fr_1\right] = \E_{\Qn}\left[ f\calR_{\Qn}(a'_{\Qn}-A'_{\Qn})\right]
\end{equation*}
for every bounded $f$.
This implies, in particular, that
$
\smash{
r_1
=
\calR_{\Qn}(a'_{\Qn}-A'_{\Qn})
=
b_a,
}
$
$\Qn\text{-a.s.}$, which proves \eqref{eq:general-marginal-expansion}.
\end{proof}

\subsection{The original particle marginal}
\begin{corollary}[Extended version of \Cref{cor:ordinary-marginal}]
\label{cor:ordinary-marginal-full}
Suppose that \Cref{ass:bounded} holds.
Then, as $m\to\infty$,
\begin{equation}
\frac{\dd\Qbar}{\dd\Qn}
=
1-\frac{u_{\Qn}}{m}+\oo(m^{-2}),
\label{eq:ordinary-density}
\end{equation}
where the remainder is uniform outside a $\Qn$-null set.
Consequently, for any bounded observable $f$,
\begin{equation}
\E_{\Qbar}[f]-\E_{\Qn}[f]
=
-\frac{\E_{\Qn}[fu_{\Qn}]}{m}
+\oo(m^{-2}).
\label{eq:weak-bias}
\end{equation}
The total-variation and relative-entropy expansions in \eqref{eq:base-TV-KL} also hold.
\end{corollary}

\begin{proof}
Taking $a=0$ in \Cref{thm:main} gives $b_0=-u_{\Qn}$ and proves \eqref{eq:ordinary-density}.
Integrating this uniform expansion against a bounded function $f$ gives
\[
\E_{\Qbar}[f]-\E_{\Qn}[f]
=
-\frac{\E_{\Qn}[fu_{\Qn}]}{m}+\oo(m^{-2}),
\]
which is \eqref{eq:weak-bias}.
For the total-variation conclusion, using \eqref{eq:ordinary-density}, we have that
\begin{equation*}
\TV(\Qbar,\Qn)
=
\frac12
\E_{\Qn}
\left[
\left|
-\frac{u_{\Qn}}{m}
+
\oo(m^{-2})
\right|
\right]
=
\frac{\E_{\Qn}[|u_{\Qn}|]}{2m}
+
\oo(m^{-2}).
\end{equation*}
For the relative-entropy conclusions, let $\nu$ be any probability measure with $\nu\ll\Qn$, and write
$
\smash{
v_\nu
=
\frac{\dd\nu}{\dd\Qn}-1.
}
$
Since $\nu$ and $\Qn$ are both probability measures, we have $\E_{\Qn}[v_\nu]=0$.
Moreover,
\begin{align*}
\KL(\nu;\,\Qn)
=
\E_{\Qn}\big[(1+v_\nu)\log(1+v_\nu)\big], \qquad
\KL(\Qn;\,\nu)
&=
\E_{\Qn}\big[-\log(1+v_\nu)\big].
\end{align*}
For $\norm{v_\nu}_\infty$ sufficiently small, Taylor expansion around zero gives, uniformly,
\begin{align}
(1+v_\nu)\log(1+v_\nu)
&=
v_\nu+\frac12v_\nu^2+\oo(|v_\nu|^3),
\label{eq:forward-KL-Taylor}\\
-\log(1+v_\nu)
&=
-v_\nu+\frac12v_\nu^2+\oo(|v_\nu|^3).
\label{eq:reverse-KL-Taylor}
\end{align}
For the original marginal, take $\nu=\Qbar$.
Then, using \eqref{eq:ordinary-density}, it holds uniformly that
\begin{equation}
v_{\Qbar}
=
-\frac{u_{\Qn}}{m}
+
\oo(m^{-2}).
\label{eq:ordinary-density-error}
\end{equation}
Consequently, using \eqref{eq:ordinary-density-error}, we have uniformly that
\begin{equation}
v_{\Qbar}^2
=
\frac{u_{\Qn}^2}{m^2}
+
\oo(m^{-3}),
\qquad
|v_{\Qbar}|^3
=
\oo(m^{-3}).
\label{eq:ordinary-density-error-powers}
\end{equation}
Substituting \eqref{eq:ordinary-density-error-powers} into \eqref{eq:forward-KL-Taylor}, taking expectations under $\Qn$, and using the centring identity, we obtain the result in \eqref{eq:base-TV-KL}, namely, 
\begin{align*}
\KL(\Qbar;\,\Qn)
&=
\E_{\Qn}[v_{\Qbar}]
+
\frac12\E_{\Qn}[v_{\Qbar}^2]
+
\oo(m^{-3})
=
\frac{\E_{\Qn}[u_{\Qn}^2]}{2m^2}
+
\oo(m^{-3}). \qedhere
\end{align*}
\end{proof}

\subsection{The determinant correction}
\begin{corollary}[Extended version of \Cref{cor:determinant}]
\label{cor:determinant-full}
Suppose that \Cref{ass:bounded} holds.
Then there exists $C<\infty$ such that, for all sufficiently large $m$,
\begin{equation}
\norm{
\frac{\dd\Qbarc}{\dd\Qn}-1
}_\infty
\leq
\frac{C}{m^2}.
\label{eq:corrected-density}
\end{equation}
Consequently, the total-variation and relative-entropy bounds in \eqref{eq:corr-KL} hold.
\end{corollary}

\begin{proof}
Taking $a=A$ in \Cref{thm:main} gives $b_A=0$ and hence \eqref{eq:corrected-density}.
Its total-variation consequence follows from
\[
\TV(\Qbarc,\Qn)
=
\tfrac12\E_{\Qn}\!\left[
\left|\frac{\dd\Qbarc}{\dd\Qn}-1\right|
\right]
=\oo(m^{-2}).
\]
For a probability measure $\nu\ll\Qn$, write $v_\nu=\dd\nu/\dd\Qn-1$, as in the preceding proof.
For the determinant-corrected marginal, take $\nu=\Qbarc$.
Due to \eqref{eq:corrected-density}, we have
\begin{equation*}
\norm{v_{\Qbarc}}_\infty
=
\oo(m^{-2}).
\end{equation*}
Thus, in particular, 
$\smash{
\|v_{\Qbarc}^2\|_\infty
=
\oo(m^{-4})
}
$
and
$
\smash{
\||v_{\Qbarc}|^3\|_\infty
=
\oo(m^{-6}).
}
$
Applying \eqref{eq:forward-KL-Taylor} and \eqref{eq:reverse-KL-Taylor}, and again using the centring identity to eliminate the linear terms after integration, gives
\begin{equation*}
\KL(\Qbarc;\,\Qn)
+
\KL(\Qn;\,\Qbarc)
=
\oo(m^{-4}),
\end{equation*}
which proves \eqref{eq:corr-KL}.
\end{proof}

\subsection{Reversible correction}
\begin{proof}[Proof of \Cref{prop:metropolis}]
For brevity, and in a slight abuse of notation, write $\theta=\theta_{1:m}$ and $\theta'=\theta_{1:m}'$.
In addition, write $\smash{w(\theta)=e^{A_{\widehat Q_m}}}$, set
$
w_-=\inf_\theta w(\theta)
$
and
$
w_+=\sup_\theta w(\theta),
$
and let $c=\E_{\Qnm}[w]$.
Using the fact that $\dd\Qc/\dd\Qnm=w/c$, the stationary transition measure associated with accepted proposals is
\begin{equation*}
\Qc(\dd\theta)
K_m(\theta,\dd\theta')
\alpha(\theta,\theta')
=
\frac1c
\Qnm(\dd\theta)
K_m(\theta,\dd\theta')
\min\{w(\theta),w(\theta')\}.
\end{equation*}
Since $K_m$ is reversible with respect to $\Qnm$, this expression is symmetric in $\theta$ and $\theta'$, and hence the corrected kernel is reversible with respect to $\Qc$; this is the usual Metropolis--Hastings detailed-balance argument \citep{tierney1998note}.
Moreover, since $\alpha(\theta,\theta')=1\wedge\{w(\theta')/w(\theta)\}$ and $w_-\leq w\leq w_+$, we have
\begin{equation*}
\alpha(\theta,\theta')
\geq
\frac{w_-}{w_+}
\geq
e^{-\Delta_A}.
\end{equation*}
This proves the acceptance-probability bound.
Let $\mathcal E_m$ and $\mathcal E_m^{\mathrm c}$ denote the Dirichlet forms of $K_m$ and $K_m^{\mathrm c}$, where for a $\pi$-reversible kernel $P$ we have that
\begin{equation*}
\mathcal E_P(g,g)
=
\frac12\iint\{g(\theta')-g(\theta)\}^2\,\pi(\dd\theta)\,P(\theta,\dd\theta').
\end{equation*}
The accepted-transition measure given above, together with the variational representation of the variance, then gives
\begin{equation}
\mathcal E_m^{\mathrm c}(g,g)
\geq
\frac{w_-}{c}\mathcal E_m(g,g),
\qquad
\Var_{\Qc}(g)
\leq
\frac{w_+}{c}\Var_{\Qnm}(g).
\label{eq:dirichlet-variance-comparison}
\end{equation}
Since the Poincar\'e spectral gap is $\operatorname{gap}(P)=\inf_g\mathcal E_P(g,g)/\Var_\pi(g)$, with the infimum over nonconstant $g\in L^2(\pi)$ \citep[e.g.,][pp.~5--6]{sherlock2018reversible}, it follows from \eqref{eq:dirichlet-variance-comparison} that
\begin{equation*}
\operatorname{gap}(K_m^{\mathrm c})
\geq
\frac{w_-}{w_+}\operatorname{gap}(K_m)
\geq
e^{-\Delta_A}\operatorname{gap}(K_m).
\end{equation*}
This proves the spectral gap result.
Finally, for the bounded quadratic Hilbert-space objective, \eqref{eq:fredholm-A}, $\log(1+x)\leq x$, and $\tr(\Sigma_Q)\leq R^2$ give $0\leq A_Q\leq\lambda_nR^2$, and hence $\Delta_A\leq\lambda_nR^2$.
\end{proof}

\subsection{Postprocessing correction}
\begin{proof}[Proof of \Cref{thm:postprocessing}]
By boundedness of the feature map and smoothness on the compact moment set, $u_Q(\theta)$ is uniformly bounded over the admissible laws $Q$ and parameters $\theta$.
Moreover, by \eqref{eq:response},
\begin{equation}
\E_Q[u_Q]
=
\E_Q[\calR_QA'_Q]
=
0.
\label{eq:u-centering}
\end{equation}
For a fixed particle configuration, suppose we write $\smash{u_j=u_{\Qhat}(\theta_j)}$ for $j=1,\ldots,m$.
Applying \eqref{eq:u-centering} with $\smash{Q=\Qhat}$ gives
\begin{equation}
\frac1m\sum_{j=1}^m u_j
=
\E_{\Qhat}[u_{\Qhat}]
=
0.
\label{eq:empirical-u-centering}
\end{equation}
Using the definition of the weights in \eqref{eq:postprocess} and Taylor expanding the exponential uniformly, we obtain
\begin{align*}
m\omega_{m,1}
&=
\frac{\exp(u_1/m)}
{m^{-1}\sum_{j=1}^m\exp(u_j/m)}=
\frac{
1+u_1/m+\oo(m^{-2})
}{
1+m^{-2}\sum_{j=1}^m u_j+\oo(m^{-2})
}\\
&=
1+\frac{u_{\Qhat}(\theta_1)}{m}
+\oo(m^{-2}),
\end{align*}
where the linear term in the denominator vanishes by \eqref{eq:empirical-u-centering}.
Thus, uniformly over particle configurations,
\begin{equation}
m\omega_{m,1}
=
1+\frac{u_{\Qhat}(\theta_1)}{m}
+\oo(m^{-2}).
\label{eq:weight-expansion}
\end{equation}
We next replace the empirical quantity $\smash{u_{\Qhat}}$ by its population counterpart.
For fixed $\theta$, the map $\smash{Q\mapsto u_Q(\theta)}$ is a smooth function of finitely many bounded moments.
Taylor expanding this map around $\Qn$, and applying the conditional moment bounds in \eqref{eq:cavity-first-moment}--\eqref{eq:cavity-second-moment} with $k=1$, gives
\begin{equation}
\E_{\Qnm}
\big[
u_{\Qhat}(\theta)
\mid
\theta_1=\theta
\big]
=
u_{\Qn}(\theta)
+
\oo(m^{-1}),
\label{eq:conditional-u}
\end{equation}
uniformly in $\theta$.
Indeed, the linear Taylor term is controlled by the first conditional bound in \eqref{eq:cavity-first-moment}--\eqref{eq:cavity-second-moment}, while the quadratic remainder is controlled by the second, with all relevant derivatives uniformly bounded.
Taking the conditional expectation of \eqref{eq:weight-expansion} and using \eqref{eq:conditional-u}, we therefore obtain
\begin{equation}
\E_{\Qnm}
\big[
m\omega_{m,1}
\mid
\theta_1=\theta
\big]
=
1+\frac{u_{\Qn}(\theta)}{m}
+\oo(m^{-2}),
\label{eq:conditional-weight-expansion}
\end{equation}
uniformly in $\theta$.
We now identify the density of the expected postprocessed measure.
For any bounded measurable $f$, exchangeability of $\Qnm$ gives
\begin{align*}
\E_{\Qbar^{\mathrm{post}}}[f]
&=
\E_{\Qnm}
\Big[
\sum_{j=1}^m
\omega_{m,j}f(\theta_j)
\Big]=
\E_{\Qnm}
\left[
m\omega_{m,1}f(\theta_1)
\right].
\end{align*}
Conditioning on $\theta_1$ and using that the first marginal of $\Qnm$ is $\Qbar$, it then follows that
\begin{align}
\E_{\Qbar^{\mathrm{post}}}[f]
&=
\E_{\Qnm}
\left[
f(\theta_1)
\E_{\Qnm}
\left[
m\omega_{m,1}
\mid
\theta_1
\right]
\right]\nonumber
\\
&=
\E_{\Qbar}
\left[
f(\theta)
\E_{\Qnm}
\left[
m\omega_{m,1}
\mid
\theta_1=\theta
\right]
\right].
\label{eq:postprocessed-expectation}
\end{align}
Since \eqref{eq:postprocessed-expectation} identifies the Radon--Nikodym derivative of $\Qbar^{\mathrm{post}}$ with respect to $\Qbar$, the chain rule for Radon--Nikodym derivatives gives
\begin{equation}
\frac{\dd\Qbar^{\mathrm{post}}}{\dd\Qn}(\theta)
=
\frac{\dd\Qbar}{\dd\Qn}(\theta)
\E_{\Qnm}
\left[
m\omega_{m,1}
\mid
\theta_1=\theta
\right].
\label{eq:postprocessed-density-identity}
\end{equation}
Finally, combining \eqref{eq:ordinary-density}, \eqref{eq:conditional-weight-expansion}, and \eqref{eq:postprocessed-density-identity} gives the relative-density claim in \eqref{eq:postprocess-rate-infty-norm}, namely, 
\begin{align*}
\frac{\dd\Qbar^{\mathrm{post}}}{\dd\Qn}(\theta)
&=
\left\{
1-\frac{u_{\Qn}(\theta)}{m}
+\oo(m^{-2})
\right\}
\left\{
1+\frac{u_{\Qn}(\theta)}{m}
+\oo(m^{-2})
\right\}
=
1+\oo(m^{-2}),
\end{align*}
uniformly in $\theta$.
The forward and reverse relative-entropy bounds now follow from \eqref{eq:forward-KL-Taylor} and \eqref{eq:reverse-KL-Taylor}, since the relative-density error is centred and uniformly of order $m^{-2}$.

\end{proof}

\subsection{Consequences for downstream quantities}
The two corollaries given in the main text (\Cref{cor:predictive-pro,cor:predictive-nn}) can be obtained as special cases of the following more general result.

\begin{proposition}
\label{prop:predictive}
Suppose that \Cref{ass:bounded} holds, and let $\nu_m\in\{\Qbarc,\Qbar^{\mathrm{post}}\}$.
Let $K$ be a probability kernel from $\Theta$ to a measurable space $\mathcal Y$, so that $K(\theta,\cdot)$ is a probability measure on $\mathcal Y$ for each $\theta\in\Theta$, and write $\nu K=\int K(\theta,\cdot)\,\nu(\dd\theta)$.
Then
\begin{align*}
\Big\|\frac{\dd(\nu_mK)}{\dd(\Qn K)}-1\Big\|_\infty
&=
\oo(m^{-2}),
\\
\KL(\nu_mK;\,\Qn K)+\KL(\Qn K;\,\nu_mK)
&=
\oo(m^{-4}).
\end{align*}
Moreover, there exists $\delta_m=\oo(m^{-2})$ such that $|\E_{\nu_m}[g]-\E_{\Qn}[g]|\leq\delta_m\E_{\Qn}[|g|]$ for every $g\in L^1(\Qn)$.
\end{proposition}

\begin{proof}[Proof of \Cref{prop:predictive}]
Fix $\nu=\nu_m\in\{\Qbarc,\Qbar^{\mathrm{post}}\}$ and write $r=\dd\nu/\dd\Qn$.
By \Cref{cor:determinant-full} and \Cref{thm:postprocessing},
$
\delta_m=\|r-1\|_\infty=\oo(m^{-2}).
$
For all sufficiently large $m$, we have $\delta_m<1$, and for every measurable set $B\subseteq\mathcal Y$,
\[
(\nu K)(B)
=
\int K(\theta,B)r(\theta)\,\Qn(\dd\theta)
\in
\big[(1-\delta_m)(\Qn K)(B),(1+\delta_m)(\Qn K)(B)\big].
\]
Thus $\nu K\ll\Qn K$ and
$
\|\dd (\nu K)/\dd (\Qn K)-1\|_\infty\leq\delta_m=\oo(m^{-2}).
$
Applying the data-processing inequality for relative entropy in both directions to the probability kernel $K$ \citep[Theorem~7.4]{polyanskiy2025information} gives
\[
\KL(\nu K;\,\Qn K)+\KL(\Qn K;\,\nu K)
\leq
\KL(\nu;\,\Qn)+\KL(\Qn;\,\nu)
=\oo(m^{-4}),
\]
where the final bound follows from \Cref{cor:determinant} and \Cref{thm:postprocessing}.
Finally, for $g\in L^1(\Qn)$, we have $|\E_\nu[g]-\E_{\Qn}[g]|=|\E_{\Qn}[(r-1)g]|\leq\delta_m\E_{\Qn}[|g|]$.
\end{proof}

\begin{proof}[Proof of \Cref{cor:predictive-pro,cor:predictive-nn}]
For \Cref{cor:predictive-pro}, take $K(\theta,\cdot)=P_\theta$ in \Cref{prop:predictive}, so that $\nu K=P_\nu$ for every $\nu\in\calP(\Theta)$.
For \Cref{cor:predictive-nn}, the final statement of \Cref{prop:predictive} with $g=h(\cdot;x)$ gives $|f_{\nu_m}(x)-f_{\Qn}(x)|\leq\delta_m\E_{\Qn}[|h(\cdot;x)|]\leq\kappa\delta_m$.
Since $\delta_m$ does not depend on $x$, taking the supremum over $x$ gives the result.
\end{proof}

\section{Smooth expansions with uniform remainders}
\label{sec:expansion-proof}
We now establish the lemmas used to prove \Cref{thm:main} in \Cref{sec:uniform-marginal-proof} (\Cref{lem:partition-expansion,lem:partition-derivative,lem:cavity}).
These results expand the normalising constant and the finite-particle marginal density in powers of $m^{-1}$, with remainders that are uniform under bounded changes of the reference law, that remain controlled after differentiation along perturbations, and that still hold when finitely many coordinates are held fixed.
We obtain these properties by expanding expectations of smooth functions of the empirical mean.
Using bounded features, we can control the Taylor remainders locally.
Meanwhile, convexity allows us to control the exponential weight outside of the central region.

\subsection{Edgeworth expansion for smooth test functions}
\label{sec:replacement}
We first give an Edgeworth-type expansion for expectations of smooth functions of a normalised sum.
For a centred bounded random vector $X\in\R^d$ with possibly singular covariance $\Gamma$, let $X_1,\ldots,X_m$ be independent copies of $X$ and set
\begin{equation*}
S_m
=
m^{-1/2}\sum_{i=1}^m X_i,
\qquad
G\sim\mathcal N(0,\Gamma).
\end{equation*}
Let $\kappa_j$ denote the order-$j$ cumulant tensor of $X$, so that $\kappa_1=0$ and $\kappa_2=\Gamma$.
In addition, for an order-$r$ tensor $T$, write
\begin{equation*}
(T:D^r)h
=
\sum_{i_1,\ldots,i_r=1}^d
T_{i_1\cdots i_r}
\frac{\partial^r h}
{\partial x_{i_1}\cdots\partial x_{i_r}}
\end{equation*}
for its contraction with the $r$th derivative tensor of $h$.
That is, $T:D^r$ is the differential operator obtained by weighting the mixed $r$th derivatives of $h$ by the corresponding entries of $T$.

\begin{lemma}
\label{lem:smooth-weak}
Fix an integer $J\geq0$.
Suppose $X$ is centred with $\norm{X}\leq M$, and let $h$ have sufficiently many continuous derivatives of at most polynomial growth.
Then
\begin{equation}
\E[h(S_m)]
=
\sum_{j=0}^J
m^{-j/2}
\E[(\mathsf P_jh)(G)]
+
\oo(m^{-(J+1)/2}),
\label{eq:smooth-edgeworth}
\end{equation}
where the constant-coefficient differential operators $\mathsf P_j$ are determined, to any given finite order, by
\begin{equation}
\sum_{j\geq0}\varepsilon^j\mathsf P_j
=
\exp\Big\{
\sum_{r\geq3}
\frac{\varepsilon^{r-2}}{r!}
\kappa_r:D^r
\Big\}.
\label{eq:edgeworth-operators}
\end{equation}
The remainder is uniform when $M$ and the required polynomial derivative bounds are uniform.
Meanwhile, the first four operators are given by
\begin{align}
\mathsf P_0&=I, \qquad
\mathsf P_1=\frac16\kappa_3:D^3,
\qquad
\mathsf P_2=\frac1{24}\kappa_4:D^4+\frac1{72}(\kappa_3\otimes\kappa_3):D^6,
\nonumber \\
\mathsf P_3&=\frac1{120}\kappa_5:D^5+\frac1{144}(\kappa_3\otimes\kappa_4):D^7+\frac1{1296}\kappa_3^{\otimes3}:D^9.
\nonumber
\end{align}
Finally, every derivative order appearing in $\mathsf P_j$ has the same parity as $j$.
\end{lemma}

\begin{proof}
This is a classical Edgeworth expansion for smooth test functions; see, for example, \citet{gotze1978asymptotic}.
We here give an explicit proof in order to obtain the uniform remainder bounds required.
Let $G_1\sim\mathcal N(0,\Gamma)$ and define the commuting convolution operators
\begin{align}
T_mh(z)
&=
\E[h(z+X/\sqrt m)],
\label{eq:t-m} \\
P_mh(z)
&=
\E[h(z+G_1/\sqrt m)].
\label{eq:p-m}
\end{align}
In addition, set $D_m=T_m-P_m$.
Since $X$ and $G_1$ have matching first two moments, Taylor expansion to second order around $z$ gives
\begin{align*}
D_mh(z)
&=
\E\left[
h(z+X/\sqrt m)-h(z+G_1/\sqrt m)
\right]
=
\oo\{m^{-3/2}(1+\norm{z}^q)\},
\end{align*}
where $q$ is a common polynomial-growth exponent for the required derivatives.
This follows because the constant, linear, and quadratic terms cancel, while the third-order remainders are bounded by $m^{-3/2}(1+\norm{z}^q)$ times suitable moments of $X$ and $G_1$.
The bound is uniform for test functions whose derivatives up to order three satisfy fixed polynomial-growth bounds.
Iterating this argument, we arrive at 
\begin{equation}
D_m^jh(z)=\oo\{m^{-3j/2}(1+\norm{z}^q)\}
\label{eq:d-j-m-bound}
\end{equation}
with a loss of $3j$ derivatives, uniformly whenever the corresponding moment and derivative bounds are uniform.
Next, for $m>J$, applying Taylor's theorem to $(P_m+sD_m)^m$ as a function of $s$ yields
\begin{align}
\hspace{-4mm} T_m^m
\!=\!
\sum_{j=0}^{J}
\binom mj
P_m^{m-j}D_m^j
\!+\!
(J+1)\binom m{J+1}
\int_0^1
(1-s)^J
(P_m+sD_m)^{m-J-1}
D_m^{J+1}
\,\dd s.
\label{eq:operator-remainder}
\end{align}
Since
$
P_m+sD_m=(1-s)P_m+sT_m,
$
it follows from \eqref{eq:t-m}--\eqref{eq:p-m} that this operator is a convolution with the mixture
$
(1-s)\,\mathrm{Law}(G_1/\sqrt m)+s\,\mathrm{Law}(X/\sqrt m).
$
Its $k$th power therefore corresponds to adding $k$ independent centred mixture increments, each scaled by $m^{-1/2}$.
For $k\leq m$, the required moments of the resulting sums are bounded uniformly in $s\in[0,1]$ and $k$.
Hence, the powers $(P_m+sD_m)^k$ with $k\leq m$ preserve polynomial-growth bounds uniformly in $s$ and $k$.
Together with \eqref{eq:d-j-m-bound}, this shows that the integral remainder term in \eqref{eq:operator-remainder} is of order
\begin{equation}
\oo\{m^{J+1}m^{-3(J+1)/2}\}
=
\oo(m^{-(J+1)/2}).
\label{eq:operator-remainder-bound}
\end{equation}
It remains to expand the retained terms in the first line of \eqref{eq:operator-remainder}.
First, a Taylor expansion of $D_m$ to any prescribed finite order gives
\begin{equation}
D_mh(z)
=
\sum_{r\geq3}
\frac{m^{-r/2}}{r!}
\left\{
\E[X^{\otimes r}]
-
\E[G_1^{\otimes r}]
\right\}
:
D^rh(z)
+
\text{remainder},
\label{eq:Dm-Taylor-expansion}
\end{equation}
where the sum is truncated at the order required to identify the desired coefficient, and the remainder is controlled by the corresponding higher derivatives.
The other factor in each retained term in \eqref{eq:operator-remainder}, namely $P_m^{m-j}$, is a convolution with $\mathcal N\{0,(1-j/m)\Gamma\}$, since $P_m$ is itself a convolution with $\mathcal N(0,\Gamma/m)$.
Writing $G_v\sim\mathcal N(0,v\Gamma)$, the Gaussian heat-semigroup identity
\begin{equation}
\frac{\dd}{\dd v}\E[h(G_v)]
=
\frac12
\E[(\Gamma:D^2)h(G_v)]
\label{eq:Gaussian-heat-identity}
\end{equation}
gives a finite Taylor expansion of $P_m^{m-j}$ around $v=1$.
Thus, substituting \eqref{eq:Dm-Taylor-expansion} and the expansion generated by \eqref{eq:Gaussian-heat-identity} into the retained terms of \eqref{eq:operator-remainder} yields a finite expansion in powers of $m^{-1/2}$, with all remainders controlled by finitely many moments and polynomial derivative bounds.

It remains to identify the coefficients in this expansion.
Since $X$ is bounded, its cumulant generating function is smooth in a neighbourhood of the origin, and
\begin{equation}
m\log\E[e^{t^\top X/\sqrt m}]
=
\frac12t^\top\Gamma t
+
\sum_{r\geq3}
\frac{m^{1-r/2}}{r!}
\kappa_r[t,\ldots,t].
\label{eq:cumulant-expansion}
\end{equation}
Factoring the Gaussian term out of \eqref{eq:cumulant-expansion} and collecting equal powers of $m^{-1/2}$ identifies the coefficients obtained above with the operators $\mathsf P_j$ given in \eqref{eq:edgeworth-operators}.
At any fixed order only finitely many terms contribute, so this identification of the coefficients is finite, and does not require interchanging an infinite series with an expectation.
Combining this identification with \eqref{eq:operator-remainder} and \eqref{eq:operator-remainder-bound} proves \eqref{eq:smooth-edgeworth}.
Finally, a product contributing to the coefficient of order $j$ satisfies $j=\sum_i(r_i-2)$, while its derivative order is $\sum_i r_i$.
The two differ by an even integer, which proves the parity assertion.
\end{proof}

Since \Cref{lem:smooth-weak} holds for any bounded centred $X$ and any test function $h$ with polynomially growing derivatives, it also applies to test functions multiplied by a fixed polynomial, and to $X$ augmented by finitely many bounded coordinates.
These include the perturbation direction $f$ in \Cref{lem:response}, with the remainder uniform over $\norm{f}_\infty\leq1$.
Below, we use these extensions to control derivatives of normalising constants and conditional expectations.

\subsection{Expansion of the centred partition function}
We now obtain an expansion for the normalising constant appearing in \eqref{eq:tilt}, with $\Qn$ replaced by a general reference law $Q$.
This is the quantity $I_m^a(Q)$ defined below.

\begin{lemma}
\label{lem:partition-expansion}
Under \Cref{ass:bounded}, let $a$ be a smooth moment functional and define
\begin{equation}
I_m^a(Q)
=
\E_{Q^{\otimes m}}
\exp\left\{
-mD_{\PsiN}(\mu_{\Qhat},\mu_Q)
+
a(\Qhat)
\right\}.
\label{eq:Im-arbitrary}
\end{equation}
For every fixed integer $J\geq0$, there are bounded smooth moment coefficients $c_j(Q;a)$ such that
\begin{equation}
I_m^a(Q)
=
e^{a(Q)-A_Q}
\Big\{
1+\sum_{j=1}^{J}\frac{c_j(Q;a)}{m^j}
+\oo(m^{-(J+1)})
\Big\}.
\label{eq:partition-full}
\end{equation}
The coefficients and remainder are uniform over probability laws $Q$.
The same conclusion holds when $a$ is replaced by a finite expansion in $m^{-1}$ whose coefficients are uniformly bounded smooth moment functionals.
\end{lemma}

\begin{proof}
Write $a(Q)=\mathfrak a(\E_Q[v])$ and $\eta=\E_Q[v]$, and let $P$ denote the coordinate projection that selects $\varphi$, so that $\varphi=Pv$ and $\mu_Q=P\eta$.
Let $\varepsilon=m^{-1/2}$ and set
\begin{equation*}
S_m
=
\sqrt m
\left\{
\E_{\Qhat}[v]-\eta
\right\}.
\end{equation*}
We then have
$
\mu_{\Qhat}
=
P\E_{\Qhat}[v]
=
\mu_Q+\varepsilon PS_m,
$
and
$
a(\Qhat)
=
\mathfrak a(\eta+\varepsilon S_m).
$
The exponent in the normalising constant in \eqref{eq:Im-arbitrary} can thus be written in the form
\begin{equation}
-mD_{\PsiN}(\mu_{\Qhat},\mu_Q)
+
a(\Qhat)
=
-mD_{\PsiN}(\mu_Q+\varepsilon PS_m,\mu_Q)
+
\mathfrak a(\eta+\varepsilon S_m).
\label{eq:empirical-exponent-representation}
\end{equation}
We now expand the two terms on the right-hand side.
Writing $z$ for a generic value of $S_m$, and using the definition of the Bregman remainder, the fact that $\varepsilon=m^{-1/2}$, and $H_Q=\nabla^2\PsiN(\mu_Q)$, Taylor expanding the two terms gives
\begin{align}
\vspace{-5mm}\!-mD_{\PsiN}(\mu_Q+\varepsilon Pz,\mu_Q)
\!&=\!
-\frac12(Pz)^\top H_Q(Pz)
\!-\!
\sum_{j=1}^{L}
\varepsilon^j
\frac{
D^{j+2}\PsiN(\mu_Q)[(Pz)^{j+2}]
}{
(j+2)!
}
\!+\!
R^{\Psi}_{L,m}(z)
\nonumber
\\
\mathfrak a(\eta+\varepsilon z)
&=
\mathfrak a(\eta)
+
\sum_{j=1}^{L}
\varepsilon^j
\frac{
D^j\mathfrak a(\eta)[z^j]
}{
j!
}
+
R^{a}_{L,m}(z).
\nonumber
\end{align}
Summing these, and writing
$
R_{L,m}
=
R^{\Psi}_{L,m}
+
R^{a}_{L,m}
$, 
the Taylor expansion for \eqref{eq:empirical-exponent-representation} thus reads
\begin{align}
&-mD_{\PsiN}(\mu_Q+\varepsilon Pz,\mu_Q)
+
\mathfrak a(\eta+\varepsilon z)
=
\mathfrak a(\eta)
-
\frac12(Pz)^\top H_Q(Pz)
\nonumber\\
&\qquad\qquad+
\sum_{j=1}^{L}
\varepsilon^j
\left\{
\frac{D^j\mathfrak a(\eta)[z^j]}{j!}
-
\frac{
D^{j+2}\PsiN(\mu_Q)[(Pz)^{j+2}]
}{
(j+2)!
}
\right\}
+
R_{L,m}(z).
\label{eq:exponent-taylor}
\end{align}
Finally, exponentiating \eqref{eq:exponent-taylor} to any fixed finite order, we have that
\begin{equation}
e^{-mD_{\PsiN}(\mu_Q+\varepsilon Pz,\mu_Q)+\mathfrak a(\eta+\varepsilon z)}
=
e^{\mathfrak a(\eta)}
e^{-\frac12(Pz)^\top H_Q(Pz)}
\Big\{
\sum_{j=0}^{L}\varepsilon^j p_j(z)
+
\overline R_{L,m}(z)
\Big\},
\label{eq:integrand-expansion}
\end{equation}
where $p_0=1$, and $p_j$ are polynomials satisfying
$
p_j(-z)=(-1)^jp_j(z).
$
We now deal with each of the terms on the right-hand side in turn.

We begin by controlling the remainders in \eqref{eq:exponent-taylor} and \eqref{eq:integrand-expansion}.
Suppose we restrict to the region $\norm{z}\leq m^\delta$ for a fixed and sufficiently small $\delta>0$, so that, for all sufficiently large $m$, $\mu_Q+\varepsilon Pz$ and $\eta+\varepsilon z$ remain in fixed neighbourhoods on which $\PsiN$ and $\mathfrak a$ have uniformly bounded derivatives.
Since $m\varepsilon^2=1$, Taylor's integral remainder then gives
\begin{equation*}
|R_{L,m}(z)|
\leq
C\varepsilon^{L+1}
(
1+\norm{z}^{L+3}
).
\end{equation*}
On the same region, the terms beyond the quadratic in \eqref{eq:exponent-taylor} are uniformly bounded, so expanding their exponential to a sufficiently high fixed order gives
\begin{equation*}
|\overline R_{L,m}(z)|
\leq
C\varepsilon^{L+1}
(
1+\norm{z}^{M_L}
)
\end{equation*}
for some finite $M_L$.
Since $v$ is bounded, the fixed-order moments of $S_m$ are uniformly bounded over $Q$.

Outside this region, Hoeffding's inequality applied to the finitely many coordinates of $S_m$ gives constants $c,C>0$, independent of $Q$ and $m$, such that
\begin{equation}
\sup_Q
\mathbb P_{Q^{\otimes m}}
\left(
\norm{S_m}>r
\right)
\leq
C e^{-cr^2},
\qquad
r\geq0.
\label{eq:Sm-tail-bound}
\end{equation}
In particular, taking $r=m^\delta$, this probability is smaller than $m^{-K}$ for every fixed $K>0$ and all sufficiently large $m$.
Likewise, we have that
\begin{equation*}
\E_{Q^{\otimes m}}[(1+\norm{S_m}^k)\mathbf 1\{\norm{S_m}>m^\delta\}]=\oo(m^{-K})
\end{equation*}
for every fixed $k$ and $K$, by \eqref{eq:Sm-tail-bound}.
On the other hand, the integrand in \eqref{eq:Im-arbitrary} is bounded above by $e^{\sup a}$, since $D_{\PsiN}\geq0$ by convexity of $\PsiN$ and $a$ is uniformly bounded on the compact moment set.
Similarly, the approximation terms in \eqref{eq:integrand-expansion} are bounded by a fixed polynomial in $z$, since $H_Q$ is positive semidefinite.
Consequently, both the exact integrand and the approximation terms contribute only $\oo(m^{-K})$ on $\{\norm{S_m}>m^\delta\}$, for any prescribed $K$.
Combining this tail estimate with the bound on the central region gives the required bound on the integrated remainder, uniformly over $Q$.

Having dealt with the remainder, we now handle the retained terms using \Cref{lem:smooth-weak}.
Set $L=2J+1$ in \eqref{eq:integrand-expansion}.
We then apply \Cref{lem:smooth-weak}, with $X=v-\eta$ under $Q$, to the functions
$
\smash{
h_j(z)
=
e^{-\frac12(Pz)^\top H_Q(Pz)}p_j(z).
}
$
Since $H_Q$ is positive semidefinite and uniformly bounded, their derivatives have polynomial growth uniformly over $Q$, including when $H_Q$ or the covariance of $v$ is singular.
Applying \Cref{lem:smooth-weak} to $h_j$ to order $2J+1-j$ and combining with the remainder bounds above gives
\begin{equation*}
I_m^a(Q)
=
e^{a(Q)}
\sum_{j+k\leq 2J+1}
\varepsilon^{j+k}\,
\E[(\mathsf P_kh_j)(G)]
+
\oo(m^{-(J+1)}).
\end{equation*}
Moreover, $h_j$ has parity $j$, since $p_j$ does and the quadratic factor is even, while every derivative order appearing in $\mathsf P_k$ has parity $k$ by \Cref{lem:smooth-weak}.
Hence $\mathsf P_kh_j$ has parity $j+k$, and since $G$ is a centred Gaussian vector, $\E[(\mathsf P_kh_j)(G)]=0$ whenever $j+k$ is odd.
Thus only even powers of $\varepsilon=m^{-1/2}$ remain, which yields an expansion through order $m^{-J}$ with remainder $\oo(m^{-(J+1)})$.

It remains to identify the leading coefficient, and to show that the remaining coefficients are bounded smooth moment functionals.
Since $\mathsf P_0=I$ and $p_0=1$, the leading term in the expansion above is $\smash{e^{a(Q)}\E[h_0(G)]}$, where $\smash{h_0(z)=e^{-\frac12(Pz)^\top H_Q(Pz)}}$.
Moreover, since $G\sim\mathcal N(0,\Gamma)$ with $\Gamma=\Cov_Q(v)$ and $\varphi=Pv$, we have
$\smash{
PG
\sim
\mathcal N(0,P\Gamma P^\top)
=
\mathcal N(0,\Sigma_Q).
}
$
The standard Gaussian quadratic identity therefore gives
\begin{equation}
\E\left[
e^{-\frac12(PG)^\top H_Q(PG)}
\right]
=
\det(\Id+\Sigma_QH_Q)^{-1/2}
=
e^{-A_Q}.
\label{eq:leading-Gaussian-normaliser}
\end{equation}
The leading term is therefore $e^{a(Q)-A_Q}$.
The remaining coefficients are finite combinations of moments of $v$, derivatives of $\PsiN$ and $\mathfrak a$, and Gaussian expectations of the functions $\mathsf P_kh_j$.
The latter can be expressed in terms of the covariance and the resolvent $(\Id+\Sigma_QH_Q)^{-1}$, and hence depend smoothly on the corresponding moments.
Since these moments range over a compact set, the resulting coefficients are uniformly bounded smooth moment functionals, which proves \eqref{eq:partition-full}.
Finally, if the amplitude has a finite expansion in $m^{-1}$, substituting this expansion into \eqref{eq:exponent-taylor} and collecting equal powers of $m^{-1}$ gives the final assertion.
\end{proof}

\begin{lemma}
\label{lem:partition-derivative}
Under the assumptions of \Cref{lem:partition-expansion}, let $Q_{n,t}$ denote the perturbed minimisers in \Cref{lem:response}.
Then \eqref{eq:partition-full} with $Q=Q_{n,t}$ also holds after one derivative with respect to $t$, with the same remainder order, uniformly for $t$ in a sufficiently small fixed interval and $\norm{f}_\infty\leq1$.
\end{lemma}

\begin{proof}
The proof proceeds as follows.
We first differentiate the exact integral in \eqref{eq:Im-arbitrary} at finite $m$, which reduces the derivative to an expectation of the same weight, multiplied by a linear fluctuation factor.
We then expand this expectation using the argument of \Cref{lem:partition-expansion}, after augmenting the original moment feature, verifying that the resulting expansion is uniform in the perturbation.
Finally, we identify its coefficients with the $t$-derivatives of the coefficients in \eqref{eq:partition-full}.

Let
$
\mu_t=\E_{Q_{n,t}}[\varphi]
$,
$
H_t=\nabla^2\PsiN(\mu_t)
$,
and
$
\dot\mu_t=\partial_t\mu_t.
$
Differentiating the perturbed fixed-point representation \eqref{eq:perturbed-fixed-point}, we have that
\begin{equation}
\partial_t
\log
\frac{\dd Q_{n,t}}{\dd\Pi}(\theta)
=
f(\theta)
-
\E_{Q_{n,t}}[f]
-
(\varphi(\theta)-\mu_t)^\top H_t\dot\mu_t.
\label{eq:score-source-exact}
\end{equation}
On the other hand, differentiating the Bregman term gives
\begin{equation}
\partial_t
\left\{
-mD_{\PsiN}(\mu_{\Qhat},\mu_t)
\right\}
=
m(\mu_{\Qhat}-\mu_t)^\top H_t\dot\mu_t.
\label{eq:energy-source-exact}
\end{equation}
After evaluating \eqref{eq:Im-arbitrary} at $Q=Q_{n,t}$, differentiating the product measure $Q_{n,t}^{\otimes m}$ contributes the sum of the one-particle scores in \eqref{eq:score-source-exact}.
Hence
\begin{align}
\sum_{i=1}^m
\partial_t
\log
\frac{\dd Q_{n,t}}{\dd\Pi}(\theta_i)
={}&
\sum_{i=1}^m
\left\{
f(\theta_i)-\E_{Q_{n,t}}[f]
\right\}
-
\sum_{i=1}^m
(\varphi(\theta_i)-\mu_t)^\top H_t\dot\mu_t
\nonumber\\
={}&
m
\left\{
\E_{\Qhat}[f]
-
\E_{Q_{n,t}}[f]
\right\}
-
m(\mu_{\Qhat}-\mu_t)^\top H_t\dot\mu_t.
\label{eq:product-score-exact}
\end{align}
Write
$
W_{m,t}
=
\exp\{
-mD_{\PsiN}(\mu_{\Qhat},\mu_t)
+
a(\Qhat)
\}.
$
With this notation, \eqref{eq:Im-arbitrary}, evaluated at $Q=Q_{n,t}$, becomes
\begin{equation*}
I_m^a(Q_{n,t})
=
\E_{Q_{n,t}^{\otimes m}}[W_{m,t}].
\end{equation*}
Differentiating both the weight and the product measure yields the expression
\begin{align}
\frac{\dd}{\dd t}I_m^a(Q_{n,t})
=
\E_{Q_{n,t}^{\otimes m}}
\left[
W_{m,t}
\left\{
\partial_t\log W_{m,t}
+
\sum_{i=1}^m
\partial_t
\log
\frac{\dd Q_{n,t}}{\dd\Pi}(\theta_i)
\right\}
\right].
\label{eq:partition-derivative-exact}
\end{align}
By \eqref{eq:energy-source-exact}, we have that
\begin{equation*}
\partial_t\log W_{m,t}
=
m(\mu_{\Qhat}-\mu_t)^\top H_t\dot\mu_t.
\end{equation*}
Meanwhile, \eqref{eq:product-score-exact} gives
\begin{align*}
\sum_{i=1}^m
\partial_t
\log
\frac{\dd Q_{n,t}}{\dd\Pi}(\theta_i)
=
m
\left\{
\E_{\Qhat}[f]
-
\E_{Q_{n,t}}[f]
\right\}
-
m(\mu_{\Qhat}-\mu_t)^\top H_t\dot\mu_t.
\end{align*}
Substituting these two identities into \eqref{eq:partition-derivative-exact}, the terms involving $H_t\dot\mu_t$ cancel, and hence we arrive at
\begin{equation}
\frac{\dd}{\dd t}
I_m^a(Q_{n,t})
=
m
\E_{Q_{n,t}^{\otimes m}}
\left[
\left\{
\E_{\Qhat}[f]
-
\E_{Q_{n,t}}[f]
\right\}
W_{m,t}
\right].
\label{eq:exact-insertion-pre}
\end{equation}
Finally, defining also
$
S_{m,f,t}
=
\sqrt m
\left\{
\E_{\Qhat}[f]
-
\E_{Q_{n,t}}[f]
\right\},
$
and substituting this identity into \eqref{eq:exact-insertion-pre}, we obtain
\begin{equation}
\frac{\dd}{\dd t}
I_m^a(Q_{n,t})
=
\sqrt m
\E_{Q_{n,t}^{\otimes m}}
\left[
S_{m,f,t}W_{m,t}
\right].
\label{eq:exact-insertion}
\end{equation}
Differentiation under the finite-$m$ integral is justified by boundedness of the features and $f$, together with the uniform derivative bounds on the compact moment set.

From the definition of $S_{m,f,t}$, the integrand in \eqref{eq:exact-insertion} depends on the empirical mean of $f$ as well as that of $v$, meaning \Cref{lem:partition-expansion} cannot be applied directly.
To use the same argument, we thus augment the moment feature $v$ with $f$, defining
\begin{equation*}
\widetilde v_f(\theta)
=
\begin{pmatrix}
v(\theta)\\
f(\theta)
\end{pmatrix},
\qquad
\widetilde\eta_t
=
\E_{Q_{n,t}}[\widetilde v_f]
=
\begin{pmatrix}
\E_{Q_{n,t}}[v]\\
\E_{Q_{n,t}}[f]
\end{pmatrix}.
\end{equation*}
Writing 
$\smash{
S_{m,t}
=
\sqrt m\{\E_{\Qhat}[v]-\E_{Q_{n,t}}[v]\}
}
$, the corresponding centred empirical fluctuation is then simply given by
\begin{equation*}
\widetilde S_{m,t}
=
\sqrt m
\left\{
\E_{\Qhat}[\widetilde v_f]
-
\widetilde\eta_t
\right\}
=
\begin{pmatrix}
S_{m,t}\\
S_{m,f,t}
\end{pmatrix}.
\end{equation*}
The integrand in \eqref{eq:exact-insertion} is thus just a function of $\smash{\widetilde S_{m,t}}$: the weight $W_{m,t}$ depends on the particles only through the empirical mean of $v$, and hence only through the first block $S_{m,t}$, while the additional factor $S_{m,f,t}$ is the final coordinate of $\smash{\widetilde S_{m,t}}$.
Meanwhile, since $f$ is bounded, $\widetilde v_f$ satisfies the same bounded-feature assumptions as $v$.
We may therefore expand \eqref{eq:exact-insertion} using the argument in the proof of \Cref{lem:partition-expansion}, now applied to the augmented feature $\widetilde v_f$ rather than the original moment feature $v$.

Since $S_{m,f,t}$ is an odd function of $\widetilde S_{m,t}$, the parity argument in the proof of \Cref{lem:partition-expansion} must be adapted to show that only integer powers of $m^{-1}$ appear.
To this end, note that a term of half-order $j$ in the weight expansion has parity $j$, while multiplication by $S_{m,f,t}$ reverses this parity.
Combining this with the parity assertion for $\mathsf P_k$ in \Cref{lem:smooth-weak}, the corresponding Gaussian expectation vanishes unless $j+k$ is odd.
Thus, only odd powers of $\varepsilon=m^{-1/2}$ survive inside the expectation in \eqref{eq:exact-insertion}.
Since the prefactor $\sqrt m=\varepsilon^{-1}$ removes one half-order, the resulting derivative expansion contains only integer powers of $m^{-1}$.
Taking the combined expansion through total half-order $2J+2$ leaves a remainder of order $\oo(\varepsilon^{2J+3})$ inside the expectation in \eqref{eq:exact-insertion}, and hence a remainder
\begin{equation*}
\oo(\varepsilon^{2J+2})
=
\oo(m^{-(J+1)})
\end{equation*}
after multiplication by $\sqrt m$. 
This establishes an expansion of $\smash{\frac{\dd}{\dd t}I_m^a(Q_{n,t})}$ in integer powers of $m^{-1}$, with remainder $\oo(m^{-(J+1)})$, for each fixed $t$ and $f$.

We next confirm that this expansion and its remainder are uniform over the perturbations $Q_{n,t}$, that is, over $t$ in a sufficiently small fixed interval and $\norm{f}_\infty\leq1$.
Write
$
\Sigma_t=\Sigma_{Q_{n,t}}
$
and
$
\bB_t=\bB_{Q_{n,t}}.
$
The implicit-function argument in the proof of \Cref{lem:response} applies uniformly to \eqref{eq:perturbed-fixed-point} for $t$ in a sufficiently small fixed interval and $\norm{f}_\infty\leq1$.
In particular,
$
(\Id+\Sigma_tH_t)^{-1}
=
\Id-\Sigma_t\bB_t
$
is uniformly bounded on this interval.
The required derivatives of $\mu_t$, together with the moments and derivatives entering the preceding expansion, are therefore uniformly bounded for $t$ in this interval and $\norm{f}_\infty\leq1$.
Thus both the coefficients and the remainder in the derivative expansion are uniform over these perturbations.

It remains to identify the coefficients of the derivative expansion with the derivatives of the coefficients in \eqref{eq:partition-full}, evaluated along the path $Q=Q_{n,t}$.
For convenience, write \eqref{eq:partition-full}, evaluated at $Q=Q_{n,t}$, in the equivalent form
\begin{align}
I_m^a(Q_{n,t})
=
\sum_{j=0}^{J}
C_j(t)m^{-j}
+
\oo(m^{-(J+1)}),\nonumber 
\end{align}
where 
$
C_0(t)
=
e^{a(Q_{n,t})-A_{Q_{n,t}}},
$
and
$
C_j(t)
=
e^{a(Q_{n,t})-A_{Q_{n,t}}}
c_j(Q_{n,t};a),
$
for $j\geq 1$.
Further, write the derivative expansion obtained above as
\begin{equation*}
\frac{\dd}{\dd t}I_m^a(Q_{n,t})
=
\sum_{j=0}^{J}d_j(t)m^{-j}
+
\oo(m^{-(J+1)}),
\end{equation*}
where the coefficients $d_j$ and the remainder are uniform on the fixed interval.
For two fixed values $t_0$ and $t_1$ in this interval, integrating with respect to $t$ gives
\begin{equation*}
I_m^a(Q_{n,t_1})
-
I_m^a(Q_{n,t_0})
=
\sum_{j=0}^{J}
m^{-j}
\int_{t_0}^{t_1}d_j(t)\,\dd t
+
\oo(m^{-(J+1)}).
\end{equation*}
Comparing this identity with the difference of \eqref{eq:partition-full} evaluated at $Q=Q_{n,t_1}$ and $Q=Q_{n,t_0}$, uniqueness of the coefficients of successive powers of $m^{-1}$ gives
\begin{equation*}
\int_{t_0}^{t_1}d_j(t)\,\dd t
=
C_j(t_1)-C_j(t_0),
\qquad
j=0,\ldots,J.
\end{equation*}
Since $t_0$ and $t_1$ are arbitrary and the coefficients are continuous, it follows that
$
d_j(t)=C_j'(t).
$
Thus \eqref{eq:partition-full}, when evaluated along $\smash{Q=Q_{n,t}}$, holds with one derivative in $t$ and with the same uniform remainder order.
Finally, $\smash{C_0(t)=e^{a(Q_{n,t})-A_{Q_{n,t}}}}$ is uniformly bounded away from zero on the fixed interval.
Since also
\begin{equation*}
\partial_t\log I_m^a(Q_{n,t})
=
\{\partial_t I_m^a(Q_{n,t})\}/I_m^a(Q_{n,t}),
\end{equation*}
the expansions for $I_m^a(Q_{n,t})$ and its derivative also give the corresponding $C^1$ expansion of the log normaliser.
This completes the proof.
\end{proof}

\subsection{Conditional expansions with fixed coordinates}
\begin{lemma}
\label{lem:cavity}
Under the assumptions of \Cref{lem:partition-expansion}, fix $k$ independently of $m$.
For every fixed integer $J\geq0$, the $k$-coordinate marginal of $\Qnm^a$ satisfies
\begin{equation}
\frac{\dd\Qnm^{a,(1:k)}}{\dd\Qn^{\otimes k}}(\theta_{1:k})
=
1+\sum_{j=1}^{J}\frac{r_{j,k}(\theta_{1:k})}{m^j}
+\oo(m^{-(J+1)}),
\label{eq:cavity-density}
\end{equation}
where the coefficients are bounded and the remainder is uniform in the fixed coordinates, outside a fixed $\Qn^{\otimes k}$-null set.
The same conclusion holds for finite $m^{-1}$-dependent smooth amplitudes.
Moreover, for any bounded finite-dimensional moment feature $v$, uniformly in the fixed coordinates,
\begin{equation}
\E_{\Qnm^a}
\left[
\E_{\Qhat}[v]-\E_{\Qn}[v]
\mid
\theta_{1:k}
\right]
=
\oo(m^{-1}),
\label{eq:cavity-first-moment}
\end{equation}
and
\begin{equation}
\E_{\Qnm^a}
\left[
\norm{
\E_{\Qhat}[v]-\E_{\Qn}[v]
}^2
\mid
\theta_{1:k}
\right]
=
\oo(m^{-1}).
\label{eq:cavity-second-moment}
\end{equation}
\end{lemma}

\begin{proof}
Without loss of generality, we assume that $v$ contains both $\varphi$ and the features defining $a$ among its coordinates.
If this is not the case, we can simply enlarge $v$ to include them; the moment bounds for the original feature then follow by projection.
Let $\Theta_0\subseteq\Theta$ be a set with $\Pi(\Theta_0)=1$ on which $v$ is bounded and takes values in its $\Pi$-essential range, and fix $\theta_{1:k}\in\Theta_0^k$.
Let
\begin{equation*}
\eta
=
\E_{\Qn}[v],
\qquad
s
=
\sum_{i=1}^k
\{v(\theta_i)-\eta\},
\qquad
N
=
m-k.
\end{equation*}
For the remaining $N$ coordinates, also define
$
\smash{
Z_N
=
N^{-1/2}
\sum_{i=k+1}^m
\{v(\theta_i)-\eta\},
}
$
and 
$
\smash{
\varepsilon
=
m^{-1/2}.
}
$
Using these quantities, the empirical moment can be written exactly as
\begin{equation}
\E_{\Qhat}[v]
=
\eta
+
\varepsilon
\left\{
\sqrt{1-k\varepsilon^2}\,Z_N
+
\varepsilon s
\right\}.
\label{eq:pinned-mean}
\end{equation}
Since $k$ is fixed and $v$ is bounded, $s$ is uniformly bounded in the fixed coordinates.
Now write
\begin{equation}
\mathcal I_{m,k}^a(\theta_{1:k})
=
\E_{\Qn^{\otimes N}}
\left[
\exp\left\{
-mD_{\PsiN}(\mu_{\Qhat},\mu_{\Qn})
+
a(\Qhat)
\right\}
\right],
\label{eq:cavity-numerator}
\end{equation}
where the expectation is over the remaining coordinates $\theta_{k+1:m}$ and the empirical measure $\Qhat$ includes the fixed coordinates $\theta_{1:k}$.
By \eqref{eq:tilt}, the marginal density is then
\begin{equation}
\frac{\dd\Qnm^{a,(1:k)}}{\dd\Qn^{\otimes k}}(\theta_{1:k})
=
\frac{
\mathcal I_{m,k}^a(\theta_{1:k})
}{
I_m^a(\Qn)
}.
\label{eq:cavity-density-ratio}
\end{equation}
We now expand the numerator in \eqref{eq:cavity-density-ratio}.
Substituting \eqref{eq:pinned-mean} into the argument used in the proof of \Cref{lem:partition-expansion}, and applying \Cref{lem:smooth-weak} to the $N=m-k$ unfixed coordinates, gives a finite expansion in powers of $\varepsilon$.
The powers of $N^{-1/2}$ arising from \Cref{lem:smooth-weak} may be re-expanded using
$
N^{-1/2}
=
\varepsilon
(1-k\varepsilon^2)^{-1/2}.
$
All Taylor and replacement remainders remain uniform in the fixed coordinates because $s$ is uniformly bounded.
Moreover, the expression on the right-hand side of \eqref{eq:pinned-mean} is invariant under the simultaneous transformation
$
(\varepsilon,Z_N)
\longmapsto
(-\varepsilon,-Z_N).
$
The same parity argument as in the proof of \Cref{lem:partition-expansion} therefore eliminates all odd powers of $\varepsilon$ after Gaussian integration.
Consequently,
\begin{equation}
\mathcal I_{m,k}^a(\theta_{1:k})
=
e^{a(\Qn)-A_{\Qn}}
\left\{
1+\sum_{j=1}^{J}
\frac{\widetilde r_{j,k}(\theta_{1:k})}{m^j}
+
\oo(m^{-(J+1)})
\right\},
\label{eq:cavity-numerator-expansion}
\end{equation}
uniformly in the fixed coordinates.
The leading term is independent of $\theta_{1:k}$ because the shift contributed by the fixed particles in \eqref{eq:pinned-mean} is of order $\varepsilon^2$.
Meanwhile, by \eqref{eq:partition-full}, now evaluated at $Q=\Qn$,
\begin{equation}
I_m^a(\Qn)
=
e^{a(\Qn)-A_{\Qn}}
\left\{
1+\sum_{j=1}^{J}
\frac{c_j(\Qn;a)}{m^j}
+
\oo(m^{-(J+1)})
\right\}.
\label{eq:cavity-denominator-expansion}
\end{equation}
Dividing \eqref{eq:cavity-numerator-expansion} by \eqref{eq:cavity-denominator-expansion} in \eqref{eq:cavity-density-ratio} proves \eqref{eq:cavity-density}.
The same argument applies after substituting a finite $m^{-1}$-dependent smooth amplitude into the numerator and denominator expansions.

It remains to establish the conditional moment bounds.
Using the expression in \eqref{eq:pinned-mean}, we have that
\begin{equation}
\E_{\Qhat}[v]-\eta
=
\varepsilon
\sqrt{1-k\varepsilon^2}\,Z_N
+
\varepsilon^2s.
\label{eq:cavity-fluctuation}
\end{equation}
The conditional law of the remaining coordinates under $\Qnm^a$ has density proportional to the weight in \eqref{eq:cavity-numerator}.
By \eqref{eq:cavity-numerator-expansion}, its normalising constant is uniformly bounded away from zero for all sufficiently large $m$.
The exact weight is uniformly bounded above, while the fixed-order moments of $Z_N$ are uniformly bounded.
Using \eqref{eq:cavity-fluctuation}, we therefore obtain
\begin{equation*}
\E_{\Qnm^a}
\left[
\norm{
\E_{\Qhat}[v]-\eta
}^2
\mid
\theta_{1:k}
\right]
=
\oo(\varepsilon^2)
=
\oo(m^{-1}),
\end{equation*}
which proves \eqref{eq:cavity-second-moment}.
For the first conditional moment, the deterministic term $\varepsilon^2s$ in \eqref{eq:cavity-fluctuation} is already of order $\oo(m^{-1})$ uniformly.
For the remaining term, we expand the expectation of $Z_N$ multiplied by the weight in \eqref{eq:cavity-numerator}, using the same argument as for \eqref{eq:cavity-numerator-expansion} with the additional linear factor $Z_N$, as in the proof of \Cref{lem:partition-derivative}.
The leading Gaussian integral vanishes because
\begin{equation*}
z
\longmapsto
z
\exp\{
-\frac12(Pz)^\top H_{\Qn}(Pz)
\}
\end{equation*}
is odd.
By the same parity argument used above, the first possible nonzero term in the expectation involving $Z_N$ is therefore of order $\oo(\varepsilon)$.
Multiplying by the prefactor $\varepsilon$ in \eqref{eq:cavity-fluctuation} gives an order-$\oo(\varepsilon^2)=\oo(m^{-1})$ contribution.
Finally, dividing by the uniformly positive conditional normaliser in \eqref{eq:cavity-numerator-expansion} proves \eqref{eq:cavity-first-moment}.
\end{proof}

\section{Logarithmic and kernel scoring rules}
\label{sec:extensions}
We now derive the formulae appearing in the PrO posterior examples given in \Cref{sec:main}.
We also provide several extensions of our general approximation guarantees beyond \Cref{ass:bounded}.
In particular, we show how to relax this assumption for logarithmic scores with vanishing or unbounded likelihoods (see \Cref{thm:local-log,thm:unbounded-log}) and for Hilbert-space-valued kernel scores (see \Cref{thm:hilbert}).

\subsection{Logarithmic scores}
\label{sec:log}
We begin by considering logarithmic scoring rules (see \Cref{ex:determinant-scores-log}).
Suppose that each $P_\theta$ admits a density $p_\theta$ with respect to a common dominating measure. 
The logarithmic PrO objective is then obtained by taking
\begin{equation*}
\varphi(\theta)
=
(p_\theta(x_i))_{i=1}^n,
\qquad
\PsiN(u)
=
-\frac{\lambda_n}{n}\sum_{i=1}^n\log u_i.
\end{equation*}
Thus, the $i$th coordinate of $\mu_Q$ is the predictive density
$
p_Q(x_i)
=
\E_Q[p_\theta(x_i)].
$
To place the objective within the smooth, bounded setting of \Cref{ass:bounded}, it is sufficient to assume that, for each $i=1,\dots,n$, the density satisfies
\begin{equation}
0<a_i
\leq
p_\theta(x_i)
\leq
b_i
<\infty
\qquad
\text{for $\Pi$-almost every $\theta$.}
\label{eq:log-bounds}
\end{equation}
\emph{Determinant correction.}
Define the covariance matrix of normalised likelihoods
$
C_n(Q)
=
\Cov_Q\{
(
{p_\theta(x_i)}/{p_Q(x_i)}
)_{i=1}^n
\}. 
$
This captures the dependence between likelihood contributions across observations.
For the logarithmic objective, the determinant functional in \eqref{eq:A} then rewrites as
\begin{equation}
A_Q
=
\frac12\log\det\left(
\Id_n+\frac{\lambda_n}{n}C_n(Q)
\right).
\label{eq:log-A}
\end{equation}
Substituting \eqref{eq:log-A} into \eqref{eq:corrected-target} gives the corrected particle law in \Cref{ex:determinant-scores-log}.
The determinant can also be evaluated in particle space.
Indeed, defining $U\in\R^{n\times m}$ by
$
U_{ij}
=
p_{\theta_j}(x_i)/p_{\Qhat}(x_i)-1,
$
we have $C_n(\Qhat)=m^{-1}UU^\top$, and hence
\begin{equation*}
\det\Big(
\Id_n+\frac{\lambda_n}{nm}UU^\top
\Big)
=
\det\Big(
\Id_m+\frac{\lambda_n}{nm}U^\top U
\Big).
\end{equation*}
This formula means that the determinant can be evaluated in whichever is smaller: the observation space or the particle space.

\emph{Postprocessing correction.}
For the postprocessing correction, the quantities in \eqref{eq:alpha}--\eqref{eq:det-variation-quantities} are explicit.
In particular, we have that
\begin{equation*}
H_Q
=
\diag\Big(
\frac{\lambda_n}{n\,p_Q(x_i)^2}
\Big),
\qquad
\zeta_{Q,i}
=
-\frac{2\lambda_n}{n\,p_Q(x_i)^3}
(\bV_Q)_{ii}.
\end{equation*}
To obtain a formula involving only normalised likelihood values, put
$c=\lambda_n/n$,
$t_Q(\theta)=(p_\theta(x_i)/p_Q(x_i)-1)_{i=1}^n$,
$C=C_n(Q)$,
and $J=(\Id_n+cC)^{-1}$.
Then $\Sigma_Q=D_QCD_Q$ and $\bB_Q=cD_Q^{-1}JD_Q^{-1}$, where $D_Q=\diag(p_Q(x_i))$.
Substituting into \eqref{eq:alpha} and \eqref{eq:response} then gives
\begin{equation}
\begin{aligned}
\alpha_Q(\theta)
&=
\frac{c}{2}
\left\{
 t_Q(\theta)^\top Jt_Q(\theta)
 -\tr(JC)
 -2\sum_{i=1}^n(CJ)_{ii}t_{Q,i}(\theta)
\right\},
\\
u_Q(\theta)
&=
\alpha_Q(\theta)
 -c\,t_Q(\theta)^\top J\E_Q[t_Q\alpha_Q].
\end{aligned}
\label{eq:log-alpha-u}
\end{equation}
Evaluating these expressions at $Q=\Qhat$ yields the postprocessing weights in \eqref{eq:log-postprocessing-example}.
Together, \eqref{eq:log-A} and \eqref{eq:log-alpha-u} show that both corrections can be evaluated directly from the likelihood values of the particles at the observed data.

\subsubsection{Likelihoods that may vanish}
\label{sec:local-log}

The positive lower bound in \eqref{eq:log-bounds} excludes many standard likelihoods on unbounded parameter spaces.
Fortunately, this is not required.
In particular, it is enough that the predictive means under the exact PrO posterior remain strictly positive, so that the logarithmic objective is smooth in a neighbourhood of its optimum.
As we show in the following result, configurations approaching the singular boundary are sufficiently rare that they do not affect the finite-particle expansion.
At the boundary itself, where some $\smash{p_{\Qhat}(x_i)=0}$, we set the original and determinant-corrected unnormalised densities to zero, and $\smash{A_{\Qhat}=u_{\Qhat}=0}$.

\begin{proposition}
\label{thm:local-log}
Let $w_1,\ldots,w_n>0$ satisfy $\sum_{i=1}^n w_i=1$. 
Fix $\lambda_n>0$, and define
$
\PsiN(u)
=
-\lambda_n\sum_{i=1}^n w_i\log u_i,
$
with $\PsiN(u)=+\infty$ whenever some $u_i=0$.
Suppose that
\begin{equation*}
0\leq p_\theta(x_i)\leq b_i<\infty,
\qquad
\E_{\Pi}[p_\theta(x_i)]>0,
\qquad
i=1,\ldots,n.
\end{equation*}
Then $\Qn$ exists and is unique, its predictive means
$
\mu_i
=
\E_{\Qn}[p_\theta(x_i)]
$
are strictly positive, and both $\dd\Qn/\dd\Pi$ and $\dd\Pi/\dd\Qn$ are bounded.
The original and determinant-corrected particle laws are well defined for every $m\geq n$, and any smaller $m$ for which the original normalising constant is positive.
Moreover, for sufficiently large $m$,
\begin{align}
\Big\|
\frac{\dd\Qbar}{\dd\Qn}
-
1
+
\frac{u_{\Qn}}{m}
\Big\|_\infty
&\leq
Cm^{-2},
\label{eq:local-log-base}\\[-2mm]
\Big\|
\frac{\dd\Qbar^{\mathrm c}}{\dd\Qn}
-
1
\Big\|_\infty
+
\Big\|
\frac{\dd\Qbar^{\mathrm{post}}}{\dd\Qn}
-
1
\Big\|_\infty
&\leq
Cm^{-2}.
\label{eq:local-log-correction}
\end{align}
Both corrected marginals also have forward and reverse relative entropy of order $\oo(m^{-4})$.
The constant $C$ may depend on the fixed data, $\lambda_n$, and the positive predictive means $\mu_{1:n}$, but not on any pointwise lower bound for the individual likelihoods.
\end{proposition}

\begin{proof}[Proof sketch]
We first show that $\Qn$ exists and is unique, with strictly positive predictive means and bounded density ratios.
Writing $\varphi_i(\theta)=p_\theta(x_i)$, the function $\smash{L(t)=\log\E_\Pi[e^{t^\top\varphi}]-\sum_i\lambda_nw_i\log t_i}$ is smooth and strictly convex on $(0,\infty)^n$, and diverges at the boundary of its domain and as $\norm t\to\infty$, since $\varphi\geq0$ and $\smash{\E_\Pi[\varphi_i]>0}$.
Its unique minimiser $t_\star$ satisfies $\smash{\E_{Q_{t_\star}}[\varphi_i]=\lambda_nw_i/t_{\star,i}>0}$, where $\smash{Q_{t_\star}\propto e^{t_\star^\top\varphi}\Pi}$, so $Q_{t_\star}$ has the Gibbs form \eqref{eq:fixedpoint}, and \eqref{eq:free-energy-identity} identifies $\Qn=Q_{t_\star}$.
Boundedness of $\varphi$ then gives the bounds on $\dd\Qn/\dd\Pi$ and $\dd\Pi/\dd\Qn$.

We next define a modified objective $\smash{\widetilde{\mathcal F}_n}$ which removes the singularity of $\PsiN$ at zero predictive means, but agrees with $\calF$ near $\mu_{\Qn}$.
To do so, we replace each $\smash{u\mapsto-\lambda_nw_i\log u}$ in $\PsiN$ by a smooth convex function which agrees with it away from zero, namely for $u\geq\mu_i/4$.
This objective satisfies \Cref{ass:bounded}, and has the same minimiser $\Qn$ and the same $A_{\Qn}$, $\smash{\alpha_{\Qn}}$, and $\smash{u_{\Qn}}$, since these depend only on $\Qn$ and on derivatives at $\mu_{\Qn}$.
The results in \Cref{sec:main} therefore apply to its particle laws.

It remains to show that the particle laws associated with $\calF$ are well defined, and that they are close to those associated with $\smash{\widetilde{\mathcal F}_n}$.
By \eqref{eq:tilt}, for $a\in\{0,A\}$, these laws have unnormalised densities $W_m^a$ and $\smash{\widetilde W_m^a}$ with respect to $\smash{\Qn^{\otimes m}}$.
These densities coincide on the event $E_m$ that every empirical predictive mean is at least $\mu_i/2$.
The two sets of particle laws can therefore differ only through configurations in $E_m^c$, which are exponentially rare.
Indeed, since $0\leq\varphi_i\leq b_i$, Hoeffding's inequality \citep{hoeffding1963probability} gives $\smash{\Qn^{\otimes m}(E_m^c)\leq ne^{-cm}}$.
For large $m$, this same bound holds conditionally on the positions of finitely many particles, uniformly in those positions.

Although they are exponentially rare, since the unnormalised densities may still be large on $E_m^c$, we also require bounds on them.
Three of these are immediate: $\smash{W_m^0,\widetilde W_m^0\leq1}$, since Bregman remainders are nonnegative, and $\smash{\widetilde W_m^A\leq C}$, since $\smash{\widetilde{\mathcal F}_n}$ satisfies \Cref{ass:bounded}.
The only nontrivial case is $\smash{W_m^A=W_m^0\exp\{A_{\Qhat}\}}$.
For this, a bound on the empirical variances of the normalised likelihoods gives $\smash{1\leq\exp\{A_{\Qhat}\}\leq P_m}$, where $P_m$ grows polynomially in $m$ and does not depend on the empirical predictive means.
Together with $m\omega_{m,1}\leq m$, we therefore have
$
\smash{
\max\{W_m^0,\widetilde W_m^0\}\leq1
}
$,
$
\smash{
\max\{W_m^A,\widetilde W_m^A\}\leq C+P_m
}
$
and
$
\smash{
\max\{m\omega_{m,1}W_m^0,\,m\widetilde\omega_{m,1}\widetilde W_m^0\}\leq m
}
$,
where $\widetilde\omega_{m,1}$ is the postprocessing weight computed from $\smash{\widetilde{\mathcal F}_n}$.
In particular, the normalising constants in \eqref{eq:tilt} are finite.
They are also positive for $m\geq n$, since configurations with one particle in each set $\{\varphi_i>0\}$ have positive probability, and bounded away from zero as $m\to\infty$, since those for $\smash{\widetilde{\mathcal F}_n}$ converge to positive limits.

By \eqref{eq:tilt} and \eqref{eq:postprocessed-density-identity}, each of the uncorrected, determinant-corrected, and postprocessed one-particle marginal densities is the conditional expectation, given $\theta_1$, of the corresponding quantity in the previous display, divided by its normalising constant.
Thus, bounding the numerators and normalising constants separately using the previous display and the conditional bound on $E_m^c$, the marginal densities associated with $\calF$ and $\smash{\widetilde{\mathcal F}_n}$ differ by at most $C(m+P_m)e^{-cm}$, uniformly in $\theta$.
This is smaller than any power of $m$, so the bounds for $\smash{\widetilde{\mathcal F}_n}$ transfer to $\calF$.
This proves \eqref{eq:local-log-base}--\eqref{eq:local-log-correction}.
Finally, the relative-entropy bounds then follow from \eqref{eq:forward-KL-Taylor} and \eqref{eq:reverse-KL-Taylor}.
\end{proof}

\subsubsection{Likelihoods that are unbounded above}
\label{sec:unbounded-log}
The upper bound on the likelihood in \eqref{eq:log-bounds} can also be replaced by a moment condition.
In this case, control of the relative-density error is naturally in $L^1(\Qn)$ or $L^2(\Qn)$, rather than uniformly over the parameter.
Meanwhile, we retain the same total-variation and relative-entropy rates.
Unlike in the bounded case, existence of the exact PrO posterior now requires a separate condition; see also \citet[Appendix~D]{mclatchie2026markov}.
Here we impose this directly, by assuming that the Gibbs fixed-point equation \eqref{eq:fixedpoint} has a solution given by an exponential tilt of $\Pi$ with finite normalising constant.

\begin{proposition}
\label{thm:unbounded-log}
Let $w_1,\ldots,w_n>0$ satisfy $\sum_iw_i=1$. 
Fix $\lambda_n>0$, and define $\PsiN(u)=-\lambda_n\sum_{i=1}^n w_i\log u_i$ as in \Cref{thm:local-log}.
Suppose $\varphi_i(\theta)=p_\theta(x_i)\in[0,\infty)$ is finite $\Pi$-almost surely.
Moreover, suppose there exists $t\in(0,\infty)^n$ such that
\begin{equation}
Z(t)=\E_\Pi[e^{t^\top\varphi}]<\infty,
\quad
Q_t(\dd\theta)=Z(t)^{-1}e^{t^\top\varphi(\theta)}\Pi(\dd\theta),
\quad
t_i\E_{Q_t}[\varphi_i]=\lambda_n w_i.
\label{eq:unbounded-log-fixed-point}
\end{equation}
Finally, suppose that the following moment bound holds:
\begin{equation}
\E_{Q_t}\big[(1+\norm{\varphi})^{q}\big]<\infty,
\qquad
(q,p)\in\{(12,1),(16,2)\}.
\label{eq:unbounded-log-moment}
\end{equation}
Then the PrO posterior exists and is unique, with $\Qn=Q_t$.
The original and determinant-corrected particle laws are well defined for every $m\geq n$, and for any smaller $m$ for which the original normalising constant is positive.
Moreover, for all sufficiently large $m$,
\begin{align}
\Big\|\frac{\dd\Qbar}{\dd\Qn}-1+\frac{u_{\Qn}}{m}\Big\|_{L^p(\Qn)}&\leq Cm^{-2},
\label{eq:unbounded-log-base}\\
\Big\|\frac{\dd\Qbar^{\mathrm c}}{\dd\Qn}-1\Big\|_{L^p(\Qn)}+\Big\|\frac{\dd\Qbar^{\mathrm{post}}}{\dd\Qn}-1\Big\|_{L^p(\Qn)}&\leq Cm^{-2}.
\nonumber
\end{align}
Consequently, $\TV(R_m,\Qn)=\oo(m^{-2})$ for $R_m\in\{\Qbar^{\mathrm c},\Qbar^{\mathrm{post}}\}$.
If $q=16$, then it also holds that
\begin{equation*}
\chi^2(R_m;\,\Qn)+\KL(R_m;\,\Qn)+\KL(\Qn;\,R_m)=\oo(m^{-4}).
\end{equation*}
The constant $C$ may depend on the fixed data, learning rate, predictive means, and the moment in \eqref{eq:unbounded-log-moment}, but not on $m$.
\end{proposition}

\begin{proof}[Proof sketch]
We first show that the PrO posterior exists and is unique, with $\Qn=Q_t$ as in \eqref{eq:unbounded-log-fixed-point}.
By the Donsker--Varadhan inequality, every $P$ with finite objective has $\E_P[t^\top\varphi]\leq\KL(P;\,\Pi)+\log Z(t)<\infty$.
Thus, since $t_i>0$ and $\varphi_i\geq0$, all terms in \eqref{eq:free-energy-identity} are finite.
The fixed-point condition in \eqref{eq:unbounded-log-fixed-point} gives $Q_t$ the Gibbs form \eqref{eq:fixedpoint}.
Thus, arguing as in the proof of \Cref{prop:ideal-posterior-decomp}, using \eqref{eq:free-energy-identity}, we identify $\Qn=Q_t$.

We next bound the two corrections.
Unlike in \Cref{thm:local-log}, these are unbounded even when the empirical predictive means are bounded away from zero, and so must be controlled through moments.
Write $Y=(\varphi_i/\mu_i)_{i=1}^n$, where $\mu_i=\E_{\Qn}[\varphi_i]$, so that $\E_{\Qn}[Y_i]=1$, and let $h_j=1+\norm{Y(\theta_j)}$.
By \eqref{eq:tilt}, for $a\in\{0,A\}$, the original and determinant-corrected particle laws \eqref{eq:base-target} and \eqref{eq:corrected-target} have unnormalised densities $W_m^a$ with respect to $\smash{\Qn^{\otimes m}}$, where $W_m^0\leq1$ and $\smash{W_m^A=W_m^0\exp\{A_{\Qhat}\}}$.
The bound $\smash{\exp\{A_{\Qhat}\}\leq P_m}$ from the proof of \Cref{thm:local-log}, which uses only $\varphi_i\geq0$, still applies.
In particular, the normalising constants in \eqref{eq:tilt} are finite, and, as in that proof, they are positive for $m\geq n$.
Thus the particle laws are well defined.

Since $P_m$ grows with $m$, we also require sharper bounds.
These can be obtained on the event $E_m$ from \Cref{thm:local-log}, that is, on the event that every $\smash{\E_{\Qhat}[Y_i]\geq1/2}$.
Specifically, on $E_m$, the Cauchy--Binet identity and Hadamard's inequality, together with the weighted versions of \eqref{eq:log-A} and \eqref{eq:log-alpha-u}, give
\begin{equation}
\exp\{2A_{\Qhat}\}\leq C\sum_{r=0}^nm^{-r}\sum_{|\mathcal J|=r}\prod_{j\in\mathcal J}h_j^2,
\qquad
|u_{\Qhat}(\theta_1)|\leq C\Big(h_1^2+\frac{h_1}{m}\sum_{j=1}^mh_j^3\Big).
\label{eq:unbounded-local-bounds}
\end{equation}
Both of these have finite moments of the required orders under \eqref{eq:unbounded-log-moment}.
Since each $Y_i$ is nonnegative with $\E_{\Qn}[Y_i]=1$, the exponential Markov inequality shows that $E_m^c$ has exponentially small probability.
Thus the crude bounds $\smash{\exp\{A_{\Qhat}\}\leq P_m}$ and $\smash{|u_{\Qhat}|\leq Cm}$ suffice there, since they grow only polynomially in $m$.
The latter follows from \eqref{eq:log-alpha-u} for every configuration, and, by \eqref{eq:postprocess}, also gives $\smash{c\leq m\omega_{m,j}\leq C}$.

The bounds in \eqref{eq:unbounded-local-bounds} control the size of the corrections, but not their expansions in powers of $1/m$.
Our existing expansions, namely \eqref{eq:cavity-numerator-expansion} in the proof of \Cref{lem:cavity} and \eqref{eq:conditional-u} in the proof of \Cref{thm:postprocessing}, require smooth correction formulae with bounded derivatives.
Here, these hold only when the empirical moments $\smash{\bar v=m^{-1}\sum_jv(Y(\theta_j))}$, with $v(Y)=(Y,Y^{\otimes2})$, are close to their expectation $\eta=\E_{\Qn}[v(Y)]$.
We thus insert a smooth cutoff $\chi(\bar v)$, which equals one when $\norm{\bar v-\eta}\leq\delta$ and vanishes when $\norm{\bar v-\eta}\geq2\delta$.
On the support of $\chi$, the predictive means are bounded away from zero, and the determinant factor is a smooth function of $\bar v$ with bounded derivatives.
For postprocessing, we separate the diagonal term and condition on a second particle in the off-diagonal terms; with these particles fixed, the remaining dependence is only through $\bar v$, with derivative bounds polynomial in the fixed feature values.
Using \eqref{eq:pinned-mean}, the replacement argument of \Cref{lem:smooth-weak} then applies with only finitely many moments, giving the analogues of \eqref{eq:cavity-numerator-expansion} and \eqref{eq:conditional-u}, with remainders polynomial in $h_1$.

The last step is to remove the cutoff.
The terms it discards are nonzero only where $\norm{\bar v-\eta}>\delta$.
There, \eqref{eq:unbounded-local-bounds}, together with tail bounds for products of the $h_j$ under \eqref{eq:unbounded-log-moment}, shows that they are of order $\smash{m^{-2}}$ in $\smash{L^p(\Qn)}$ for the determinant factor, and of order $m^{-1}$ for $\smash{u_{\Qhat}}$.
By \eqref{eq:exact-marginal-ratio}, integrating the resulting expansions over the remaining particles, and dividing by the normalising constants, gives \eqref{eq:unbounded-log-base}, the $\smash{L^p(\Qn)}$ analogue of \eqref{eq:ordinary-density}, together with the bound for the determinant-corrected marginal.
For the postprocessed marginal, we combine \eqref{eq:postprocessed-density-identity} with the weight expansion \eqref{eq:weight-expansion}, whose remainder is now of order $\smash{m^{-2}(u_{\Qhat}(\theta_1)^2+m^{-1}\sum_ju_{\Qhat}(\theta_j)^2)}$, and so is controlled in $L^p(\Qn)$ by \eqref{eq:unbounded-local-bounds}.
These bounds imply the total-variation bound, and, when $p=2$, the $\chi^2$-divergence and forward relative-entropy bounds, using the fact that $\KL(R_m;\,\Qn)\leq\chi^2(R_m;\,\Qn)$.

For the reverse relative entropy, we require a lower bound on the corrected relative densities $\smash{r_m=\dd R_m/\dd\Qn}$, for $R_m\in\{\Qbar^{\mathrm c},\Qbar^{\mathrm{post}}\}$, since $\smash{-\log r_m}$ is large wherever $r_m$ is small.
Since $\smash{\exp\{A_{\Qhat}\}\geq1}$, $m\omega_{m,1}\geq c$, and the normalising constants are bounded above, using \eqref{eq:exact-marginal-ratio} and \eqref{eq:postprocessed-density-identity} we have that $r_m(\theta)$ is at least a constant multiple of $\smash{\E[W_m^0\mid\theta_1=\theta]}$.
Moreover, conditional on $\theta_1=\theta$, the remaining particles ensure that $\smash{mD_{\PsiN}(\mu_{\Qhat},\mu_{\Qn})\leq C\{1+\norm{Y(\theta)}^2/m\}}$
on an event whose probability is bounded below uniformly in $\theta$, and hence $\smash{r_m(\theta)\geq c\exp\{-C\norm{Y(\theta)}^2/m\}}$.
Splitting $\smash{\KL(\Qn;\,R_m)=\E_{\Qn}[r_m-1-\log r_m]}$ according to whether $\smash{r_m\geq1/2}$, and using H\"older's inequality with eight moments of $Y$, then gives the reverse KL bound.
\end{proof}

\subsection{Quadratic kernel scores}
\label{sec:hilbert}

We now turn our attention to kernel scoring rules (see \Cref{ex:determinant-scores-kernel}).
Let $\calH$ be a separable real Hilbert space, let $\varphi:\Theta\to\calH$ be strongly measurable with $\norm{\varphi(\theta)}_{\calH}\leq R$ $\Pi$-almost surely, and let $z\in\calH$.
Consider the quadratic objective
\begin{equation}
\calF(Q)
=
\lambda_n\norm{\E_Q[\varphi]-z}_{\calH}^2
+
\KL(Q;\,\Pi).
\label{eq:hilbert-objective}
\end{equation}
Writing
$
\Sigma_Q
=
\E_Q[y_Q\otimes y_Q]
$
for the corresponding covariance operator, the determinant and response quantities reduce to
\begin{equation}
A_Q
=
\frac12
\log\det\nolimits_F(\Id+2\lambda_n\Sigma_Q),
\qquad
\bB_Q
=
2\lambda_n(\Id+2\lambda_n\Sigma_Q)^{-1},
\label{eq:fredholm-A}
\end{equation}
where $\det_F$ denotes the Fredholm determinant.
Moreover, since the objective is quadratic, the curvature-derivative term in \eqref{eq:alpha} vanishes, and
\begin{equation}
\alpha_Q(\theta)
=
\frac12
\left\{
\ip{y_Q(\theta)}{\bB_Qy_Q(\theta)}_{\calH}
-
\tr(\bB_Q\Sigma_Q)
\right\},
\quad
u_Q
=
\alpha_Q
-
\ip{y_Q}{\bB_Q\E_Q[y_Q\alpha_Q]}_{\calH}.
\label{eq:hilbert-alpha}
\end{equation}
Under the bounded-feature assumption, both corrections retain uniform relative-density errors of order $m^{-2}$ and relative-entropy errors of order $m^{-4}$, with constants uniform over finite-dimensional projections; see \Cref{thm:hilbert} below.

We now specialise these expressions to the maximum mean discrepancy (MMD) score, a typical choice for PrO posteriors \citep[e.g.,][]{shen2025prediction,mclatchie2025predictively}.
Let $\kappa$ be a bounded positive-definite kernel on $\mathcal X$, with feature map $\phi:\mathcal X\to\calH$, and write
$
\mu(P)
=
\int\phi(x)\,\dd P(x)
$
for the corresponding kernel mean embedding.
Taking
$
\varphi(\theta)=\mu(P_\theta)
$
and
$
z=\mu(\delta_{\{x_{1:n}\}})
$,
where
$
\delta_{\{x_{1:n}\}}
=
n^{-1}\sum_{i=1}^n\delta_{\{x_i\}},
$
and dropping an additive constant independent of $Q$, the corresponding empirical score is the squared MMD,
\begin{equation*}
S_n(P_Q)
=
\operatorname{MMD}^2\big(P_Q,\delta_{\{x_{1:n}\}}\big)
=
\norm{\mu(P_Q)-z}_{\calH}^2.
\end{equation*}
If $\sup_x \kappa(x,x)\leq R^2$, then the feature norms are bounded uniformly in $n$, so the constants in \Cref{thm:hilbert} can be chosen independently of $n$, for fixed $\lambda_n$.
While $\calH$ may be infinite-dimensional, the empirical covariance $\Sigma_{\Qhat}$ has rank at most $m-1$.
Indeed, with
$
\smash{
K_{ij}
=
\ip{\varphi(\theta_i)}{\varphi(\theta_j)}_{\calH}
}
$
and
$
\smash{
J_m
=
I_m-\frac1m\bm1\bm1^\top,
}
$
we have
\begin{equation*}
\det\nolimits_F(\Id+2\lambda_n\Sigma_{\Qhat})
=
\det\big(
I_m+\frac{2\lambda_n}{m}J_mKJ_m
\big).
\end{equation*}
Thus, the determinant correction can be evaluated without finite-feature truncation, provided the relevant kernel inner products are available or can be approximated.
The postprocessing correction likewise admits a particle-space representation.
Put $G=J_mKJ_m$ and define
$
W
=
2\lambda_n G\big(\Id_m+2\lambda_n G/m\big)^{-1}.
$
Applying \eqref{eq:hilbert-alpha} to the empirical measure and using the Gram representation of $\bB_{\Qhat}$ gives, as in \eqref{eq:kernel-postprocessing-example}, 
\begin{equation*}
\alpha_{\Qhat}(\theta_j)
=
\frac12\Big\{W_{jj}-\frac1m\tr(W)\Big\},
\qquad
u_{\Qhat}(\theta_j)
=
\alpha_{\Qhat}(\theta_j)
-
\frac1m\sum_{\ell=1}^m W_{j\ell}\alpha_{\Qhat}(\theta_\ell).
\end{equation*}

\subsubsection{Features in infinite-dimensional Hilbert spaces}
\label{sec:hilbert-infinite}
For typical choices of kernel, the Hilbert space $\calH$ is infinite-dimensional.
The resulting feature maps $\varphi:\Theta\to\mathcal{H}$  therefore lie outside the scope of \Cref{ass:bounded}.
In this case, a natural approach is to apply our earlier results to finite-dimensional projections of the features, and then let the dimension of these projections grow.
This raises two possible difficulties.
First, the constants in our finite-dimensional results could, a priori, grow with the dimension.
Second, it is not immediate that the projected PrO posteriors and particle laws converge to their infinite-dimensional counterparts.
Below, we show that both difficulties can be overcome: the constants depend only on $\lambda_n$, $R$, and $\norm z_{\calH}$, and the projected laws converge.
Thus, both corrections retain their rates, with no need for finite-dimensional truncation.

\begin{proposition}
\label{thm:hilbert}
For the objective in \eqref{eq:hilbert-objective}, the minimiser $\Qn$ exists and is unique.
Moreover, the determinant-corrected target and the postprocessing correction defined through \eqref{eq:fredholm-A}--\eqref{eq:hilbert-alpha} satisfy
\begin{equation}
\norm{
\frac{\dd\Qbarc}{\dd\Qn}
-
1
}_\infty
+
\norm{
\frac{\dd\Qbar^{\mathrm{post}}}{\dd\Qn}
-
1
}_\infty
\leq
\frac{C(\lambda_n,R,\norm z_{\calH})}{m^2}
\label{eq:hilbert-rate}
\end{equation}
for all sufficiently large $m$.
Both corrected marginals also have forward and reverse relative entropy of order $\oo(m^{-4})$.
The constants can be chosen uniformly over finite-dimensional orthogonal projections of the feature map.
In particular, no finite-rank approximation of the underlying Hilbert-space features is required.
\end{proposition}

\begin{proof}[Proof sketch]
We begin by showing that the minimiser $\Qn$ of \eqref{eq:hilbert-objective} exists and is unique.
To this end, consider the functional $\smash{\mathcal J(h)=\norm h_{\calH}^2/(4\lambda_n)+\ip hz_{\calH}+\log\E_\Pi[e^{-\ip h\varphi_{\calH}}]}$ on $\calH$.
This is the convex dual of \eqref{eq:hilbert-objective}, in the sense that $\inf_Q\calF(Q)=-\inf_{h\in\calH}\mathcal J(h)$.
Since $\norm{\varphi}_{\calH}\leq R$, this functional is coercive.
It is also weakly lower semicontinuous and strongly convex, and thus has a unique minimiser $h_\star$.
Its first-order condition gives $h_\star=2\lambda_n(\E_{\Qn}[\varphi]-z)$ and $\dd\Qn/\dd\Pi\propto e^{-\ip{h_\star}{\varphi}_{\calH}}$, which is the Gibbs form \eqref{eq:fixedpoint}.
Arguing as in the proof of \Cref{prop:ideal-posterior-decomp}, the analogue of \eqref{eq:free-energy-identity}, whose Bregman term is $\lambda_n\norm{\E_Q[\varphi]-\E_{\Qn}[\varphi]}_{\calH}^2$, then identifies $\Qn$ as the unique minimiser.

We next reduce to finite dimensions.
Let $P_J$ be finite-rank orthogonal projections increasing strongly to the identity, and consider the projected problems with feature $P_J\varphi$ and target $P_Jz$.
Each projected problem satisfies \Cref{ass:bounded}, so the bounds in \Cref{cor:determinant-full} and \Cref{thm:postprocessing} hold for it, with constants that may, a priori, depend on $J$.
The main task is to show that these constants are uniform in $J$.

The dimension enters in two places: through the derivatives of the determinant functional $A_Q$ in \eqref{eq:fredholm-A}, and through the remainders in \Cref{lem:smooth-weak,lem:partition-expansion,lem:partition-derivative,lem:cavity}.
For the first, note that $A_Q$ depends on $Q$ only through the mean $(u,V,s)$ of the lifted feature $(P_J\varphi,\allowbreak\,P_J\varphi\otimes P_J\varphi,\allowbreak\,\norm{P_J\varphi}_{\calH}^2)$, which is bounded uniformly in $J$.
Indeed, since $\Sigma_Q=V-u\otimes u$ and $\tr(\Sigma_Q)=s-\norm u_{\calH}^2$, the identity $\log\det(\Id+T)=\log\det_2(\Id+T)+\tr(T)$ allows us to rewrite \eqref{eq:fredholm-A} as
\begin{equation*}
A_Q=\lambda_n\big(s-\norm u_{\calH}^2\big)+\tfrac12\log\det\nolimits_2\big(\Id+2\lambda_n(V-u\otimes u)\big),
\end{equation*}
where $\det_2$ is the regularised determinant on the Hilbert--Schmidt class \citep[Chapter~9]{simon2005trace}.
The first term is a polynomial in $(u,s)$, and so has dimension-free derivative bounds.
Meanwhile, by the derivative formulae for $\det_2$, the derivatives of the second term are traces of products of bounded resolvents with at least two Hilbert--Schmidt factors.
Thus, using $\smash{|\tr(EF)|\leq\norm E_{\mathrm{HS}}\norm F_{\mathrm{HS}}}$ and $\smash{\norm{EF}_{\mathrm{HS}}\leq\norm E_{\mathrm{op}}\norm F_{\mathrm{HS}}}$, they are bounded independently of rank.
For the second, the remainders can be bounded using operator norms of multilinear derivatives and dimension-free moment bounds from McDiarmid's inequality \citep{mcdiarmid1989method}.
Finally, the energy is quadratic, with Hessian $\smash{2\lambda_n\Id}$, and the response operator in \eqref{eq:fredholm-A} satisfies $\smash{\norm{\bB_Q}\leq2\lambda_n}$.
Moreover, $0\leq A_Q\leq\lambda_n\tr(\Sigma_Q)\leq\lambda_nR^2$, so that the leading normalising constant $e^{-A_Q}$ is bounded below by $\smash{e^{-\lambda_nR^2}}$.
Thus, all remaining constants are also uniform in $J$.

It remains to pass to the limit as $J\to\infty$.
Since the projected dual functionals agree with $\mathcal J$ on $P_J\calH$, strong convexity implies that their minimisers converge to $h_\star$.
It follows that the projected PrO posteriors $Q_{n,J}$ satisfy $\dd Q_{n,J}/\dd\Qn\to1$ uniformly.
For fixed $m$, the projected particle laws \eqref{eq:base-target} and \eqref{eq:corrected-target} also converge in total variation, by dominated convergence, since their unnormalised densities converge pointwise and are uniformly bounded.
The same is also true for the corresponding expected postprocessed measures.
Passing to the limit therefore proves \eqref{eq:hilbert-rate}.
The relative-entropy bounds then follow from \eqref{eq:forward-KL-Taylor} and \eqref{eq:reverse-KL-Taylor}.
\end{proof}

\section{Fluctuations and finite-run error}
\label{sec:fluctuations}
Our main results concern the bias of the finite-particle marginal.
In practice, however, the error of an estimator computed from a finite MCMC run also depends on its sampling variability.
This is the subject of the present appendix.
We first show that neither correction changes the leading-order fluctuations of empirical averages (see \Cref{thm:clt} and \Cref{prop:postprocessing-fluctuations}).
We then combine these results with a standard spectral-gap argument to bound the mean squared error of a finite run (see \Cref{prop:mcmc}), which makes precise the trade-off between bias and sampling variability discussed in \Cref{sec:experiments}.

\subsection{Empirical fluctuations}
We first consider empirical averages under the particle law $\Qnm^a$, which includes both the original law ($a=0$) and the determinant-corrected law ($a(Q)=A_Q$).
In particular, the following result shows that their fluctuation limit does not depend on $a$, so that the determinant correction leaves the leading-order sampling variability unchanged.

\begin{theorem}
\label{thm:clt}
Suppose that \Cref{ass:bounded} holds.
Then, for any fixed smooth moment functional $a$ and bounded observables $f_1,\ldots,f_s$,
\begin{equation}
\sqrt m
\big(
\E_{\Qhat}[f_j]-\E_{\Qn}[f_j]
\big)_{j=1}^s
\Longrightarrow
\mathcal N_s(0,\mathsf C),
\qquad
\mathsf C_{ij}
=
\calG_{\Qn}(f_i,f_j),
\label{eq:clt}
\end{equation}
under $\Qnm^a$.
For each bounded $f$,
\begin{equation}
m\Var_{\Qnm^a}(\E_{\Qhat}[f])
\longrightarrow
\calG_{\Qn}(f,f),
\qquad
\Var_{\Qnm^a}(\E_{\Qhat}[f])
\leq
C_f/m.
\label{eq:variance-bound}
\end{equation}
\end{theorem}

\begin{proof}
Write $\mu=\mu_{\Qn}$, $\Sigma=\Sigma_{\Qn}$, $H=H_{\Qn}$,
$\bB=\bB_{\Qn}$, and $\bV=\bV_{\Qn}$.
We begin by deriving the joint limit of the empirical fluctuations and the unnormalised density $W_m^a$ in \eqref{eq:tilt} under the product law $\Qn^{\otimes m}$.
To this end, define the standardised empirical feature mean and observable averages
\begin{equation*}
G_m
=
\sqrt m(\mu_{\Qhat}-\mu),
\qquad
Y_m
=
\sqrt m
\big(
\E_{\Qhat}[f_j]-\E_{\Qn}[f_j]
\big)_{j=1}^s.
\end{equation*}
Using the multivariate central limit theorem, we then have that
$
(G_m,Y_m)
\Longrightarrow
(G,Y),
$
where $(G,Y)$ is a centred Gaussian random vector satisfying
\begin{align}
\Cov(G)
&=
\Sigma,
\qquad 
\Cov(G,Y_j)
=
\E_{\Qn}[y_{\Qn}f_j],
\label{eq:joint-gaussian-covariances} \\
\Cov(Y_i,Y_j)
&=
\E_{\Qn}
\left[
(f_i-\E_{\Qn}[f_i])
(f_j-\E_{\Qn}[f_j])
\right].
\nonumber
\end{align}
Now, recall from \Cref{prop:bregman} that
$
\smash{
W_m^a
=
\exp\{
-mD_{\PsiN}(\mu_{\Qhat},\mu)
+
a(\Qhat)
\}.
}
$
Since $\mu_{\Qhat}-\mu=G_m/\sqrt m$, a second-order Taylor expansion of the Bregman remainder about $\mu$ gives
\begin{equation*}
mD_{\PsiN}(\mu_{\Qhat},\mu)
=
\frac12G_m^\top HG_m
+
o_{\mathbb P}(1).
\end{equation*}
Meanwhile, since $a$ is a smooth moment functional, the law of large numbers gives $a(\Qhat)\to a(\Qn)$ in probability.
Combining these limits with the convergence of $(G_m,Y_m)$ then yields
\begin{equation}
(G_m,Y_m,W_m^a)
\Longrightarrow
\left(
G,Y,
e^{a(\Qn)-\frac12G^\top HG}
\right).
\label{eq:clt-joint-limit}
\end{equation}
Moreover, $0\leq W_m^a\leq e^{\sup a}$ because $D_{\PsiN}\geq0$ by the convexity of $\PsiN$ in \Cref{ass:bounded}.
Hence, by \eqref{eq:clt-joint-limit} and bounded convergence,
\begin{equation}
I_m^a(\Qn)
=
\E_{\Qn^{\otimes m}}[W_m^a]
\longrightarrow
e^{a(\Qn)}
\E\left[e^{-\frac12G^\top HG}\right]
=
e^{a(\Qn)-A_{\Qn}},
\label{eq:gaussian-normalizer}
\end{equation}
where in the final step we have used the Gaussian quadratic identity in \eqref{eq:leading-Gaussian-normaliser}.
By the representation in \eqref{eq:tilt}, it follows that, for every bounded continuous function $\phi$,
\begin{equation}
\E_{\Qnm^a}[\phi(G_m,Y_m)]
=
\frac{
\E_{\Qn^{\otimes m}}[\phi(G_m,Y_m)W_m^a]
}{
I_m^a(\Qn)
}.
\label{eq:clt-change-of-measure}
\end{equation}
Since \eqref{eq:clt-joint-limit} holds and $W_m^a$ is uniformly bounded, the numerator in this fraction satisfies
\begin{equation}
\E_{\Qn^{\otimes m}}[\phi(G_m,Y_m)W_m^a]
\longrightarrow
e^{a(\Qn)}
\E\left[
\phi(G,Y)e^{-\frac12G^\top HG}
\right].
\label{eq:clt-weighted-numerator}
\end{equation}
Thus, combining \eqref{eq:gaussian-normalizer}, \eqref{eq:clt-change-of-measure}, and \eqref{eq:clt-weighted-numerator}, we arrive at
\begin{equation*}
\E_{\Qnm^a}[\phi(G_m,Y_m)]
\longrightarrow
\frac{
\E\left[
\phi(G,Y)e^{-\frac12G^\top HG}
\right]
}{
\E\left[
e^{-\frac12G^\top HG}
\right]
}.
\end{equation*}
That is, the limiting law of $(G_m,Y_m)$ under $\Qnm^a$ is the probability measure obtained from the Gaussian law of $(G,Y)$ by the normalised quadratic tilt
\begin{equation*}
\frac{
e^{-\frac12G^\top HG}
}{
\E[e^{-\frac12G^\top HG}]
}.
\end{equation*}
Since this tilt is the exponential of a quadratic form in $G$, the tilted law is again Gaussian, and it is centred because the tilt is even in $G$.
It remains to identify the covariance.
When $\Sigma$ is nonsingular, the covariance of $G$ under the tilt becomes
\begin{equation}
(\Sigma^{-1}+H)^{-1}
=
(\Id+\Sigma H)^{-1}\Sigma
=
\Sigma-\Sigma\bB\Sigma
=
\bV.
\label{eq:tilted-feature-covariance}
\end{equation}
When $\Sigma$ is singular, $G$ takes values in the range of $\Sigma$, and both this identity and the calculation below hold after restriction to this range.
For $j=1,\ldots,s$, write $c_j=\E_{\Qn}[y_{\Qn}f_j]$, which by \eqref{eq:joint-gaussian-covariances} is the covariance between $G$ and $Y_j$.
Since the tilt changes the law of $G$ but not the conditional law of $Y$ given $G$, the law of total covariance and \eqref{eq:tilted-feature-covariance} give
\begin{align*}
\Cov_{\mathrm{tilt}}(Y_i,Y_j)
&=
\Cov(Y_i,Y_j)
-
c_i^\top\Sigma^{-1}c_j
+
c_i^\top\Sigma^{-1}\bV\Sigma^{-1}c_j\\
&=
\Cov(Y_i,Y_j)
-
c_i^\top\bB c_j
=
\calG_{\Qn}(f_i,f_j),
\end{align*}
where the second equality uses $\bV=\Sigma-\Sigma\bB\Sigma$, and the third is the definition of $\calG_{\Qn}$ in \Cref{sec:response}.
This proves \eqref{eq:clt}.
It remains to establish the second-moment statements in \eqref{eq:variance-bound}.
For a bounded $f$, the standardised empirical average
\begin{equation*}
Y_{m,f}
=
\sqrt m
\left\{
\E_{\Qhat}[f]-\E_{\Qn}[f]
\right\}
\end{equation*}
has uniformly bounded fourth moments under $\Qn^{\otimes m}$.
Moreover, according to \eqref{eq:tilt}, we have that
\begin{equation*}
\frac{\dd\Qnm^a}{\dd\Qn^{\otimes m}}
=
\frac{W_m^a}{I_m^a(\Qn)},
\end{equation*}
where $W_m^a\leq e^{\sup a}$ and, by \eqref{eq:gaussian-normalizer}, $I_m^a(\Qn)$ is bounded away from zero for all sufficiently large $m$.
It follows that the fourth moments of $Y_{m,f}$ are also uniformly bounded under $\Qnm^a$.
The family $Y_{m,f}^2$ is therefore uniformly integrable, and so \eqref{eq:clt} implies
\begin{equation*}
\Var_{\Qnm^a}(Y_{m,f})
\longrightarrow
\calG_{\Qn}(f,f).
\end{equation*}
Since
$
\Var_{\Qnm^a}(Y_{m,f})
=
m\Var_{\Qnm^a}(\E_{\Qhat}[f]),
$
this proves the first assertion in \eqref{eq:variance-bound}.
The second follows immediately using the fact that a convergent sequence is bounded.
\end{proof}

\subsection{Effect of postprocessing}
We next consider postprocessing, which reweights the particles within each configuration, rather than changing the particle law.
The following result shows that this reweighting changes each empirical average by $\oo(m^{-1})$, uniformly over configurations, and hence also leaves the leading-order fluctuations unchanged.

\begin{proposition}
\label{prop:postprocessing-fluctuations}
Suppose that \Cref{ass:bounded} holds.
Then, for every bounded observable $f$, it holds that
\begin{equation}
\begin{aligned}
\sup_{\theta_{1:m}}
\left|
\E_{\Qhat^{\mathrm{post}}}[f]
-
\E_{\Qhat}[f]
\right|
=
\oo(m^{-1}),
\qquad
\Var_{\Qnm}\!\left(
\E_{\Qhat^{\mathrm{post}}}[f]
\right)
&=
\oo(m^{-1}),
\end{aligned}
\label{eq:postprocess-variance}
\end{equation}
where the supremum is taken over configurations $\theta_{1:m}\in\Theta_0^m$, and $\Theta_0\subseteq\Theta$ is a fixed set with $\Pi(\Theta_0)=1$ on which $\varphi$ is bounded.
For any finite collection of bounded observables, the fluctuation limit in \eqref{eq:clt} is preserved under postprocessing.
The variance limit in \eqref{eq:variance-bound} is also preserved, with the postprocessed averages evaluated under $\Qnm$.
\end{proposition}

\begin{proof}
We first compare the original and postprocessed empirical averages, whose difference we denote by $\Delta_m(f)=\E_{\Qhat^{\mathrm{post}}}[f]-\E_{\Qhat}[f]$.
Applying \eqref{eq:weight-expansion} to each particle gives, uniformly over particle configurations,
\begin{equation}
\omega_{m,j}
=
\frac1m
+
\frac{u_{\Qhat}(\theta_j)}{m^2}
+
\oo(m^{-3}),
\label{eq:omega-m-j}
\end{equation}
for $j=1,\dots,m$.
Since $f$ is a bounded observable, multiplying \eqref{eq:omega-m-j} by $f(\theta_j)$ and summing gives
\begin{align}
\Delta_m(f)
&=
\sum_{j=1}^m
\big(
\omega_{m,j}-\frac1m
\big)
f(\theta_j)
=
\frac1{m^2}
\sum_{j=1}^m
u_{\Qhat}(\theta_j)f(\theta_j)
+
\oo(m^{-2}).
\label{eq:postprocess-difference-expansion}
\end{align}
Since $u_{\Qhat}$ and $f$ are bounded uniformly over configurations, it follows from \eqref{eq:postprocess-difference-expansion} that
\begin{equation}
\sup_{\theta_{1:m}}
\left|
\Delta_m(f)
\right|
=
\oo(m^{-1}).
\label{eq:postprocess-uniform-difference}
\end{equation}
This proves the first assertion in \eqref{eq:postprocess-variance}.
Meanwhile, using \eqref{eq:variance-bound} with $a=0$, we have
\begin{equation}
\Var_{\Qnm}
\big(
\E_{\Qhat}[f]
\big)
=
\oo(m^{-1}).
\label{eq:uncorrected-empirical-variance}
\end{equation}
Moreover, by \eqref{eq:postprocess-uniform-difference}, we have $\Var_{\Qnm}(\Delta_m(f))=\oo(m^{-2})$.
By the triangle inequality for standard deviations, together with \eqref{eq:uncorrected-empirical-variance}, it follows that
\begin{equation*}
\Var_{\Qnm}
\left(
\E_{\Qhat^{\mathrm{post}}}[f]
\right)
=
\oo(m^{-1}).
\end{equation*}
This proves the second assertion in \eqref{eq:postprocess-variance}.
Next, \eqref{eq:postprocess-uniform-difference} gives $\sqrt m\,\Delta_m(f)=\oo(m^{-1/2})$, uniformly over particle configurations.
In particular, this term converges to zero, and so, by Slutsky's lemma, the fluctuation limit in \eqref{eq:clt} with $a=0$ also holds for the postprocessed averages.

It remains to show that the variance limit in \eqref{eq:variance-bound} is also preserved.
Writing $X_m=\E_{\Qhat}[f]$, so that $\E_{\Qhat^{\mathrm{post}}}[f]=X_m+\Delta_m(f)$, Cauchy--Schwarz gives
\begin{align*}
&m\left|
\Var_{\Qnm}(X_m+\Delta_m(f))
-
\Var_{\Qnm}(X_m)
\right|
\\
&\leq
2m
\sqrt{
\Var_{\Qnm}(X_m)
\Var_{\Qnm}(\Delta_m(f))
}
+
m\Var_{\Qnm}(\Delta_m(f))
=
\oo(m^{-1/2}),
\end{align*}
where the final equality uses \eqref{eq:uncorrected-empirical-variance} and $\Var_{\Qnm}(\Delta_m(f))=\oo(m^{-2})$.
Combining this bound with \eqref{eq:variance-bound} for $a=0$ gives $m\Var_{\Qnm}(\E_{\Qhat^{\mathrm{post}}}[f])\to\calG_{\Qn}(f,f)$, which proves the claimed variance limit.
\end{proof}

\subsection{Finite-run MCMC error}
\label{app:finite-run}
Finally, we bound the mean squared error of an estimator computed from a finite run of a reversible MCMC sampler.
Let $f$ be bounded, let $R_{n,m}$ denote the law targeted by the sampler, and let $H_m$ be the corresponding estimator of $\E_{\Qn}[f]$ from one configuration.
We consider ordinary averaging with $(R_{n,m},H_m)=(\Qnm,\E_{\Qhat}[f])$, direct corrected sampling with $(R_{n,m},H_m)=(\Qc,\E_{\Qhat}[f])$, and postprocessing with $(R_{n,m},H_m)=(\Qnm,\E_{\Qhat^{\mathrm{post}}}[f])$.
Suppose that
\begin{equation}
|\E_{R_{n,m}}[H_m]-\E_{\Qn}[f]|
\leq C_bm^{-p},
\qquad
\Var_{R_{n,m}}(H_m)
\leq \frac{C_v}{m},
\label{eq:estimator-assumptions}
\end{equation}
where $p=2$ for the corrected estimators and $p=1$ for ordinary empirical averaging.
Under \Cref{ass:bounded}, the bias bounds follow from \Cref{cor:ordinary-marginal,cor:determinant} and \Cref{thm:postprocessing}, while the variance bounds follow from \Cref{thm:clt} and \Cref{prop:postprocessing-fluctuations}.
We then have the following bound.

\begin{proposition}
\label{prop:mcmc}
Suppose $(X_b)$ is a stationary reversible Markov chain targeting $R_{n,m}$ with absolute $L^2$ gap $\gamma_m>0$.
Then
\begin{equation}
\E\Big[
\Big(
\frac1B\sum_{b=1}^B H_m(X_b)-\E_{\Qn}[f]
\Big)^2
\Big]
\leq
C_b^2m^{-2p}
+
\frac{2C_v}{Bm\gamma_m}.
\label{eq:mcmc-mse}
\end{equation}
For a nonstationary initial law $\eta\ll R_{n,m}$ with finite $\chi^2(\eta;\,R_{n,m})$, the additional bias in an average beginning after $t$ steps is bounded by
\begin{equation}
\frac{
\sqrt{C_v\chi^2(\eta;\,R_{n,m})}
}{\sqrt m}
\frac{(1-\gamma_m)^t}{B\gamma_m}.
\label{eq:initialisation-mean}
\end{equation}
\end{proposition}

\begin{proof}
For a stationary reversible Markov chain with absolute $L^2$ spectral gap $\gamma_m$, the corresponding $L^2$ contraction and Cauchy--Schwarz give
\begin{equation*}
\left|
\Cov\{H_m(X_0),H_m(X_j)\}
\right|
\leq
(1-\gamma_m)^j
\Var_{R_{n,m}}(H_m).
\end{equation*}
Summing the covariance series gives the standard spectral-gap variance bound \citep[e.g.,][Proposition~3.28]{rudolf2012explicit}
\begin{equation}
\Var\Big(
\frac1B\sum_{b=1}^B H_m(X_b)
\Big)
\leq
\frac{2\Var_{R_{n,m}}(H_m)}
{B\gamma_m}.
\label{eq:mcmc-stationary-variance}
\end{equation}
Since the chain is stationary, the mean of the average is $\E_{R_{n,m}}[H_m]$.
The bias--variance decomposition, together with \eqref{eq:estimator-assumptions} and \eqref{eq:mcmc-stationary-variance}, therefore proves \eqref{eq:mcmc-mse}.

For a nonstationary initial law, write $g=\dd\eta/\dd R_{n,m}-1$.
The same $L^2$ contraction and Cauchy--Schwarz give
\begin{equation}
\left|
\E_\eta[H_m(X_j)]
-
\E_{R_{n,m}}[H_m]
\right|
\leq
\sqrt{\chi^2(\eta;\,R_{n,m})}
(1-\gamma_m)^j
\sqrt{\Var_{R_{n,m}}(H_m)}.
\label{eq:initialisation-single-time}
\end{equation}
Averaging \eqref{eq:initialisation-single-time} over the $B$ iterations beginning after $t$ steps, summing the resulting geometric series, and using \eqref{eq:estimator-assumptions} gives \eqref{eq:initialisation-mean}, namely,
\begin{equation*}
\Big|
\E_\eta
\Big[
\frac1B
\sum_{b=0}^{B-1}
H_m(X_{t+b})
\Big]
-
\E_{R_{n,m}}[H_m]
\Big|
\leq
\frac{
\sqrt{C_v\chi^2(\eta;\,R_{n,m})}
}{\sqrt m}
\frac{(1-\gamma_m)^t}{B\gamma_m}. \qedhere
\end{equation*}
\end{proof}

\section{Experimental details}
\label{sec:scientific-protocol}
We now provide full details of the numerical experiments in \Cref{sec:experiments}.
We first describe the exact finite-state examples, which are computed by enumeration (see \Cref{sec:exact-finite-state}), before moving on to the sampling and reference computations shared by the remaining examples (see \Cref{sec:scientific-common}).
We then give, for each of these examples, the model, data and objective, the predictive summaries used to measure error, and the details of the reference computation and sampler (see \Cref{sec:erk-specification,sec:sir-specification,sec:golf-specification,sec:nn-specification}).

\subsection{Exact two- and three-state examples}
\label{sec:exact-finite-state}
For each of the finite-state examples, we use the logarithmic score with learning rate $\lambda_n=3$.
Write $\pi_j$ for the prior probability of parameter value $\theta_j$, $L_{ij}$ for the likelihood of outcome $i$ under $\theta_j$, and $f_i$ for the observed relative frequency of outcome $i$.
We compute the exact PrO probability vector $q^\star$ by minimising, over probability vectors $q$, the function
\begin{equation*}
\sum_j
q_j
\log\frac{q_j}{\pi_j}
-
\lambda_n
\sum_{i:f_i>0}
f_i
\log\Big(
\sum_j
L_{ij}q_j
\Big).
\end{equation*}

\textit{Two-state example.}
We take $\Theta=\{\theta_1,\theta_2\}$, with prior probabilities $(0.7,0.3)$.
For a single observed $x$, the models assign likelihoods $p_{\theta_1}(x)=0.2$ and $p_{\theta_2}(x)=0.8$.
The exact PrO posterior assigns probability $0.845282$ to the second parameter value.

\textit{Three-state example.}
The three parameter values have prior probabilities $(0.2,0.5,0.3)$, and the three outcomes have observed relative frequencies $(0.5,0.3,0.2)$.
The likelihood matrix, with rows indexing outcomes and columns indexing parameter values, is
\begin{equation*}
L=\begin{pmatrix}
0.65 & 0.20 & 0.15\\
0.25 & 0.60 & 0.20\\
0.10 & 0.20 & 0.65
\end{pmatrix}.
\end{equation*}
The exact PrO posterior probabilities are approximately $(0.374606,0.407647,0.217747)$.

\textit{Two-state example with vanishing likelihoods.}
For the disjoint-support example, the likelihood matrix is $\Id_2$, the prior probabilities are $(0.7,0.3)$, and the observed relative frequencies are $(0.35,0.65)$.
For $m=2^k$, $k=1,\ldots,13$, we enumerate occupancies $1,\ldots,m-1$; the omitted endpoints have zero target density.
The reported convergence orders for this example are fitted over $m\in\{1024,2048,4096,8192\}$.

\textit{Reference.}
For $m$ particles on $K$ parameter values, the ordinary particle law depends on a configuration only through its counts $c=(c_1,\ldots,c_K)$, where $c_j$ is the number of particles at $\theta_j$ and $\sum_jc_j=m$.
Write $Q_c$ for the corresponding empirical distribution, with masses $r_j=c_j/m$, so that outcome $i$ has predictive probability $\sum_jL_{ij}r_j$ under $Q_c$.
Counting the $m!/\prod_jc_j!$ configurations with counts $c$, the probability of $c$ under the ordinary finite-particle target is proportional to
\begin{equation*}
w_m(c)=\frac{m!}{\prod_{j=1}^K c_j!}\prod_{j=1}^K\pi_j^{c_j}\prod_{i:f_i>0}\Big(\sum_{j=1}^K L_{ij}r_j\Big)^{m\lambda_n f_i},
\end{equation*}
where the final product equals $\exp\{-m\PsiN(\mu_{Q_c})\}$ for the logarithmic score.
We obtain the ordinary and determinant-corrected one-particle marginals by averaging the vector $r$ with weights proportional to $w_m(c)$ and $w_m(c)\exp\{A_{Q_c}\}$, respectively.
For postprocessing, we first normalise the masses $r_j\exp\{u_{Q_c}(\theta_j)/m\}$ within each count vector, and then average the resulting probability vectors using the ordinary weights.

We compare each resulting distribution $q_m$ with the exact PrO probability vector $q^\star$ using the total variation $\tfrac12\sum_j|q_{m,j}-q^\star_j|$ and the relative entropy $\sum_jq_{m,j}\log(q_{m,j}/q^\star_j)$.
The reported convergence orders are the negative slopes from regressing log error on $\log m$ at $m\in\{64,128,256,512\}$ for the two-state example with positive likelihoods and $m\in\{32,64,128,256\}$ for the three-state example.

\subsection{Common implementation details}
\label{sec:scientific-common}
We use the following common implementation details for all of the remaining examples.

\textit{Sampling.}
We sample the ordinary particle Gibbs law $\Qnm$ using random-scan single-particle Metropolis--Hastings updates, with each sweep consisting of $m$ proposals.
Each single-particle update is reversible with respect to $\Qnm$, and hence so are the random-scan kernel and its $m$th power.
This allows us to implement determinant-corrected sampling using the block Metropolis correction of \Cref{prop:metropolis}, with the same kernels.
All chains start from the prior.
Postprocessing and configuration weighting use the same chains as ordinary averaging.

\textit{References.}
We measure all reported errors against independent numerical references for the predictions under $\Qn$.
To compute these, we use the fact that $\Qn$ satisfies the fixed-point equation given in \eqref{eq:fixedpoint}, namely, 
$\smash{
\Qn\propto\exp(-v^\top\varphi)\Pi,
}
$
with 
$
\smash{
v=\nabla\PsiN(\mu_{\Qn}).
}
$.
Moreover, by convex duality, this $v$ minimises the finite-dimensional convex function $\log\E_\Pi[\exp(-v^\top\varphi)]+\PsiN^*(v)$, where $\PsiN^*$ is the convex conjugate of $\PsiN$.
In each example, we approximate the prior expectation by a quadrature rule, minimise the resulting function, and evaluate the predictions under $\Qn$ using the same rule.

\subsection{Cell-signalling model}
\label{sec:erk-specification}
We use the ERK signalling network described in \citet[Appendix E.2]{shen2025prediction}, with eleven states $y$ and eleven rate constants $b=(b_1,\dots,b_{11})$.
Write
\begin{align*}
a&=b_1y_1y_2-b_2y_3,&
c&=b_3y_3y_9-b_4y_4,&
d&=b_5y_4,\\
e&=b_6y_5y_7-b_7y_8,&
f&=b_8y_8,&
g&=b_9y_6y_{10}-b_{10}y_{11},&
h&=b_{11}y_{11}.
\end{align*}
The concentrations of the eleven species then evolve according to the mass-action ODE
\begin{equation*}
\dot y
=
(-a+d,-a+h,a-c,c-d,d-e,d-g,-e+f,e-f,-c+f,-g+h,g-h)^\top.
\end{equation*}
We impose initial conditions $y^{0}=(2,2.5,0,0,0,0,2.5,0,2.5,3,0)$, with baseline reaction rates given by
$
b^0
=
(0.53,\allowbreak 0.0072,\allowbreak 0.625,\allowbreak 0.00245,\allowbreak 0.0315,\allowbreak 0.8,\allowbreak 0.0075,\allowbreak 0.071,\allowbreak 0.92,\allowbreak 0.00122,\allowbreak 0.87).
$
The conservation law $y_4+y_5+y_8+y_9=2.5$ bounds the ERK concentration $y_5$.
The fitted model assumes constant but unknown reaction rates, with prior $\theta\sim\mathcal N(0,I_{11})$ and
$
b_j=\operatorname{logistic}\{\operatorname{logit}(b_j^0)+\theta_j\}.
$
In contrast, the true data-generating reaction rates are time-varying, given by
$
b(t)=b^0\{1+0.5\sin(2\pi t/45)\},
$
so the fitted model is deliberately misspecified.
We simulate a realisation on $0\leq t\leq60$ and observe all eleven states at $t_a=3a$, $a=0,\ldots,15$, with independent Gaussian errors having standard deviations
\begin{equation*}
\sigma_j
=
0.1\max\{
\operatorname{sd}(y_j(0),y_j(3),\ldots,y_j(60)),
0.05
\},
\end{equation*}
where $\operatorname{sd}$ denotes the population standard deviation of the $21$ simulated values.
For each species $j$, let $s_j$ denote the standard deviation of its $16$ training observations, floored at $0.05$.
For each observation time $t_a$, we independently draw three frequency vectors
$
\omega_{a,r}\sim\mathcal N(0,I_{11}/4),
$
$r=1,2,3$, which are held fixed across all methods and reference calculations.
For $x\in\R^{11}$, define
\begin{equation*}
\psi_{a,r,c}(x)
=
\frac{
\cos(\omega_{a,r}^\top\operatorname{diag}(s)^{-1}x)
}{
\sqrt{48}
},
\qquad
\psi_{a,r,s}(x)
=
\frac{
\sin(\omega_{a,r}^\top\operatorname{diag}(s)^{-1}x)
}{
\sqrt{48}
}.
\end{equation*}
The resulting $96$ features, evaluated at their corresponding observation times, define the bounded kernel used in the PrO objective.
Under the Gaussian measurement model, the expected features $\varphi(\theta)$ are available in closed form, and the data vector $z$ contains the features evaluated at the observed states.
The resulting PrO objective is
\begin{equation*}
\calF(Q)
=
\lambda_n
\norm{\E_Q[\varphi]-z}_{\calH}^2
+
\KL(Q;\,\Pi),
\end{equation*}
with $\lambda_n\in\{10,40\}$.
For the intervention, $b_6$ is multiplied by $0.01$ from time zero in the fitted predictive model and the time-varying data-generating model.
The primary computational target comprises the twenty mean normalised ERK concentrations $\E_Q[y_{\theta,5}^{\mathrm{int}}(3a)/2.5]$, $a=1,\ldots,20$, where $y_\theta^{\mathrm{int}}$ denotes the trajectory under intervention.
Predictive trajectories are computed using fourth-order Runge--Kutta with step $0.1$, while data-generating trajectories use step $0.025$.

\textit{Reference.}
The convex conjugate is $\PsiN^*(v)=z^\top v+\norm{v}^2/(4\lambda_n)$.
We solve the corresponding dual problem in \Cref{sec:scientific-common} by damped Newton optimisation, using importance quadrature.
For nodes $\theta_i$ generated from a proposal $g$, the prior weights are proportional to $\pi(\theta_i)/g(\theta_i)$, where $g$ is a $(0.2,0.8)$ mixture of the prior and a pilot-fitted Gaussian.
We average predictions from four independently scrambled Sobol' point sets of $2^{20}$ nodes each.

\textit{Sampling.}
Proposals combine differential evolution, prior-reversible preconditioned Crank--Nicolson (pCN) moves, and independent prior draws, with probabilities $0.65$, $0.25$, and $0.10$ \citep{terbraak2006a,cotter2013mcmc}.
For each $\lambda_n\in\{10,40\}$ and $m\in\{8,16,32,64,128\}$, we use sixteen independent runs per target, each with $4{,}096$ burn-in sweeps followed by $32{,}768$ post-burn-in sweeps.
For determinant-corrected sampling, the Metropolis correction is applied after each sweep.

\subsection{SIR forecasts}
\label{sec:sir-specification}
We use data from the 1978 influenza outbreak at an English boarding school, comprising fourteen daily counts of pupils confined to bed out of $N=763$ pupils \citep{grinsztajn2021bayesian}.
We use a susceptible--infectious--removed (SIR) model, deliberately misspecified since bed occupancy does not correspond exactly to the infectious compartment, with dynamics
\begin{equation*}
\dot S=-\beta SI/N,
\qquad
\dot I=\beta SI/N-\gamma I,
\qquad
(S(0),I(0))=(N-I_0,I_0).
\end{equation*}
Writing $\theta=(\beta,\gamma,I_0)$, we assign independent priors
$
\beta\sim\operatorname{Unif}[0.5,3]
$,
$
\gamma\sim\operatorname{Unif}[0.1,1]
$,
and
$
I_0\sim\operatorname{Unif}[0.5,8].
$
At each observation time $t=1,\ldots,14$, the working measurement model is
$
Y_t\mid\theta\sim\mathcal N(I_\theta(t),20^2),
$
where $I_\theta(t)$ denotes the modelled infectious population.
We fit the model to the first nine observations $y_1,\ldots,y_9$ using the log-score PrO objective with $\lambda_n\in\{10,40\}$.
For a fitted distribution $Q$, the predictive CDF at time $t$ is 
\begin{equation*}
P_Q(Y_t\leq c)=\int\Phi\Big(\frac{c-I_\theta(t)}{20}\Big)\,Q(\dd\theta),
\end{equation*}
where $\Phi$ is the standard normal CDF.
The primary computational target comprises these probabilities for $t=10,\ldots,14$ and $c\in\{0,25,\ldots,500\}$.
The SIR equations are solved using fourth-order Runge--Kutta with step $0.05$.

\textit{Reference.}
We solve the nine-dimensional log-score dual using product Gauss--Legendre quadrature with $128$ nodes on each of the three prior intervals.
We use the same quadrature rule to evaluate all predictive summaries.

\textit{Sampling.}
We rescale each parameter from its prior interval to $(0,1)$ and then take logits.
With probability $0.5$, we propose a differential-evolution move on this transformed scale.
Otherwise we draw independently from a mixture of the prior with weight $0.1$ and a logit-Gaussian proposal with weight $0.9$, fitted by a Laplace approximation to the ordinary posterior based on the nine training observations and using twice its regularised covariance.
For the main comparisons, we use eight independent runs per target at $m\in\{8,16,32\}$, and eight independent runs of the ordinary target at $m\in\{64,128\}$.
Each run uses $1{,}024$ burn-in sweeps followed by $16{,}384$ post-burn-in sweeps for $m\in\{8,16,32,64\}$ and $4{,}096$ for $m=128$.
For the error profile at $\lambda_n=10$ and $m=32$, we use sixteen runs per target, with $2{,}048$ burn-in sweeps followed by $32{,}768$ post-burn-in sweeps.
For determinant-corrected sampling, we apply the block Metropolis correction after each sweep.

\subsection{Golf-putting predictions}
\label{sec:golf-specification}
We use the aggregated professional golf-putting data from the example in \citet{mclatchie2025predictively}.
The data comprise $n=5988$ putts at distances $x=2,\ldots,20$ feet.
For $\theta=(\beta_0,\beta_1)$, the assumed model is
\begin{equation*}
p_\theta(x)=\mathbb P(Y=1\mid x,\theta)=\operatorname{logit}^{-1}(\beta_0+\beta_1x),
\end{equation*}
with independent priors $\beta_0\sim\mathcal N(0,3.5^2)$ and $\beta_1\sim\mathcal N(0,0.5^2)$.
We use the log-score PrO objective with $\lambda_n=\sqrt n$, grouping the individual Bernoulli scores by distance and outcome.
The primary summaries are the predictions $\int p_\theta(x)Q(\dd\theta)$ at the nineteen integer distances.

\textit{Reference.}
We solve the dual problem in \Cref{sec:scientific-common} using Gaussian-weighted product Gauss--Legendre quadrature in the two standardised coefficients, with $32$ nodes per subinterval over $\pm12$ prior standard deviations.

\textit{Sampling.}
The chains sample the intercept and slope on $\R^2$: with probability $0.35$, we propose an independent draw from the joint Gaussian prior; otherwise, we propose a symmetric random-walk move in one coefficient chosen uniformly at random.
The chains use $4{,}096$ burn-in sweeps followed by $262{,}144$ post-burn-in sweeps.
We retain an estimator update every eight sweeps, and, for determinant-corrected sampling, the block Metropolis correction is applied every eight sweeps.

\subsection{Mean-field neural network outputs}
\label{sec:nn-specification}

The training inputs $x_1,\ldots,x_{32}$ are independent draws from the uniform distribution on $[-3,3]$, and the responses are $y_i=0.8\tanh(2x_i)+0.2x_i+\varepsilon_i$ with independent $\varepsilon_i\sim\mathcal N(0,0.15^2)$; the data are generated once with a fixed seed and then held fixed.
Hidden units have output $h(\theta;x)=\kappa\tanh(a/\kappa)\tanh(wx+b)$ for $\theta=(a,w,b)$, with $\kappa=3$, so that $|h|\leq3$.
With squared loss $\ell(u,y)=(u-y)^2/2$, we have $\PsiN(u)=\{\lambda_n/(2n)\}\norm{u-y}^2$.
The prior is $\Pi=\mathcal N\{0,\diag(1,2^2,1.5^2)\}$ and $\lambda_n =100$.

\textit{Reference.}
The convex conjugate is $\PsiN^*(v)=v^\top y+\{n/(2\lambda_n)\}\norm{v}^2$.
We solve the resulting dual problem in \Cref{sec:scientific-common} by damped Newton optimisation, with the prior expectation approximated on a uniform tensor grid with weights proportional to the Gaussian prior density on the standardised box $[-7,7]\times[-7.5,7.5]\times[-7,7]$ using $71\times251\times95$ nodes.
The same rule gives $f_{\Qn}$ on the test inputs and the first-order bias coefficient $-\E_{\Qn}[u_{\Qn}h(\cdot\,;x)]$ in \eqref{eq:weak-bias}.

\textit{Sampling.}
Proposals are Gaussian random-walk moves with standard deviations $0.35$ times the prior standard deviations, prior-reversible pCN moves with autocorrelation $0.9$, and independent prior draws, with probabilities $0.6$, $0.3$, and $0.1$, respectively.
Determinant-corrected sampling applies the block Metropolis correction after each sweep.
The determinant is computed in dimension $\min(m,n)$ using \Cref{ex:determinant-nn}, and the postprocessing weights using \eqref{eq:postprocess-implementation}, at every sweep.
The chains use $1{,}024$ burn-in sweeps followed by $65{,}536$ post-burn-in sweeps.

\section{Bias and variance of the predictive estimates}
\label{sec:predictive-error-decomposition}
To better understand when the bias corrections reduce the overall error, below we decompose the squared RMSE of each predictive estimate in \Cref{sec:experiments} into estimated squared bias and between-run variance.
Let $\widehat p_{r,j}$ denote the estimate of the $j$th predictive summary in run $r=1,\ldots,R$, and $p_j^\star$ its reference value.
Over repetitions of the complete algorithm at fixed data, particle count and run length, the expected squared RMSE decomposes into the squared bias ($B^2$) and variance ($V$) of a single run, averaged over the $J$ predictive summaries.
In particular, we have that
\begin{equation*}
\mathrm{RMSE}^2
=
\textstyle\frac1J
\sum_{j=1}^J
\mathbb E_{\mathrm{run}}\big[(\widehat p_{r,j}-p_j^\star)^2\big]
=
\frac1J
\sum_{j=1}^J
\big(
\mathbb E_{\mathrm{run}}[\widehat p_{r,j}]-p_j^\star
\big)^2
+
\frac1J
\sum_{j=1}^J
\Var_{\mathrm{run}}(\widehat p_{r,j}).
\end{equation*}
To estimate these, let $\bar p_j$ and $s_j^2$ be the mean and sample variance of $\smash{\widehat p_{1,j},\ldots,\widehat p_{R,j}}$.
The squared RMSE then decomposes exactly as
\begin{equation*}
\widehat{\mathrm{RMSE}}^2
=
\textstyle\frac1{RJ}
\sum_{r=1}^R
\sum_{j=1}^J
(\widehat p_{r,j}-p_j^\star)^2
=
\{\frac1J
\sum_{j=1}^J
(\bar p_j-p_j^\star)^2
-
\frac1{RJ}
\sum_{j=1}^J
s_j^2\}
+
\frac1J
\sum_{j=1}^J
s_j^2.
\end{equation*}
Let $\smash{\widehat B^2}$ denote the first two terms on the right-hand side, and $\widehat V$ the final term.
These are then unbiased estimators of $B^2$ and $V$, respectively.
The subtraction in $\smash{\widehat B^2}$ corrects for Monte Carlo variation in $\smash{\bar p_j}$, and is what makes $\widehat B^2$ unbiased.
However, it also means that $\widehat B^2$ can be negative when the bias is small relative to its estimation error.
Moreover, since $B^2$ is the squared bias of the finite-run estimator, it can include residual effects of initialisation and, for configuration weighting, finite-run self-normalisation.
Below, we report this decomposition for each example in turn (see \Cref{sec:erk-bias,sec:sir-bias,sec:golf-bias,sec:nn-bias}).

\subsection{Cell-signalling model}
\label{sec:erk-bias}
We first consider the ERK experiment in \Cref{sec:erk-scientific}, for $\lambda_n\in\{10,40\}$ and $m\in\{16,32,64,128\}$; see \Cref{tab:erk-predictive-error-decomposition}.
For $\lambda_n=10$, all three corrections reduce the estimated squared bias at every particle count, to close to zero for $m\geq64$.
For $\lambda_n=40$, by contrast, all three corrections increase the estimated squared bias at $m=16$, with much smaller changes in the between-run variance; this accounts for the increase in RMSE reported in \Cref{sec:erk-scientific}.
They still increase it at $m=32$, the results are mixed at $m=64$, and at $m=128$ all three corrections reduce it.

\begin{table}[t!]
\centering
\small
\setlength{\tabcolsep}{4pt}
\begin{tabular}{clrrrrrrrr}
\toprule
 & & \multicolumn{2}{c}{$m=16$} & \multicolumn{2}{c}{$m=32$} & \multicolumn{2}{c}{$m=64$} & \multicolumn{2}{c}{$m=128$} \\
\cmidrule(lr){3-4}\cmidrule(lr){5-6}\cmidrule(lr){7-8}\cmidrule(lr){9-10}
$\lambda_n$ & Method & $\widehat B^2$ & $\widehat V$ & $\widehat B^2$ & $\widehat V$ & $\widehat B^2$ & $\widehat V$ & $\widehat B^2$ & $\widehat V$ \\
\midrule
\multirow{4}{*}{10}
& Ordinary                & 6.218 & 0.264 & 1.453 & 0.130 & 0.298 & 0.081 & 0.095 & 0.036 \\
& Postprocessing          & 4.718 & 0.272 & 0.626 & 0.133 & 0.034 & 0.085 & 0.004 & 0.037 \\
& Configuration weighting & 1.565 & 0.306 & 0.121 & 0.125 & $-0.004$ & 0.088 & $-0.001$ & 0.036 \\
& Determinant target      & 2.092 & 0.510 & 0.173 & 0.125 & 0.008 & 0.071 & 0.005 & 0.020 \\
\midrule
\multirow{4}{*}{40}
& Ordinary                & 0.566 & 0.165 & 0.297 & 0.109 & 0.102 & 0.016 & 0.045 & 0.016 \\
& Postprocessing          & 0.915 & 0.169 & 0.472 & 0.112 & 0.133 & 0.018 & 0.036 & 0.017 \\
& Configuration weighting & 1.334 & 0.215 & 0.352 & 0.126 & 0.035 & 0.021 & 0.008 & 0.016 \\
& Determinant target      & 1.215 & 0.176 & 0.471 & 0.060 & 0.061 & 0.045 & 0.006 & 0.023 \\
\bottomrule
\end{tabular}
\caption{Estimated squared bias and between-run variance of the ERK intervention means ($\times10^{-6}$).
Entries use sixteen independent runs per target.}
\label{tab:erk-predictive-error-decomposition}
\end{table}

\subsection{SIR forecasts}
\label{sec:sir-bias}
We next consider the SIR model in \Cref{sec:sir-scientific}.
For $\lambda_n=10$ and $m=16$, the estimated squared bias accounts for $63\%$ of the ordinary estimator's squared RMSE.
Removing all of this bias while leaving the variance unchanged would reduce the RMSE by about $39\%$, comparable to the reductions of $32$--$42\%$ reported in \Cref{sec:sir-scientific}.
For $\lambda_n=40$ and $m=8$, between-run variance accounts for $69\%$ of the ordinary estimator's squared RMSE.
In this setting, postprocessing increases both components.
This accounts for the estimated increase in RMSE reported in \Cref{sec:sir-scientific}, although the $95\%$ interval for the RMSE ratio includes one.

\subsection{Golf-putting predictions}
\label{sec:golf-bias}
We now consider the golf-putting experiment in \Cref{sec:golf-scientific}.
For $m=16$, the estimated squared bias accounts for $98\%$ of the ordinary estimator's squared RMSE.
Postprocessing, configuration weighting, and determinant sampling reduce the estimated squared bias by $83\%$, $93\%$, and $92\%$, respectively, while their between-run variances are $1.02$, $1.11$, and $2.66$ times the ordinary variance.
This larger between-run variance for determinant sampling helps explain why it reduces RMSE less than configuration weighting in \Cref{sec:golf-scientific}.
This pattern is consistent with the corrections removing a substantial first-order bias term.
For $m=256$, the estimated squared bias still accounts for $65\%$ of the ordinary estimator's squared RMSE, and all three corrections reduce it to close to zero.

\subsection{Mean-field neural network outputs}
\label{sec:nn-bias}

Finally, we consider the network in \Cref{sec:nn-scientific}, for $\lambda_n=100$ and $m\in\{8,16,32\}$; see \Cref{tab:nn-predictive-error-decomposition}.
At $m=16$, postprocessing, configuration weighting, and determinant sampling reduce estimated squared bias by $65\%$, $99.4\%$, and $99.5\%$, respectively.
At $m=32$, postprocessing and configuration weighting reduce it by $89\%$ and $99.8\%$, while the estimated squared bias for determinant sampling is just below zero.
All three methods increase the between-run variance, but this is small compared with the reduction in squared bias.

\begin{table}[b!]
\centering
\small
\begin{tabular}{lrrrrrr}
\toprule
 & \multicolumn{2}{c}{$m=8$} & \multicolumn{2}{c}{$m=16$} & \multicolumn{2}{c}{$m=32$} \\
\cmidrule(lr){2-3}\cmidrule(lr){4-5}\cmidrule(lr){6-7}
Method & $\widehat B^2$ & $\widehat V$ & $\widehat B^2$ & $\widehat V$ & $\widehat B^2$ & $\widehat V$ \\
\midrule
Ordinary                 & 83.37 & 0.775 & 16.03 & 0.194 & 3.526 & 0.089 \\
Postprocessing           & 61.68 & 0.796 & 5.596 & 0.201 & 0.384 & 0.093 \\
Configuration weighting  & 3.184 & 1.141 & 0.103 & 0.278 & 0.007 & 0.102 \\
Determinant target       & 2.787 & 0.812 & 0.082 & 0.299 & $-0.002$ & 0.126 \\
\bottomrule
\end{tabular}
\caption{Estimated squared bias and between-run variance of the expected network outputs ($\times 10^{-6}$).
Entries use sixteen independent runs per target.}
\label{tab:nn-predictive-error-decomposition}
\end{table}

\end{document}